%% file: main.tex
\documentclass[11pt]{article}
\usepackage[margin=1in]{geometry}
\usepackage{amsmath,amssymb,amsthm,bm}
\usepackage{booktabs}
\usepackage{xcolor}
\usepackage[colorlinks=true,linkcolor=blue,citecolor=blue,urlcolor=blue]{hyperref}
\usepackage{algorithm}

\newtheorem{lemma}{Lemma}
\newtheorem{theorem}{Theorem}
\newtheorem{proposition}{Proposition}
\newtheorem{corollary}{Corollary}
\theoremstyle{definition}
\newtheorem{assumption}{Assumption}
\theoremstyle{remark}
\newtheorem{remark}{Remark}

\newcommand{\bbE}{\mathbb{E}}
\newcommand{\norm}[1]{\left\lVert #1 \right\rVert}
\newcommand{\0}{\bm{0}}
\newcommand{\HG}{\hat{G}}
\newcommand{\hf}{\hat{f}}
\newcommand{\hphi}{\hat{\phi}}
\DeclareMathOperator*{\argmin}{arg\,min}
\newcommand{\pstep}[1]{\par\smallskip\noindent\textbf{#1}}

\title{Implicit Variance Reduction via Algorithmic Stability:\\ Minibatch-Prox for Nonconvex Stochastic Optimization}
\author{Weiran Wang\\[2pt]
\normalsize Department of Computer Science, University of Iowa\\
\normalsize\texttt{weiran-wang@uiowa.edu}}
\date{}

\begin{document}

\maketitle

\begin{abstract}
Minibatch-prox reduces stochastic nonconvex optimization to a sequence of strongly convex empirical risk minimization problems, which any convex solver can handle as a black box.
We show that a linear tilt of each subproblem, of the kind used as a control variate in variance reduction, turns minibatch-prox into an implicit version of SARAH/SPIDER or STORM, while every subproblem stays strongly convex; a single gradient step on each subproblem recovers explicit SARAH.
A direct analysis fails, because the new iterate depends on the same minibatch, so the increments of the estimator error are not martingale differences.
The key observation is that each such increment is the gradient generalization gap of a strongly convex empirical risk minimization problem at its own minimizer, so algorithmic stability controls it: for minibatches of size $b$, its bias is of order $1/b$, smaller by a factor $\sqrt b$ than its $1/\sqrt b$ fluctuation.
With either periodic restarts or a STORM-style forgetting factor, this finds an $\epsilon$-stationary point with $O(\epsilon^{-3})$ samples, the rate of explicit variance reduction, which is optimal among stochastic first-order methods for mean-squared smooth problems, and the guarantee survives inexact solves by any convex solver that contracts the suboptimality by a constant factor per iteration, run for $O(\log b)$ iterations.
Since the proximal weight only needs to exceed the weak convexity constant rather than the smoothness constant, a distributed implementation can spend the same samples in larger minibatches over fewer communication rounds than explicit variance-reduced methods, by a factor of up to the ratio of the two constants, ignoring logarithmic factors.
\end{abstract}
\input{1_intro}
\input{2_variance_reduction}

\input{3_distributed}
\input{4_discussions}

\bibliographystyle{plain}
\bibliography{references}

\clearpage
\appendix
\input{5_appendix}

\end{document}

%% file: 1_intro.tex
\section{Introduction}
\label{sec:intro}

We consider the stochastic optimization problem
\begin{align*}
\min_w\ \phi(w) := \bbE_{\xi\sim\mathcal{D}}\big[\ell(w,\xi)\big],
\end{align*}
where $\xi$ is a data sample drawn from a distribution $\mathcal{D}$ and each loss $\ell(\cdot,\xi)$ is smooth but possibly nonconvex.
Since finding approximate global minima of nonconvex functions is intractable in general, the goal is an approximately stationary point, $w$ with $\bbE\norm{\nabla\phi(w)}\le\epsilon$, found with as few samples as possible; this is the standard criterion in nonconvex stochastic optimization~\cite{GhadimiLan13,FangEtAl18,ArjevaniEtAl23}.
Our bounds control the average $\frac1T\sum_{t=1}^T\bbE\norm{\nabla\phi(w_t)}^2$ over the first $T$ iterates $w_1,\dots,w_T$ of the method, which starts at an initial point $w_0$.
Following~\cite{GhadimiLan13}, the method outputs a randomly selected iterate, $w_{\rm out} := w_\tau$ with $\tau$ uniform on $\{1,\dots,T\}$ and independent of everything else. Then
\begin{align*}
\bbE\norm{\nabla\phi(w_{\rm out})} \le \big(\bbE\norm{\nabla\phi(w_{\rm out})}^2\big)^{1/2} = \Big(\frac1T\sum_{t=1}^T\bbE\norm{\nabla\phi(w_t)}^2\Big)^{1/2}
\end{align*}
by Jensen's inequality, so a bound $\epsilon^2$ on the average gives $\bbE\norm{\nabla\phi(w_{\rm out})}\le\epsilon$.

\paragraph{Minibatch-prox as a reduction to convex optimization.}
Minibatch-prox~\cite{WangWangSrebro17,WangSrebro19} draws a minibatch $\mathcal{B}_t$ of $b$ fresh samples at each step and solves
\begin{align} \label{e:mbprox}
w_t = \argmin_w\ \hphi_t(w) + \frac\gamma2\norm{w-w_{t-1}}^2,
\qquad \hphi_t(w) := \frac1b\sum_{\xi\in \mathcal{B}_t}\ell(w,\xi),
\end{align}
where $\gamma>0$ is the proximal weight.
When the losses are $\alpha$-weakly convex, that is, $\ell(\cdot,\xi)+\frac\alpha2\norm{\cdot}^2$ is convex, and $\gamma>\alpha$, each subproblem is strongly convex, so nonconvex stochastic optimization is reduced to a sequence of strongly convex finite-sum problems.
Any convex solver can be used for them as a black box, and large minibatches make the method well suited to parallel and distributed settings~\cite{WangSrebro19}.
More generally, reductions of this kind let nonconvex optimization inherit properties of convex methods, such as fast rates, robustness to the step size and communication efficiency (Section~\ref{sec:related}).

\paragraph{The question.}
Let $\Delta_\phi := \phi(w_0)-\inf_w\phi(w)$ be the initial suboptimality, $\sigma^2$ a bound on the variance of the stochastic gradients, and $\beta$ their smoothness constant (Section~\ref{sec:setting}).
Minibatch-prox finds an $\epsilon$-stationary point with $O(\beta\Delta_\phi\sigma^2/\epsilon^4)$ samples, the same as minibatch SGD~\cite{WangSrebro19}.
Under mean-squared smoothness (defined in Section~\ref{sec:setting}), variance-reduced methods improve the dependence on $\epsilon$ to $\epsilon^{-3}$.
They maintain a recursive gradient estimator and control its error in one of two ways: SARAH~\cite{NguyenEtAl17}, SPIDER~\cite{FangEtAl18} and SpiderBoost~\cite{WangEtAl19SpiderBoost} restart it periodically, and STORM~\cite{CutkoskyOrabona19} damps it with a forgetting factor.
SPIDER, for instance, needs $O(\beta\Delta_\phi\sigma/\epsilon^3+\sigma^2/\epsilon^2)$ samples, which is optimal among stochastic first-order methods~\cite{ArjevaniEtAl23}.
All of these are explicit gradient methods.
This paper asks whether variance reduction can be obtained \emph{inside} the reduction, so that every subproblem remains a strongly convex problem handed to a black-box solver.

A positive answer would also matter for distributed learning, where communication is often the bottleneck.
In a data-parallel implementation, an explicit method communicates once per minibatch step, so it needs as many communication rounds as steps.
Minibatch-prox can instead take fewer steps, each on a larger minibatch, and solve each subproblem with a distributed solver that needs few rounds; this is what motivated it for convex losses~\cite{WangWangSrebro17}, and large minibatches also motivated its use for nonconvex losses~\cite{WangSrebro19}.
We therefore also ask whether an implicit variance-reduced method can keep the optimal number of samples while using fewer communication rounds than explicit methods.

\paragraph{Variance-reduced proximal steps.}
Variance-reduced methods rely on a \emph{control variate}, a correction that cancels most of the sampling noise of a stochastic gradient.
In its basic form, the minibatch gradient $\nabla\hphi_t(w)$ is replaced by
\begin{align*}
\nabla\hphi_t(w)+\big(d-\nabla\hphi_t(w')\big),
\end{align*}
where $w'$ is an earlier point and $d$ is an estimate of $\nabla\phi(w')$.
Both minibatch gradients are computed on the same samples, so their noise largely cancels when $w$ is close to $w'$.
The correction $d-\nabla\hphi_t(w')$ does not depend on $w$, so in a proximal step it can be added to the subproblem as a linear term, which leaves the subproblem strongly convex.

Proximal steps and control variates have been combined before.
In federated learning, proximal subproblems~\cite{LiEtAl20FedProx}, control variates~\cite{KarimireddyEtAl20} and combinations of the two~\cite{ShamirSrebroZhang14,AcarEtAl21} are used to correct the heterogeneity of the clients' data rather than sampling noise (Section~\ref{sec:related}).
For sampling noise, stochastic proximal steps with control variates have been analyzed for convex and weakly convex finite sums~\cite{Defazio16,KhaledJin23,TraoreEtAl24,MilzarekSchaippUlbrich24}.
For nonconvex federated problems, SPAM~\cite{KaragulyanEtAl24} and SABER~\cite{MishchenkoEtAl23SABER} combine recursive estimators with proximal steps on individual clients' losses, and SPAM already attains $O(\epsilon^{-3})$ samples in our setting.
Their estimators are explicit: they are computed at points fixed before the new sample is drawn.
Ours is implicit: it comes out of the proximal step itself and therefore depends on the new minibatch, which is what makes the analysis new.
Section~\ref{sec:related} compares the methods in detail.

\paragraph{Our contributions.}
Below, $\asymp$ denotes equality up to numerical constant factors, and $\tilde O(\cdot)$ hides logarithmic factors.
\begin{enumerate}
\item \emph{Implicit variance reduction inside the convex reduction.}
We add the control variate above, with $w'=w_{t-1}$ and $d=d_{t-1}$, to the minibatch-prox subproblem~\eqref{e:mbprox}, and use the proximal step itself as the next gradient estimate:
\begin{align*}
w_t &= \argmin_w\ \hphi_t(w)+(1-a)\big(d_{t-1}-\nabla\hphi_t(w_{t-1})\big)^\top w+\frac\gamma2\norm{w-w_{t-1}}^2,\\
d_t &= \gamma(w_{t-1}-w_t),
\end{align*}
where $a\in[0,1]$ is a forgetting factor (Algorithm~\ref{alg:exact}).
By the optimality condition of the subproblem,
\begin{align*}
d_t=\nabla\hphi_t(w_t)+(1-a)\big(d_{t-1}-\nabla\hphi_t(w_{t-1})\big),
\end{align*}
so $d_t$ is a variance-reduced gradient estimate at the new point $w_t$.
This gives an implicit SARAH/SPIDER method for $a=0$ and an implicit STORM method for $0<a<1$; $a=1$ is plain minibatch-prox.
We call the added linear term a \emph{tilt} of the objective; the subproblem can still be handed to any convex solver (Section~\ref{sec:alg}).
A single gradient step on each subproblem recovers explicit SARAH with minibatches (Proposition~\ref{prop:explicit}), so the number of inner steps interpolates between explicit and implicit variance reduction.
\item \emph{The $O(\epsilon^{-3})$ rate via algorithmic stability.} Because $w_t$ depends on its own minibatch, the increments of the estimator error are not martingale differences: bounding the error with the triangle inequality needs $O(\epsilon^{-6})$ samples, and without restarts or forgetting the error freezes at a nonzero value, by a heuristic argument and a simple example (Section~\ref{sec:restart} and Appendix~\ref{app:why}). Each error increment is the gradient generalization gap of the subproblem at its own empirical minimizer (Lemma~\ref{lem:rec}), so the stability theory of strongly convex empirical risk minimization applies: a replace-one argument shows that the bias of each increment is $O(1/b)$, a factor $\sqrt b$ below its $O(1/\sqrt b)$ fluctuation (Lemmas~\ref{lem:bias} and~\ref{lem:fluct}). With periodic restarts or with a forgetting factor, this gives $O(\epsilon^{-3})$ samples, the optimal rate of explicit variance reduction, with minibatches of size $b\asymp\sigma/\epsilon$ and $O(\epsilon^{-2})$ steps for $\gamma\asymp\beta$ (Theorems~\ref{thm:restart} and~\ref{thm:storm}, Corollaries~\ref{cor:restart} and~\ref{cor:storm}). The convex solver remains a black box: the guarantees survive inexact solves, after $O(\log b)$ iterations of any solver that contracts the suboptimality by a constant factor per iteration, the standard linear-convergence guarantee, and the required accuracy can be checked on the minibatch (Proposition~\ref{prop:inexact}, Corollary~\ref{cor:inexact} and Lemmas~\ref{lem:stop} and~\ref{lem:terminate}).
\item \emph{Fewer communication rounds.} The proximal weight only needs to exceed the weak convexity constant $\alpha$, and the constants of the fluctuation bound do not depend on $\gamma$ or on the dimension (Lemma~\ref{lem:fluct}), so the number of samples does not grow as $\gamma$ decreases to about $2\alpha$ (Corollaries~\ref{cor:sharp} and~\ref{cor:inexact}). This lets the number of communication rounds at the optimal sample complexity drop to $\tilde O(\gamma_{\min}\Delta_\phi/\epsilon^2)$, where $\gamma_{\min}\asymp\max\{\alpha,\beta\epsilon/\sigma\}$ is the smallest possible proximal weight, with distributed SVRG (stochastic variance-reduced gradient)~\cite{LeeEtAl17} as the inner solver; the guarantees of explicit methods require at least about $\beta\Delta_\phi/\epsilon^2$ rounds.
This number of rounds is the same for every number of machines up to about $\sigma/\epsilon$, while the computation per machine is inversely proportional to the number of machines.
The speedup is therefore linear until communication takes as long as computation, and with fewer rounds this happens later: when a communication round is expensive compared with a gradient, the speedup stays linear, up to logarithmic factors, for up to $\beta/\gamma_{\min}$ times more machines than with explicit methods (Section~\ref{sec:tradeoff}).
The price is minibatches larger by $\beta/\gamma_{\min}$.
\end{enumerate}

\paragraph{Organization.}
Section~\ref{sec:setting} states the assumptions, and Appendix~\ref{app:curvature} relates them to the literature.
Section~\ref{sec:alg} presents the algorithm, and Section~\ref{sec:analysis} analyzes it with exact solves, first with restarts ($a=0$) and then with a forgetting factor ($a>0$); Appendix~\ref{app:why} explains why one of the two is needed, and Appendix~\ref{sec:storm} contains the proofs for the forgetting factor.
Section~\ref{sec:inexact} treats inexact solves, with a stopping rule that can be checked on the minibatch, and the distributed implementation; Appendix~\ref{app:budget} counts the inner iterations and analyzes a number fixed in advance as an alternative, Appendix~\ref{app:explicit} shows that a single inner gradient step gives explicit SARAH, and Appendix~\ref{app:sharp-inexact} proves the bias and fluctuation bounds for inexact solves.
Section~\ref{sec:related} discusses related work, and Section~\ref{sec:discussion} closes with open questions.
Appendix~\ref{app:finite-sum} applies the analysis to finite sums, and Appendix~\ref{app:lower} discusses the known lower bounds and why they do not cover our method.

\section{Setting and notation}
\label{sec:setting}

We first state our assumptions, and then discuss the two curvature constants $\alpha$ and $\beta$.
\begin{assumption} \label{as:main}
\leavevmode
\begin{enumerate}
\renewcommand{\theenumi}{(A\arabic{enumi})}
\renewcommand{\labelenumi}{\theenumi}
\item \label{as:smooth} Each $\ell(\cdot,\xi)$ is $\beta$-smooth, that is, its gradient is $\beta$-Lipschitz, and $\alpha$-weakly convex, with $0\le\alpha\le\beta$. For twice differentiable losses, this means that the eigenvalues of $\nabla^2\ell(w,\xi)$ lie in $[-\alpha,\beta]$.
\item \label{as:var} $\bbE_\xi\norm{\nabla\ell(w,\xi)-\nabla\phi(w)}^2\le\sigma^2$ for all $w$, where $\bbE_\xi$ denotes expectation over $\xi\sim\mathcal{D}$.
\item \label{as:inf} $\phi^* := \inf_w\phi(w)>-\infty$.
\end{enumerate}
\end{assumption}

Assumption~\ref{as:smooth} implies that $\phi$ is $\beta$-smooth and $\alpha$-weakly convex, and also that the losses are mean-squared smooth, that is, $\bbE_\xi\norm{\nabla\ell(w,\xi)-\nabla\ell(w',\xi)}^2\le\beta^2\norm{w-w'}^2$ for all $w,w'$, the smoothness assumption of SPIDER~\cite{FangEtAl18}.
Weak convexity is what makes proximal steps well defined~\cite{DavisDrusvyatskiy19}: a proximal term of weight larger than $\alpha$ makes the subproblem strongly convex.

\paragraph{Upper and lower curvature.}
Every $\beta$-smooth function is $\beta$-weakly convex, so $\alpha=\beta$ is the general smooth nonconvex problem, and the separate parameter matters when $\alpha\ll\beta$.
For deterministic and finite-sum problems, a small $\alpha$ is known to reduce the number of gradient evaluations~\cite{CarmonEtAl18Accel,AllenZhu17Natasha,ZhouGu19}.
With stochastic gradients, in contrast, the $O(\epsilon^{-3})$ sample complexity of explicit variance-reduced methods does not involve $\alpha$, and in our results $\alpha$ does not affect the order of the number of samples either; it affects the number of communication rounds and the minibatch size (Sections~\ref{sec:tradeoff} and~\ref{sec:discussion}).
The ratio $\beta/\alpha$ is large, for instance, when the nonconvexity comes only from a weak smooth regularizer added to a convex loss; for neural networks the evidence is mixed.
Appendix~\ref{app:curvature} gives the details and relates~\ref{as:smooth} to the literature.

\paragraph{Notation.}
$\norm{\cdot}$ is the Euclidean norm of a vector and the spectral norm of a matrix.
Calligraphic letters denote sets of samples, and the corresponding lowercase letters their sizes (the one exception is the data distribution $\mathcal{D}$): the minibatch $\mathcal{B}_t$ at step $t\ge1$ has size $b$, and the initial (or restart) batch $\mathcal{B}_0$ has size $b_0$.
$\bbE_t[\cdot]$ denotes expectation over the minibatch $\mathcal{B}_t$ conditional on everything drawn before it, including the restart batch if step $t$ begins with a restart.
When a proof introduces independent copies of samples in $\mathcal{B}_t$, $\bbE_t$ averages over them as well; this does not change the expectation of quantities that do not involve the copies.
As in Section~\ref{sec:intro}, $\Delta_\phi = \phi(w_0)-\phi^*$ is the initial suboptimality.
For nonnegative quantities $A$ and $B$, $A\lesssim B$ means $A\le cB$ for a numerical constant $c$, $A\gtrsim B$ means $B\lesssim A$, and $A\asymp B$ means both; $\tilde O(\cdot)$ hides logarithmic factors.
Other symbols are defined where they are first used; Table~\ref{tab:notation} in Appendix~\ref{app:notation} collects them.

%% file: 2_variance_reduction.tex
\section{The algorithm: tilted minibatch-prox}
\label{sec:alg}

The idea is to add to the minibatch loss a linear term that corrects its gradient, as a control variate does in variance reduction; Algorithm~\ref{alg:exact} states the resulting method.
Since the correction is linear, the subproblem remains strongly convex: for a proximal weight $\gamma>\alpha$, it is $\lambda$-strongly convex with $\lambda := \gamma-\alpha$, by~\ref{as:smooth}.
Throughout, $\lambda$ denotes this constant.

\begin{algorithm}[t]
\caption{Tilted minibatch-prox}
\label{alg:exact}
Parameters: initial point $w_0$, number of steps $T$, $\gamma>\alpha$, minibatch size $b$, initial batch size $b_0$, forgetting factor $a\in[0,1]$, and restart period $q\in\mathbb N\cup\{\infty\}$.
\begin{enumerate}
\item Draw a batch $\mathcal{B}_0$ of size $b_0$ and set $d_0 := \frac1{b_0}\sum_{\xi\in\mathcal{B}_0}\nabla\ell(w_0,\xi)$.
\item For $t=1,2,\dots,T$:
\begin{enumerate}
\item If $q<\infty$ and $t-1$ is a positive multiple of $q$, draw a fresh batch $\mathcal{B}_0$ of size $b_0$ and reset $d_{t-1} := \frac1{b_0}\sum_{\xi\in\mathcal{B}_0}\nabla\ell(w_{t-1},\xi)$.
\item Draw $\mathcal{B}_t$ of size $b$ and solve the strongly convex problem
\begin{align} \label{e:alg}
w_t = \argmin_w\ \HG_t(w) := \hphi_t(w) + (1-a)\big(d_{t-1}-\nabla\hphi_t(w_{t-1})\big)^\top w + \frac\gamma2\norm{w-w_{t-1}}^2.
\end{align}
\item Set $d_t := \gamma(w_{t-1}-w_t)$.
\end{enumerate}
\end{enumerate}
\end{algorithm}

\paragraph{Interpretation.}
The first-order optimality condition of~\eqref{e:alg} gives $w_t = w_{t-1}-\frac1\gamma d_t$ with
\begin{align} \label{e:dt}
d_t = \nabla\hphi_t(w_t) + (1-a)\big(d_{t-1}-\nabla\hphi_t(w_{t-1})\big).
\end{align}
The choice $a=1$ is plain minibatch-prox~\eqref{e:mbprox}.
With $a=0$, \eqref{e:dt} is the SARAH/SPIDER recursion~\cite{NguyenEtAl17,FangEtAl18}, and with $0<a<1$ it is the STORM recursion~\cite{CutkoskyOrabona19}.
In each case the new gradient is evaluated at the \emph{implicit} point $w_t$, which is itself computed from the same minibatch, in the spirit of stochastic proximal point methods~\cite{AsiDuchi19}.
We write
\begin{align*}
\Delta_t := w_{t-1}-w_t, \qquad g_t := d_t-\nabla\phi(w_t),
\end{align*}
so that $d_t = \gamma\Delta_t$ and $g_t$ is the error of the estimator.
Two mechanisms control the accumulated error $g_t$: restarts, which reset it every $q$ steps (the $q$ steps between restarts form an \emph{epoch}), and the forgetting factor $a$, which damps it geometrically.
Either mechanism alone gives the $\epsilon^{-3}$ rate (Sections~\ref{sec:restart} and~\ref{sec:forget}).
They can also be combined, but our bounds then show no better sample complexity (Section~\ref{sec:forget}), so we analyze them separately.

\paragraph{Black-box structure.}
The subproblem~\eqref{e:alg} is a $\lambda$-strongly convex and $(\beta+\gamma)$-smooth finite sum of $b$ terms, so any convex solver can be used for it.
The estimator $d_t$ requires no gradient evaluations beyond those of the solver, since it is determined by the step.
Compared with plain minibatch-prox, each step requires only the $b$ additional gradients $\nabla\ell(w_{t-1},\xi)$, $\xi\in \mathcal{B}_t$, that define the tilt.
Section~\ref{sec:inexact} discusses inexact solves and distributed implementation.

\paragraph{Population versions.}
Table~\ref{tab:losses} defines the losses used in the analysis and their minimizers.
The per-sample tilted loss $h_t(\cdot,\xi)$ is $\ell(\cdot,\xi)$ with the tilt computed on the sample $\xi$ alone; its average over $\mathcal{B}_t$ is $\hf_t$ and its expectation is $f_t$.
With the proximal term, they give the objective $\HG_t$ of~\eqref{e:alg} and its population version $G_t$.
Given the past, $w_t^*$ is deterministic, whereas $w_t$ depends on $\mathcal{B}_t$.

\begin{table}[t]
\centering
\caption{Losses and minimizers used in the analysis. The minibatch and population tilted losses $\hf_t$ and $f_t$ are the average and the expectation of the per-sample tilted loss $h_t$.}
\label{tab:losses}
\renewcommand{\arraystretch}{1.4}
\begin{tabular}{ll}
\toprule
Minibatch loss & Population loss \\
\midrule
\multicolumn{2}{l}{$h_t(w,\xi) = \ell(w,\xi) + (1-a)\big(d_{t-1}-\nabla\ell(w_{t-1},\xi)\big)^\top w$} \\
\midrule
$\hphi_t(w) = \frac1b\sum_{\xi\in \mathcal{B}_t}\ell(w,\xi)$ & $\phi(w) = \bbE_\xi\,\ell(w,\xi)$ \\
$\hf_t(w) = \frac1b\sum_{\xi\in \mathcal{B}_t}h_t(w,\xi)$ & $f_t(w) = \bbE_\xi\,h_t(w,\xi)$ \\
$\HG_t(w) = \hf_t(w)+\frac\gamma2\norm{w-w_{t-1}}^2$ & $G_t(w) = f_t(w)+\frac\gamma2\norm{w-w_{t-1}}^2$ \\
\midrule
$w_t = \argmin_w\HG_t(w)$ & $w_t^* = \argmin_w G_t(w)$ \\
\bottomrule
\end{tabular}
\end{table}

\section{Analysis with exact solves}
\label{sec:analysis}
This section analyzes Algorithm~\ref{alg:exact} with exact solves of the subproblems~\eqref{e:alg}; Section~\ref{sec:inexact} extends the results to inexact solves.
Section~\ref{sec:onestep} analyzes a single step for every $a\in[0,1]$: the step decreases $\phi$ up to the estimator error, and this error changes by an increment whose bias, $O(1/b)$, is smaller than its $O(1/\sqrt b)$ fluctuation.
Section~\ref{sec:restart} proves the main result, Theorem~\ref{thm:restart}, for $a=0$ with restarts, and Section~\ref{sec:forget} gives the rate for a forgetting factor $a\in(0,1]$ without restarts.

\subsection{One-step analysis}
\label{sec:onestep}

The first lemma shows that a step decreases $\phi$ up to the error $g_t$ of the estimator.

\begin{lemma}[Implicit descent] \label{lem:descent}
For every $t$ and every realization of the samples,
\begin{align*}
\frac\lambda2\norm{\Delta_t}^2 \le \phi(w_{t-1})-\phi(w_t)+\frac1{2\gamma}\norm{g_t}^2.
\end{align*}
\end{lemma}
\begin{proof}
The population loss $\phi$ is an average of $\alpha$-weakly convex functions, so it is $\alpha$-weakly convex, and since $\Delta_t = w_{t-1}-w_t$,
\begin{align*}
\phi(w_{t-1})\ge\phi(w_t)+\langle\nabla\phi(w_t),\Delta_t\rangle-\frac\alpha2\norm{\Delta_t}^2 .
\end{align*}
By the definition of $g_t$ and the step $d_t=\gamma\Delta_t$, we have $\nabla\phi(w_t) = d_t-g_t = \gamma\Delta_t-g_t$, so
\begin{align*}
\langle\nabla\phi(w_t),\Delta_t\rangle = \gamma\norm{\Delta_t}^2-\langle g_t,\Delta_t\rangle .
\end{align*}
Young's inequality $\langle g_t,\Delta_t\rangle\le\frac1{2\gamma}\norm{g_t}^2+\frac\gamma2\norm{\Delta_t}^2$ then gives
\begin{align*}
\langle\nabla\phi(w_t),\Delta_t\rangle \ge \frac\gamma2\norm{\Delta_t}^2-\frac1{2\gamma}\norm{g_t}^2 .
\end{align*}
Substituting this into the first inequality and using $\lambda=\gamma-\alpha$,
\begin{align*}
\phi(w_{t-1})-\phi(w_t) \ge \frac{\gamma-\alpha}2\norm{\Delta_t}^2-\frac1{2\gamma}\norm{g_t}^2 = \frac\lambda2\norm{\Delta_t}^2-\frac1{2\gamma}\norm{g_t}^2 . & \qedhere
\end{align*}
\end{proof}

It remains to control $g_t$. The next lemma describes how it changes in one step.

\begin{lemma}[Error recursion] \label{lem:rec}
$\nabla G_t(w_t) = (1-a)g_{t-1}-g_t$. Equivalently,
\begin{align} \label{e:rec}
g_t = (1-a)\,g_{t-1} + V_t, \qquad V_t := \nabla\hf_t(w_t)-\nabla f_t(w_t).
\end{align}
\end{lemma}
\begin{proof}
Since $\gamma(w_t-w_{t-1}) = -d_t$,
\begin{align*}
\nabla G_t(w_t) = \nabla\phi(w_t)+(1-a)\big(d_{t-1}-\nabla\phi(w_{t-1})\big)-d_t = (1-a)g_{t-1}-g_t.
\end{align*}
Moreover $\nabla\HG_t(w_t)=\0$ and $\HG_t-G_t = \hf_t-f_t$, so $\nabla G_t(w_t) = -V_t$.
\end{proof}

So each increment $V_t$ of the error is the \emph{gradient generalization gap} of the subproblem, evaluated at its own empirical minimizer.
This is where the stability theory of strongly convex empirical risk minimization~\cite{BousquetElisseeff02,ShalevShwartzEtAl10} enters.
Stability of the subproblem also drives the analysis of nonconvex minibatch-prox~\cite{WangSrebro19}, but in a different form.
There, \cite[Lemma~3]{WangSrebro19} bounds the function-value generalization gap of the regularized empirical minimizer by $8\sigma^2/(\lambda b)$, where $\lambda=\gamma-\alpha$, in our notation and for $b$ large enough.
For fixed $\gamma$ and $b$, this bound is the same at every step.
The step $\norm{\Delta_t}=\norm{d_t}/\gamma$, in contrast, depends on the gradient estimate as well as on $\gamma$, and shrinks as the estimate becomes small near a stationary point.
A bound that does not decrease with the step suffices for the $O(\epsilon^{-4})$ analysis, but variance reduction needs more: for fixed $\gamma$ and $b$, the bias of the increment $V_t$ must be small \emph{relative to the step}, so that it vanishes as the iterates settle.
We therefore bound the distance between the minimizers themselves, by a quantity that scales with the step.
The tilt makes this possible: it subtracts each sample's gradient at the center $w_{t-1}$, so replacing one sample changes the gradient of the objective only through the change of that sample's gradient between $w_{t-1}$ and the minimizer, plus a term proportional to $a$.

\begin{lemma}[Replace-one stability] \label{lem:stab}
Let $\hat w := w_t$, and let $\hat w^{(i)}$ minimize $\HG_t$ with the $i$-th sample $\xi_i$ of $\mathcal{B}_t$ replaced by an independent copy $\xi_i'$, both in $\hphi_t$ and in the tilt $\nabla\hphi_t(w_{t-1})$. Then
\begin{align*}
\norm{\hat w-\hat w^{(i)}} \le \frac1{\lambda b}\Big(2\beta\norm{\hat w^{(i)}-w_{t-1}} + a\norm{\nabla\ell(w_{t-1},\xi_i)-\nabla\ell(w_{t-1},\xi_i')}\Big).
\end{align*}
\end{lemma}
\begin{proof}
Let $\HG^{(i)}_t$ denote the perturbed objective, so that $\HG_t = \HG^{(i)}_t+\frac1b\big(h_t(\cdot,\xi_i)-h_t(\cdot,\xi_i')\big)$.

\pstep{Strong convexity.}
Each $h_t(\cdot,\xi)$ is $\ell(\cdot,\xi)$ plus a linear function, so it is $\alpha$-weakly convex by~\ref{as:smooth}, and so is any average of them.
Adding $\frac\gamma2\norm{w-w_{t-1}}^2$ makes both $\HG_t$ and $\HG^{(i)}_t$ $(\gamma-\alpha)$-strongly convex, that is, $\lambda$-strongly convex.

\pstep{Comparing the two minimizers.}
Optimality gives $\nabla\HG_t(\hat w)=\0$ and $\nabla\HG^{(i)}_t(\hat w^{(i)})=\0$. By the second identity,
\begin{align*}
\nabla\HG_t(\hat w^{(i)}) &= \nabla\HG^{(i)}_t(\hat w^{(i)})+\frac1b\big(\nabla h_t(\hat w^{(i)},\xi_i)-\nabla h_t(\hat w^{(i)},\xi_i')\big) \\
&= \frac1b\big(\nabla h_t(\hat w^{(i)},\xi_i)-\nabla h_t(\hat w^{(i)},\xi_i')\big).
\end{align*}
Strong convexity of $\HG_t$ gives $\langle\nabla\HG_t(u)-\nabla\HG_t(v),u-v\rangle\ge\lambda\norm{u-v}^2$ for all $u,v$.
Taking $u=\hat w^{(i)}$ and $v=\hat w$, and using $\nabla\HG_t(\hat w)=\0$ and the Cauchy--Schwarz inequality,
\begin{align*}
\lambda\norm{\hat w^{(i)}-\hat w}^2 \le \big\langle\nabla\HG_t(\hat w^{(i)}),\,\hat w^{(i)}-\hat w\big\rangle \le \frac1b\norm{\nabla h_t(\hat w^{(i)},\xi_i)-\nabla h_t(\hat w^{(i)},\xi_i')}\,\norm{\hat w^{(i)}-\hat w},
\end{align*}
and dividing by $\lambda\norm{\hat w^{(i)}-\hat w}$ (the claim is trivial if this is zero),
\begin{align*}
\norm{\hat w-\hat w^{(i)}} \le \frac1{\lambda b}\norm{\nabla h_t(\hat w^{(i)},\xi_i)-\nabla h_t(\hat w^{(i)},\xi_i')}.
\end{align*}

\pstep{Bounding the gradient difference.}
Since $\nabla h_t(w,\xi) = \nabla\ell(w,\xi)+(1-a)\big(d_{t-1}-\nabla\ell(w_{t-1},\xi)\big)$, the term $d_{t-1}$ cancels in the difference.
Writing $(1-a)\nabla\ell(w_{t-1},\cdot) = \nabla\ell(w_{t-1},\cdot)-a\nabla\ell(w_{t-1},\cdot)$ gives, for any $w$,
\begin{align*}
\nabla h_t(w,\xi)-\nabla h_t(w,\xi')
&= \big[\nabla\ell(w,\xi)-\nabla\ell(w_{t-1},\xi)\big]-\big[\nabla\ell(w,\xi')-\nabla\ell(w_{t-1},\xi')\big] \\
&\quad + a\big[\nabla\ell(w_{t-1},\xi)-\nabla\ell(w_{t-1},\xi')\big].
\end{align*}
By $\beta$-smoothness~\ref{as:smooth}, each of the first two brackets has norm at most $\beta\norm{w-w_{t-1}}$.
Taking $w=\hat w^{(i)}$, $\xi=\xi_i$ and $\xi'=\xi_i'$ and using the triangle inequality gives the claim.
\end{proof}

Replacing one sample thus moves the minimizer by a distance of order $1/b$, and the bias of the increment is of the same order.

\begin{lemma}[Bias of one increment] \label{lem:bias}
Let $C := 2\beta^2/\lambda$. Then
\begin{align} \label{e:bias}
\norm{\bbE_t V_t} \le \frac Cb\,\bbE_t\norm{\Delta_t}+\frac{\sqrt2\,a\beta\sigma}{\lambda b}.
\end{align}
\end{lemma}
\begin{proof}
The point $\hat w^{(i)}$ of Lemma~\ref{lem:stab} is independent of $\xi_i$ and has the same distribution as $\hat w = w_t$.
Hence $\bbE_t\big[\nabla f_t(\hat w)\big] = \bbE_t\big[\nabla h_t(\hat w^{(i)},\xi_i)\big]$ for every $i$, and
\begin{align} \label{e:bias-identity}
\bbE_t V_t = \frac1b\sum_{i=1}^b\bbE_t\big[\nabla h_t(\hat w,\xi_i)-\nabla h_t(\hat w^{(i)},\xi_i)\big].
\end{align}
Each $\nabla h_t(\cdot,\xi)$ is $\beta$-Lipschitz, because the tilt is linear.
Since $\hat w$ is a symmetric function of the samples of $\mathcal{B}_t$, the $b$ terms are equal, so $\norm{\bbE_tV_t}\le\beta\,\bbE_t\norm{\hat w-\hat w^{(i)}}$ for every $i$.
Now apply Lemma~\ref{lem:stab} together with
\begin{align*}
\bbE_t\norm{\hat w^{(i)}-w_{t-1}} = \bbE_t\norm{\Delta_t}
\qquad\text{and}\qquad
\bbE_t\norm{\nabla\ell(w_{t-1},\xi_i)-\nabla\ell(w_{t-1},\xi_i')}\le\sqrt2\sigma.
\end{align*}
The first holds by equality in distribution.
For the second, given the past, $Z:=\nabla\ell(w_{t-1},\xi_i)-\nabla\phi(w_{t-1})$ and $Z':=\nabla\ell(w_{t-1},\xi_i')-\nabla\phi(w_{t-1})$ are independent, have mean zero, and have second moment at most $\sigma^2$ by~\ref{as:var}, because $w_{t-1}$ is fixed given the past.
So the cross term vanishes, and by Jensen's inequality,
\begin{align*}
\bbE_t\norm{Z-Z'} \le \big(\bbE_t\norm{Z}^2+\bbE_t\norm{Z'}^2-2\,\bbE_t\langle Z,Z'\rangle\big)^{1/2} \le \sqrt{2\sigma^2}=\sqrt2\,\sigma .
\end{align*}
This gives~\eqref{e:bias}.
\end{proof}

The next lemma bounds the fluctuation of the increment. It needs a condition on the minibatch size, which Lemma~\ref{lem:bias} does not.

\begin{lemma}[Fluctuation of one increment] \label{lem:fluct}
Let $b\ge8\beta^2/\lambda^2$, and let
\begin{align} \label{e:K12}
K_1 := 251\,\beta^2,\qquad K_2 := 126 .
\end{align}
Then
\begin{align} \label{e:var}
\bbE_t\norm{V_t}^2 \le \frac{K_1}b\,\bbE_t\norm{\Delta_t}^2+\frac{K_2\,a^2\sigma^2}b.
\end{align}
\end{lemma}
\begin{proof}
The proof compares $w_t$ with the population minimizer $w_t^*$, which does not depend on the minibatch, and writes $V_t=N_t+R_t$, where $N_t$ is the increment evaluated at $w_t^*$ in place of $w_t$ and $R_t$ is the remainder.
Step~1 bounds the leading term $N_t$, Step~2 bounds how far the minimizer moves when one or two samples are replaced, and Step~3 uses these bounds to show that $R_t$ is of smaller order.

\pstep{Step 1: the leading term $N_t$.}
Let $N_t := \nabla\hf_t(w_t^*)-\nabla f_t(w_t^*)$.
Since $w_t^*$ is fixed given the past, $N_t$ is an average of $b$ i.i.d.\ zero-mean terms $\nabla h_t(w_t^*,\xi)-\bbE_\xi\nabla h_t(w_t^*,\xi)$.
To bound the variance of each term, split the per-sample gradient as
\begin{align*}
\nabla h_t(w_t^*,\xi) = \underbrace{\nabla\ell(w_t^*,\xi)-\nabla\ell(w_{t-1},\xi)}_{X(\xi)} + a\,\underbrace{\nabla\ell(w_{t-1},\xi)}_{Y(\xi)} + (1-a)\,d_{t-1}.
\end{align*}
The last term does not depend on $\xi$, so it disappears after centering, and each term of $N_t$ equals $\big(X(\xi)-\bbE_\xi X\big)+a\big(Y(\xi)-\bbE_\xi Y\big)$.
Let $D := \norm{w_t^*-w_{t-1}}$.
Since centering does not increase the second moment, $\beta$-smoothness~\ref{as:smooth} gives $\bbE_\xi\norm{X-\bbE_\xi X}^2\le\bbE_\xi\norm{X}^2\le\beta^2D^2$, and~\ref{as:var} gives $\bbE_\xi\norm{Y-\bbE_\xi Y}^2\le\sigma^2$.
With $\norm{x+y}^2\le2\norm{x}^2+2\norm{y}^2$, each term has variance at most $2\beta^2D^2+2a^2\sigma^2$.
The $b$ terms are independent and zero-mean, so the variance of their average is $1/b$ times that of one term:
\begin{align} \label{e:N-var}
\bbE_t\norm{N_t}^2 \le \frac{2M}b,\qquad M := \beta^2D^2+a^2\sigma^2.
\end{align}
Next we compare $w_t$ with $w_t^*$.
Since $\HG_t$ is $\lambda$-strongly convex and $\nabla\HG_t(w_t)=\0$,
\begin{align*}
\lambda\norm{w_t^*-w_t}^2 \le \big\langle\nabla\HG_t(w_t^*)-\nabla\HG_t(w_t),\,w_t^*-w_t\big\rangle = \big\langle\nabla\HG_t(w_t^*),\,w_t^*-w_t\big\rangle \le \norm{\nabla\HG_t(w_t^*)}\,\norm{w_t^*-w_t}.
\end{align*}
Moreover, $\HG_t-G_t=\hf_t-f_t$, because the two objectives share the proximal term, and $\nabla G_t(w_t^*)=\0$. Hence
\begin{align} \label{e:dist-N}
\lambda\norm{w_t-w_t^*} \le \norm{\nabla\HG_t(w_t^*)} = \norm{\nabla\HG_t(w_t^*)-\nabla G_t(w_t^*)} = \norm{\nabla\hf_t(w_t^*)-\nabla f_t(w_t^*)} = \norm{N_t}.
\end{align}
It remains to bound $M$ by the step.
Since $D\le\norm{\Delta_t}+\norm{w_t-w_t^*}$ and $D$ is fixed given the past, squaring, taking $\bbE_t$, and using~\eqref{e:N-var} and~\eqref{e:dist-N} give
\begin{align*}
D^2 \le 2\bbE_t\norm{\Delta_t}^2+2\bbE_t\norm{w_t-w_t^*}^2 \le 2\bbE_t\norm{\Delta_t}^2+\frac{4\beta^2}{\lambda^2b}D^2+\frac{4a^2\sigma^2}{\lambda^2b}.
\end{align*}
The condition $b\ge8\beta^2/\lambda^2$ gives $\frac{4\beta^2}{\lambda^2b}\le\frac12$ and $\frac4{\lambda^2b}\le\frac1{2\beta^2}$, so
\begin{align*}
D^2 \le 2\bbE_t\norm{\Delta_t}^2+\frac12D^2+\frac{a^2\sigma^2}{2\beta^2}.
\end{align*}
This gives $D^2\le4\bbE_t\norm{\Delta_t}^2+a^2\sigma^2/\beta^2$, and therefore
\begin{align} \label{e:M-step}
M = \beta^2D^2+a^2\sigma^2 \le 4\beta^2\bbE_t\norm{\Delta_t}^2+2a^2\sigma^2.
\end{align}

\pstep{Step 2: stability of the minimizer.}
For the rest of the proof, let $w^* := w_t^*$ and $\hat w := w_t$, and write $\bbE$ for $\bbE_t$, which also averages over the copies introduced below.
For $i\ne j$, let $\hat w^{(i)}$ be as in Lemma~\ref{lem:stab}, with $\xi_i$ replaced by an independent copy $\xi_i'$, and let $\hat w^{(ij)}$ be the minimizer with $\xi_i$ and $\xi_j$ replaced by the same copies $\xi_i'$ and $\xi_j'$.
Replacing one or two samples by independent copies leaves a batch of $b$ i.i.d.\ samples from $\mathcal{D}$.
Hence, given the past, $\hat w$, $\hat w^{(i)}$ and $\hat w^{(ij)}$ are the same function of three batches with the same distribution, so they have the same distribution, although they are not independent.
By~\eqref{e:N-var} and~\eqref{e:dist-N},
\begin{align*}
\bbE\norm{\hat w^{(ij)}-w^*}^2=\bbE\norm{\hat w^{(i)}-w^*}^2=\bbE\norm{\hat w-w^*}^2\le\frac1{\lambda^2}\bbE\norm{N_t}^2\le\frac{2M}{\lambda^2b}.
\end{align*}
By Lemma~\ref{lem:stab}, $\norm{\hat w-\hat w^{(i)}}\le s_i/(\lambda b)$ with
\begin{align*}
s_i := 2\beta\norm{\hat w^{(i)}-w_{t-1}}+a\norm{\nabla\ell(w_{t-1},\xi_i)-\nabla\ell(w_{t-1},\xi_i')}.
\end{align*}
Since $\norm{\hat w^{(i)}-w_{t-1}}\le D+\norm{\hat w^{(i)}-w^*}$, the inequality $(x+y)^2\le2x^2+2y^2$ and the condition $b\ge8\beta^2/\lambda^2$ give the first bound below; the second follows from~\ref{as:var}, because $\xi$ and $\xi'$ are independent:
\begin{align*}
\bbE\norm{\hat w^{(i)}-w_{t-1}}^2\le2D^2+\frac{4M}{\lambda^2b}\le2D^2+\frac{M}{2\beta^2},\qquad
\bbE\norm{\nabla\ell(w_{t-1},\xi)-\nabla\ell(w_{t-1},\xi')}^2\le2\sigma^2 .
\end{align*}
Applying $(x+y)^2\le2x^2+2y^2$ to the two terms of $s_i$ and then these two bounds,
\begin{align*}
\bbE s_i^2 \le 8\beta^2\Big(2D^2+\frac{M}{2\beta^2}\Big)+4a^2\sigma^2 = 16\beta^2D^2+4a^2\sigma^2+4M \le 20M,
\end{align*}
where the last step uses $M=\beta^2D^2+a^2\sigma^2$.
The same argument bounds the effect of replacing a second sample.
Define
\begin{align*}
s_{ij} &:= 2\beta\norm{\hat w^{(ij)}-w_{t-1}}+a\norm{\nabla\ell(w_{t-1},\xi_i)-\nabla\ell(w_{t-1},\xi_i')},\\
s_{ji} &:= 2\beta\norm{\hat w^{(ij)}-w_{t-1}}+a\norm{\nabla\ell(w_{t-1},\xi_j)-\nabla\ell(w_{t-1},\xi_j')}.
\end{align*}
Lemma~\ref{lem:stab} applied to the batch in which $\xi_j$ is already replaced, with $\xi_i$ replaced in addition, and to the batch in which $\xi_i$ is already replaced, with $\xi_j$ replaced in addition, gives
\begin{align*}
\norm{\hat w^{(j)}-\hat w^{(ij)}}\le\frac{s_{ij}}{\lambda b},\qquad \norm{\hat w^{(i)}-\hat w^{(ij)}}\le\frac{s_{ji}}{\lambda b}.
\end{align*}
The bound on $\bbE s_i^2$ treats the two terms of $s_i$ separately, so it uses only the distribution of $\hat w^{(i)}$ and that of the gradient difference, not their dependence.
Since $\hat w^{(ij)}$ has the same distribution as $\hat w^{(i)}$, the same bound holds for $s_{ij}$ and $s_{ji}$:
\begin{align*}
\bbE s_{ij}^2\le20M,\qquad \bbE s_{ji}^2\le20M.
\end{align*}

\pstep{Step 3: the remainder $R_t$ and conclusion.}
The tilt is linear, so it cancels in the remainder $R_t := V_t-N_t$:
\begin{align*}
R_t = \big[\nabla\hphi_t(\hat w)-\nabla\hphi_t(w^*)\big]-\big[\nabla\phi(\hat w)-\nabla\phi(w^*)\big] = \frac1b\sum_{i=1}^b\psi_i(\hat w),
\end{align*}
where $\psi_i(w) := \big[\nabla\ell(w,\xi_i)-\nabla\ell(w^*,\xi_i)\big]-\big[\nabla\phi(w)-\nabla\phi(w^*)\big]$.
Let $\bbE_{-i}$ denote the expectation over $\xi_i$ alone, that is, the conditional expectation given the past, the other samples of $\mathcal{B}_t$ and the copies $\xi_i'$ and $\xi_j'$, all of which are independent of $\xi_i$.
If a point $w$ does not depend on $\xi_i$, then $\bbE_{-i}\psi_i(w)=\0$ and, since centering does not increase the second moment, $\bbE_{-i}\norm{\psi_i(w)}^2\le\beta^2\norm{w-w^*}^2$.
Moreover, $\nabla\ell(\cdot,\xi_i)$ and $\nabla\phi$ are $\beta$-Lipschitz by~\ref{as:smooth}, so $\norm{\psi_i(u)-\psi_i(v)}\le2\beta\norm{u-v}$ for all $u,v$.
Write $R_t = J+Q$ with
\begin{align*}
J := \frac1b\sum_{i=1}^bA_i,\quad A_i := \psi_i(\hat w^{(i)}),\qquad Q := \frac1b\sum_{i=1}^b\big[\psi_i(\hat w)-\psi_i(\hat w^{(i)})\big].
\end{align*}

\emph{The term $Q$.}
By the Lipschitz bound on $\psi_i$ and the stability bound $\norm{\hat w-\hat w^{(i)}}\le s_i/(\lambda b)$ of Step~2, each summand of $Q$ satisfies
\begin{align*}
\norm{\psi_i(\hat w)-\psi_i(\hat w^{(i)})} \le 2\beta\norm{\hat w-\hat w^{(i)}} \le \frac{2\beta s_i}{\lambda b}.
\end{align*}
Since $Q$ is the average of these $b$ summands, Jensen's inequality for $\norm{\cdot}^2$ and $\bbE s_i^2\le20M$ give
\begin{align*}
\bbE\norm{Q}^2 \le \frac1b\sum_{i=1}^b\bbE\norm{\psi_i(\hat w)-\psi_i(\hat w^{(i)})}^2 \le \frac{4\beta^2}{\lambda^2b^2}\cdot\frac1b\sum_{i=1}^b\bbE s_i^2 \le \frac{80\,\beta^2M}{\lambda^2b^2}.
\end{align*}

\emph{The term $J$.}
Since $\hat w^{(i)}$ does not depend on $\xi_i$, the diagonal terms satisfy
\begin{align*}
\bbE\norm{A_i}^2\le\beta^2\,\bbE\norm{\hat w^{(i)}-w^*}^2\le\frac{2\beta^2M}{\lambda^2b}.
\end{align*}
For $i\ne j$, split both factors at the point $\hat w^{(ij)}$, which depends on neither $\xi_i$ nor $\xi_j$:
\begin{align*}
A_i &= \psi_i(\hat w^{(ij)})+P_i, & P_i &:= \psi_i(\hat w^{(i)})-\psi_i(\hat w^{(ij)}),\\
A_j &= \psi_j(\hat w^{(ij)})+P_j, & P_j &:= \psi_j(\hat w^{(j)})-\psi_j(\hat w^{(ij)}).
\end{align*}
Three of the four resulting cross terms vanish.
The copies $\xi_i'$ and $\xi_j'$ are random, but a quantity that does not involve $\xi_i$ is a constant for $\bbE_{-i}$ and can be taken out of it; by the tower property, $\bbE[\cdot]=\bbE\big[\bbE_{-i}[\cdot]\big]$.
\begin{itemize}
\item Neither $\hat w^{(ij)}$ nor $\psi_j(\hat w^{(ij)})$ involves $\xi_i$, so
\begin{align*}
\bbE\big\langle\psi_i(\hat w^{(ij)}),\psi_j(\hat w^{(ij)})\big\rangle = \bbE\big\langle\bbE_{-i}\psi_i(\hat w^{(ij)}),\,\psi_j(\hat w^{(ij)})\big\rangle = 0.
\end{align*}
\item None of $\hat w^{(j)}$, $\hat w^{(ij)}$ and $\psi_i(\hat w^{(ij)})$ involves $\xi_j$, and $P_j$ is the difference of $\psi_j$ at the first two points, so $\bbE_{-j}P_j=\0$ and
\begin{align*}
\bbE\big\langle\psi_i(\hat w^{(ij)}),P_j\big\rangle = \bbE\big\langle\psi_i(\hat w^{(ij)}),\,\bbE_{-j}P_j\big\rangle = 0.
\end{align*}
\item Exchanging the roles of $i$ and $j$ in the previous item gives $\bbE\langle P_i,\psi_j(\hat w^{(ij)})\rangle=0$.
\end{itemize}
For the remaining term, the Lipschitz bounds on $\psi_i$ and $\psi_j$ and Step~2 give $\norm{P_i}\le2\beta s_{ji}/(\lambda b)$ and $\norm{P_j}\le2\beta s_{ij}/(\lambda b)$, so, by the Cauchy--Schwarz inequality,
\begin{align*}
\bbE\langle A_i,A_j\rangle = \bbE\langle P_i,P_j\rangle \le \frac{4\beta^2}{\lambda^2b^2}\sqrt{\bbE s_{ji}^2\,\bbE s_{ij}^2} \le \frac{80\,\beta^2M}{\lambda^2b^2} .
\end{align*}
Summing the $b$ diagonal and $b(b-1)$ off-diagonal terms and dividing by $b^2$,
\begin{align*}
\bbE\norm{J}^2 \le \frac{2\beta^2M}{\lambda^2b^2}+\frac{80\,\beta^2M}{\lambda^2b^2} = \frac{82\,\beta^2M}{\lambda^2b^2}.
\end{align*}
The map $X\mapsto\sqrt{\bbE\norm{X}^2}$ is a norm on random vectors, so it satisfies the triangle inequality (Minkowski's inequality). Applied to $R_t=J+Q$, this gives
\begin{align} \label{e:R-sharp}
\sqrt{\bbE\norm{R_t}^2}\le\sqrt{\bbE\norm J^2}+\sqrt{\bbE\norm Q^2}\le\big(\sqrt{82}+\sqrt{80}\big)\frac{\beta\sqrt M}{\lambda b}\le\frac{18\,\beta\sqrt M}{\lambda b}.
\end{align}

\emph{Conclusion.}
By the same inequality for $V_t=N_t+R_t$, together with~\eqref{e:N-var} and~\eqref{e:R-sharp},
\begin{align*}
\sqrt{\bbE\norm{V_t}^2}\le\sqrt{\bbE\norm{N_t}^2}+\sqrt{\bbE\norm{R_t}^2}\le\sqrt{\frac{2M}b}\Big(1+\frac{12.8\,\beta}{\lambda\sqrt b}\Big)\le\kappa_b\sqrt{\frac{2M}b},
\qquad
\kappa_b := 1+\frac{13\beta}{\lambda\sqrt b}.
\end{align*}
By~\eqref{e:M-step},
\begin{align} \label{e:var-kappa}
\bbE_t\norm{V_t}^2\le\frac{2\kappa_b^2}b\big(4\beta^2\bbE_t\norm{\Delta_t}^2+2a^2\sigma^2\big) = \frac{8\kappa_b^2\beta^2}b\bbE_t\norm{\Delta_t}^2+\frac{4\kappa_b^2\,a^2\sigma^2}b.
\end{align}
Since $b\ge8\beta^2/\lambda^2$, $\kappa_b\le1+13/\sqrt8\le5.6$, so $8\kappa_b^2\le251$ and $4\kappa_b^2\le126$, which gives~\eqref{e:var}.
\end{proof}

For $a=0$, the two lemmas say that the increment fluctuates at scale $\norm{\Delta_t}/\sqrt b$ but is biased only at scale $\norm{\Delta_t}/b$.
The fluctuation is governed by $N_t$, the deviation of the minibatch gradient from its mean at the point $w_t^*$, which does not depend on $\mathcal{B}_t$; the bias arises only because $w_t$ does.

The constants $K_1$ and $K_2$ depend neither on the dimension of $w$ nor on $\lambda$; the independence of $\lambda$ is what Steps~2 and~3 of the proof of Lemma~\ref{lem:fluct} are for.
By~\ref{as:smooth} and~\eqref{e:dist-N}, $\norm{R_t}\le(2\beta/\lambda)\norm{N_t}$, and this crude bound already gives~\eqref{e:var} with constants of order $(\beta/\lambda)^2\beta^2$ and $(\beta/\lambda)^2$, which suffices for $\gamma\asymp\beta$ but grows without bound as $\gamma\to\alpha$.
Steps~2 and~3 show instead that $R_t$ is smaller than $N_t$ by a factor of order $\beta/(\lambda\sqrt b)$, which the condition $b\ge8\beta^2/\lambda^2$ makes a numerical constant.
This is what lets $\gamma$ approach $\alpha$ without increasing the number of samples (Corollary~\ref{cor:sharp}).
The proof gives the sharper bound~\eqref{e:var-kappa}, in which $\kappa_b\le2$ once $b\ge169\beta^2/\lambda^2$ and $\kappa_b\to1$ as $b$ grows.
The key idea is a decoupling argument, which splits both $A_i$ and $A_j$ at the replace-two point $\hat w^{(ij)}$, so that three of the four cross terms vanish and the remaining one is of order $1/b^2$ by stability.
A Taylor expansion of the gradients around $w_t^*$ would be a more direct way to bound $R_t$, but it would need a Lipschitz Hessian and higher moments of the stochastic gradients; the decoupling argument needs only Assumption~\ref{as:main}.

The decoupling itself is known from the stability literature.
Feldman and Vondr\'ak~\cite[Lemmas~4.1 and~4.2]{feldman2018generalization} bound the second moment of the generalization gap of a uniformly stable algorithm in this way: up to a stability correction, the analogue of $Q$, they replace the gap by an average of terms evaluated at replace-one points, the analogue of $J$, and they bound each cross term by subtracting from both factors a reference that depends on neither of the two samples.
Bousquet, Klochkov and Zhivotovskiy~\cite[Lemma~7]{BousquetEtAl20} use the same split to bound higher moments.
Lei~\cite[proof of Theorem~6]{Lei23} applies it to gradients, with the reference taken at the point where both samples are replaced, as above, to bound the expected difference between the population and empirical gradients at the output of an algorithm that is uniformly stable in gradients.
Two changes adapt the argument to the present setting.
First, \ref{as:var} bounds only the variance of the stochastic gradients, so the minimizer $w_t$ is not uniformly stable; the replace-one distances are controlled in mean square, through the random quantities $s_i$, $s_{ij}$ and $s_{ji}$.
Second, the argument is applied to the remainder $R_t$, which is centered at the point $w_t^*$ that does not depend on $\mathcal{B}_t$, rather than to $V_t$.
Each $\psi_i$ is then of size $\beta\norm{\cdot-w_t^*}$, so the diagonal terms of $\bbE\norm{J}^2$ are of order $1/b^2$ rather than $1/b$, and the leading term $N_t$ enters with constant $1$.

\subsection{Variance reduction with restarts}
\label{sec:restart}

Lemmas~\ref{lem:descent}--\ref{lem:fluct} describe a single step.
Combining them over many steps raises two difficulties; Appendix~\ref{app:why} gives the details.
For explicit variance-reduced methods, the new point is fixed \emph{before} the minibatch is drawn, so the increments of the estimator error have conditional mean zero and their squares add up; with restarts, epochs of length $q\approx b$ are then possible~\cite{FangEtAl18,WangEtAl19SpiderBoost}.
The first difficulty is that this fails for the implicit update: $w_t$ depends on $\mathcal{B}_t$, so the increments $V_t$ are biased and their squares do not simply add up; bounding their sum with the triangle inequality instead needs $O(\epsilon^{-6})$ samples, worse than plain minibatch-prox.
Lemmas~\ref{lem:bias} and~\ref{lem:fluct} resolve it: the bias is smaller than the fluctuation by a factor $\sqrt b$, so the bias can be accumulated with the triangle inequality and the fluctuation orthogonally.
The second is that, with $a=0$ and no restarts, the error is never forgotten: the increments shrink with the steps, so the error settles at a limit that nothing drives to zero (Appendix~\ref{app:why} proves this in a simple example).
Either restarts or a forgetting factor resolves it.

This subsection treats restarts, and Section~\ref{sec:forget} treats a forgetting factor $a>0$ without restarts.
Throughout this subsection, $a=0$ and the algorithm restarts every $q$ steps.
Fix an epoch, let $\bar w$ be its starting point, and index its steps by $t=1,\dots,q$, so that the first step has prox center $w_{t-1}=\bar w$.
Let $\bar d$ be the estimator computed at $\bar w$ on the fresh batch $\mathcal{B}_0$, and $\bar g := \bar d-\nabla\phi(\bar w)$ its error, so that $\bbE\norm{\bar g}^2\le\sigma^2/b_0$.
At a restart, Lemma~\ref{lem:rec} applies to the first step of the new epoch with $d_{t-1}=\bar d$ and $g_{t-1}=\bar g$.
The results below use the two constants
\begin{align} \label{e:rho-c0}
\rho := \frac\gamma\lambda\ge1,
\qquad
c_0 := \max\Big\{\frac{12K_1}{\gamma\lambda},\ \frac{5C}{\sqrt{\gamma\lambda}}\Big\},
\end{align}
where $C=2\beta^2/\lambda$ is the constant of Lemma~\ref{lem:bias} and $K_1$ is given in~\eqref{e:K12}.

\paragraph{Error within an epoch.}
Split $V_t = u_t+\zeta_t$ into the predictable part $u_t := \bbE_tV_t$ and $\zeta_t := V_t-u_t$, so that
\begin{align*}
g_t = \bar g+\sum_{\tau\le t}u_\tau+\sum_{\tau\le t}\zeta_\tau .
\end{align*}
The $\zeta_\tau$ are martingale differences: $\bbE_\tau\zeta_\tau=\0$, and for $\tau'<\tau$, $\zeta_{\tau'}$ is determined before $\mathcal{B}_\tau$ is drawn.
Their dependence on the past is therefore harmless: by the tower property, for $\tau'<\tau$,
\begin{align*}
\bbE\langle\zeta_{\tau'},\zeta_\tau\rangle = \bbE\big\langle\zeta_{\tau'},\bbE_\tau\zeta_\tau\big\rangle = 0,
\qquad\text{so}\qquad
\bbE\Big\|\sum_{\tau\le t}\zeta_\tau\Big\|^2 = \sum_{\tau\le t}\bbE\norm{\zeta_\tau}^2,
\end{align*}
and $\bbE_\tau\norm{\zeta_\tau}^2 = \bbE_\tau\norm{V_\tau}^2-\norm{u_\tau}^2\le\bbE_\tau\norm{V_\tau}^2$.
For the predictable part, the second term of~\eqref{e:bias} vanishes because $a=0$, so~\eqref{e:bias} gives $\norm{u_\tau}\le\frac Cb\,\bbE_\tau\norm{\Delta_\tau}$; Jensen's inequality $(\bbE_\tau\norm{\Delta_\tau})^2\le\bbE_\tau\norm{\Delta_\tau}^2$ and the tower property then give
\begin{align*}
\bbE\norm{u_\tau}^2 \le \frac{C^2}{b^2}\,\bbE\big[(\bbE_\tau\norm{\Delta_\tau})^2\big] \le \frac{C^2}{b^2}\,\bbE\norm{\Delta_\tau}^2 ,
\end{align*}
and $\norm{\sum_{\tau\le t}u_\tau}^2\le t\sum_{\tau\le t}\norm{u_\tau}^2$ by the Cauchy--Schwarz inequality.
Hence, by $\norm{x+y+z}^2\le3(\norm{x}^2+\norm{y}^2+\norm{z}^2)$, Lemma~\ref{lem:fluct} and the bound on $\bbE\norm{u_\tau}^2$,
\begin{align} \label{e:epoch-g}
\bbE\norm{g_t}^2
\le 3\bbE\norm{\bar g}^2+3\sum_{\tau\le t}\bbE\norm{\zeta_\tau}^2+3t\sum_{\tau\le t}\bbE\norm{u_\tau}^2
\le \frac{3\sigma^2}{b_0}+3\Big(\frac{K_1}b+\frac{tC^2}{b^2}\Big)\sum_{\tau\le t}\bbE\norm{\Delta_\tau}^2.
\end{align}
Compared with the triangle-inequality bound of Appendix~\ref{app:why}, the factor $t$ now multiplies only the $1/b^2$ bias term, so it is harmless as long as $t\lesssim b$.

\begin{theorem}[Restarts] \label{thm:restart}
Let Assumption~\ref{as:main} hold, $a=0$, $b\ge8\beta^2/\lambda^2$ and $1\le q\le b/c_0$. Then after $T$ steps, with $T$ a multiple of $q$,
\begin{align*}
\frac1T\sum_{t=1}^T\bbE\norm{\nabla\phi(w_t)}^2 \le \frac{12\rho\gamma\Delta_\phi}T+\frac{24\rho\,\sigma^2}{b_0}.
\end{align*}
\end{theorem}
\begin{proof}
\pstep{Finite second moments.}
The proof bounds a sum $S$ of the $\bbE\norm{\Delta_t}^2$ through an inequality of the form $\frac\lambda2S\le A+\frac\lambda4S$, and concludes that $\frac\lambda4S\le A$.
Subtracting $\frac\lambda4S$ from both sides is valid only if $S<\infty$, so we first check that all second moments below are finite; we do this for every $a\in[0,1]$, for later use.
Suppose that $\nabla\phi(w_{t-1})$ and $d_{t-1}$ have finite second moments, which holds at $t=1$ and, for $d_{t-1}$, after a restart by~\ref{as:var}.
Since $\nabla\HG_t(w_t)=\0$ and $\HG_t$ is $\lambda$-strongly convex,
\begin{align} \label{e:finite}
\lambda\norm{\Delta_t}\le\norm{\nabla\HG_t(w_{t-1})}=\norm{a\nabla\hphi_t(w_{t-1})+(1-a)d_{t-1}}.
\end{align}
Given the past, $\nabla\hphi_t(w_{t-1})$ is an average of $b$ i.i.d.\ terms with mean $\nabla\phi(w_{t-1})$ and variance at most $\sigma^2$ by~\ref{as:var}, so $\bbE\norm{\nabla\hphi_t(w_{t-1})}^2\le\bbE\norm{\nabla\phi(w_{t-1})}^2+\sigma^2/b$.
By the convexity of $\norm{\cdot}^2$,
\begin{align*}
\lambda^2\,\bbE\norm{\Delta_t}^2 \le a\Big(\bbE\norm{\nabla\phi(w_{t-1})}^2+\frac{\sigma^2}b\Big)+(1-a)\,\bbE\norm{d_{t-1}}^2 < \infty .
\end{align*}
Hence $\Delta_t$ and $d_t=\gamma\Delta_t$ have finite second moments, and so do $\nabla\phi(w_t)$, since $\norm{\nabla\phi(w_t)}\le\norm{\nabla\phi(w_{t-1})}+\beta\norm{\Delta_t}$, and $g_t=d_t-\nabla\phi(w_t)$; the claim follows by induction on $t$.

\pstep{One epoch.}
Fix an epoch and let $S := \sum_{t=1}^q\bbE\norm{\Delta_t}^2$.
Since $q\le b/c_0$, and $c_0\ge12K_1/(\gamma\lambda)$ and $c_0\ge5C/\sqrt{\gamma\lambda}$ by its definition,
\begin{align*}
\frac{3qK_1}b\le\frac{3K_1}{c_0}\le\frac{\gamma\lambda}4,
\qquad
\frac{3q^2C^2}{b^2}\le\frac{3C^2}{c_0^2}\le\frac{3\gamma\lambda}{25}\le\frac{\gamma\lambda}4 .
\end{align*}
(The range $1\le q\le b/c_0$ is nonempty if and only if $b\ge c_0$; Corollary~\ref{cor:restart} chooses $b$ accordingly.)
Summing~\eqref{e:epoch-g} over $t\le q$ and using these two bounds,
\begin{align} \label{e:epoch-gsum}
\sum_{t=1}^q\bbE\norm{g_t}^2 \le \frac{3q\sigma^2}{b_0}+\frac{\gamma\lambda}2S.
\end{align}
The last step of the epoch needs no separate treatment: Algorithm~\ref{alg:exact} sets $d_q=\gamma\Delta_q$ in step~2(c) and replaces it only in step~2(a) of the next iteration, so Lemma~\ref{lem:descent} and the identity $\nabla\phi(w_t)=\gamma\Delta_t-g_t$ hold for $t=q$ as well.
Summing Lemma~\ref{lem:descent} over the epoch and using~\eqref{e:epoch-gsum},
\begin{align*}
\frac\lambda2S \le \bbE\big[\phi(\bar w)-\phi(w_q)\big]+\frac1{2\gamma}\sum_{t=1}^q\bbE\norm{g_t}^2 \le \bbE\big[\phi(\bar w)-\phi(w_q)\big]+\frac{3q\sigma^2}{2\gamma b_0}+\frac\lambda4S,
\end{align*}
and since $S<\infty$,
\begin{align*}
\frac\lambda4S \le \bbE\big[\phi(\bar w)-\phi(w_q)\big]+\frac{3q\sigma^2}{2\gamma b_0}.
\end{align*}

\pstep{All epochs.}
Return to the global index $t$, and let $S_T := \sum_{t=1}^T\bbE\norm{\Delta_t}^2$ be the sum of $S$ over the $T/q$ epochs.
Summing the last bound over the epochs, the function values telescope to at most $\phi(w_0)-\phi^*=\Delta_\phi$, and
\begin{align*}
\frac{S_T}T \le \frac{4\Delta_\phi}{\lambda T}+\frac{6\sigma^2}{\gamma\lambda b_0}.
\end{align*}
Summing~\eqref{e:epoch-gsum} over the epochs,
\begin{align*}
\frac1T\sum_{t=1}^T\bbE\norm{g_t}^2 \le \frac{3\sigma^2}{b_0}+\frac{\gamma\lambda}2\cdot\frac{S_T}T.
\end{align*}

\pstep{Gradient norm.}
Since $\nabla\phi(w_t) = \gamma\Delta_t-g_t$, we have $\norm{\nabla\phi(w_t)}^2\le2\gamma^2\norm{\Delta_t}^2+2\norm{g_t}^2$.
Averaging over $t$ and using the two bounds above and $\lambda\le\gamma$,
\begin{align*}
\frac1T\sum_{t=1}^T\bbE\norm{\nabla\phi(w_t)}^2
&\le (2\gamma^2+\gamma\lambda)\,\frac{S_T}T+\frac{6\sigma^2}{b_0}
\le 3\gamma^2\,\frac{S_T}T+\frac{6\sigma^2}{b_0} \\
&\le \frac{12\gamma^2\Delta_\phi}{\lambda T}+\frac{18\gamma\sigma^2}{\lambda b_0}+\frac{6\sigma^2}{b_0}
= \frac{12\rho\gamma\Delta_\phi}T+\frac{(18\rho+6)\,\sigma^2}{b_0},
\end{align*}
and $18\rho+6\le24\rho$ because $\rho=\gamma/\lambda\ge1$.
\end{proof}

\paragraph{Sample complexity.}
Theorem~\ref{thm:restart} leaves $b$, $b_0$, $q$ and $T$ free. Choosing them to minimize the number of samples gives the following.

\begin{corollary}[Sample complexity with restarts] \label{cor:restart}
Let Assumption~\ref{as:main} hold, $a=0$ and $\gamma\le\beta$, and let
\begin{align} \label{e:eps-small}
\epsilon\le\sigma\cdot\min\Big\{\sqrt{\frac{48}{c_0}},\ \sqrt{\frac{3c_0}4}\,\frac{\lambda^2}{\beta^2}\Big\}.
\end{align}
Take $b_0 = \lceil48\rho\sigma^2/\epsilon^2\rceil$, $b = \lceil\sqrt{c_0b_0}\,\rceil$, $q = \lfloor b/c_0\rfloor$, and let $T$ be the smallest positive multiple of $q$ with $T\ge24\rho\gamma\Delta_\phi/\epsilon^2$.
Then $\frac1T\sum_{t=1}^T\bbE\norm{\nabla\phi(w_t)}^2\le\epsilon^2$, so an iterate $w_\tau$ with $\tau$ drawn uniformly from $\{1,\dots,T\}$ satisfies $\bbE\norm{\nabla\phi(w_\tau)}^2\le\epsilon^2$.
Moreover,
\begin{align} \label{e:bT-restart}
\sqrt{48\rho c_0}\;\frac\sigma\epsilon \le b \le 14\sqrt{\rho c_0}\;\frac\sigma\epsilon,
\qquad
\frac{24\rho\gamma\Delta_\phi}{\epsilon^2} \le T \le \frac{24\rho\gamma\Delta_\phi}{\epsilon^2}+14\sqrt{\frac\rho{c_0}}\;\frac\sigma\epsilon ,
\end{align}
and the total number of samples is at most
\begin{align*}
1008\,\frac{\rho^{3/2}\sqrt{c_0}\;\gamma\Delta_\phi\,\sigma}{\epsilon^3}+588\,\frac{\rho\,\sigma^2}{\epsilon^2}.
\end{align*}
\end{corollary}
\begin{proof}
\pstep{Conditions of Theorem~\ref{thm:restart}.}
Since $\gamma\le\beta$ and $\lambda\le\gamma$, the definitions~\eqref{e:K12} and~\eqref{e:rho-c0} give $c_0\ge12K_1/(\gamma\lambda)\ge3012\beta^2/\gamma^2\ge96$, so~\eqref{e:eps-small} implies $\epsilon^2\le48\sigma^2/c_0\le\sigma^2/2$.
Hence $b_0\ge48\rho\sigma^2/\epsilon^2\ge96$, and
\begin{align*}
b\ge\sqrt{c_0b_0}\ge\sqrt{48\rho c_0}\,\frac\sigma\epsilon\ge\sqrt{48c_0}\,\frac\sigma\epsilon,
\end{align*}
using $\rho\ge1$.
By~\eqref{e:eps-small}, the right-hand side is at least $c_0$ and at least $8\beta^2/\lambda^2$.
So $q\ge1$, $q\le b/c_0$ and $b\ge8\beta^2/\lambda^2$, and Theorem~\ref{thm:restart} applies.
Its two terms are at most $\epsilon^2/2$ each, by the choices of $T$ and $b_0$.

\pstep{Bounds on $b$ and $T$.}
The lower bound on $b$ was shown in the previous step, and the lower bound on $T$ holds by the choice of $T$.
For the upper bound on $b$, recall that $\epsilon^2\le\sigma^2/2$ and $\rho\ge1$, so $\rho\sigma^2/\epsilon^2\ge2\ge1$ and
\begin{align*}
b_0\le\frac{48\rho\sigma^2}{\epsilon^2}+1\le\frac{49\rho\sigma^2}{\epsilon^2}.
\end{align*}
Since also $c_0b_0\ge1$,
\begin{align*}
b\le\sqrt{c_0b_0}+1\le2\sqrt{c_0b_0}\le14\sqrt{\rho c_0}\,\frac\sigma\epsilon .
\end{align*}
Finally, $T$ is the smallest positive multiple of $q$ that is at least $24\rho\gamma\Delta_\phi/\epsilon^2$, so it exceeds this value by at most $q$, and
\begin{align*}
q\le\frac b{c_0}\le14\sqrt{\frac\rho{c_0}}\;\frac\sigma\epsilon .
\end{align*}

\pstep{Sample count.}
There are $T/q$ epochs, each with one batch of size $b_0$, and $T$ steps, each with a minibatch of size $b$, so the total is $N_{\rm tot} := T(b+b_0/q)$.
Since $b/c_0\ge1$, $q\ge b/(2c_0)$, and since $b^2\ge c_0b_0$, $b_0/q\le2c_0b_0/b\le2b$; hence $N_{\rm tot}\le3Tb$.
By the previous step, $T\le24\rho\gamma\Delta_\phi/\epsilon^2+q$ and $qb\le b^2/c_0\le196\rho\sigma^2/\epsilon^2$, so
\begin{align*}
N_{\rm tot}\le3Tb\le3\cdot24\,\frac{\rho\gamma\Delta_\phi}{\epsilon^2}\cdot14\sqrt{\rho c_0}\,\frac\sigma\epsilon+3\cdot196\,\frac{\rho\sigma^2}{\epsilon^2},
\end{align*}
which is the claim.
\end{proof}

The choice of $b$ balances the two parts of the count $T(b+b_0/q)\approx T(b+c_0b_0/b)$, and gives $b\asymp\sigma/\epsilon$.
Condition~\eqref{e:eps-small} is needed because this $b$ grows as $\epsilon$ decreases, while the requirements $b\ge8\beta^2/\lambda^2$ and $b\ge c_0$ of Theorem~\ref{thm:restart} (the latter so that $q\ge1$) do not depend on $\epsilon$; it describes the regime of interest, since the $\epsilon^{-3}$ rate concerns small $\epsilon$.
The assumption $\gamma\le\beta$ only simplifies the bookkeeping: it gives $c_0\ge96$, so that rounding $b_0$ and $b$ up to integers costs at most constant factors. It covers the whole range $\gamma\in(\alpha,\beta]$ used in this paper.
In $\epsilon$, $\Delta_\phi$ and $\sigma$, both terms have the orders known for explicit variance-reduced methods with restarts, such as SPIDER~\cite{FangEtAl18} and SpiderBoost~\cite{WangEtAl19SpiderBoost}; explicit STORM~\cite{CutkoskyOrabona19} has the same dependence on $\epsilon$ up to logarithmic factors.
The constant $c_0$ depends only on $\beta/\lambda$ and $\gamma/\lambda$; the next corollary makes the dependence on $\gamma$ explicit.

\begin{corollary}[Sample complexity for $\gamma$ near $\alpha$] \label{cor:sharp}
Let Assumption~\ref{as:main} hold, $a=0$, $2\alpha\le\gamma\le\beta$ and $\epsilon\le\sigma\gamma/(12\beta)$, and take $b_0$, $b$, $q$ and $T$ as in Corollary~\ref{cor:restart}.
Then $\frac1T\sum_{t=1}^T\bbE\norm{\nabla\phi(w_t)}^2\le\epsilon^2$,
\begin{align*}
380\,\frac\beta\gamma\cdot\frac\sigma\epsilon\le b\le1537\,\frac\beta\gamma\cdot\frac\sigma\epsilon,
\qquad
\frac{24\gamma\Delta_\phi}{\epsilon^2}\le T\le\frac{48\gamma\Delta_\phi}{\epsilon^2}+\frac{\gamma\sigma}{\beta\epsilon},
\end{align*}
and the total number of samples is at most
\begin{align*}
2.22\cdot10^5\,\frac{\beta\Delta_\phi\,\sigma}{\epsilon^3}+1176\,\frac{\sigma^2}{\epsilon^2}.
\end{align*}
\end{corollary}
\begin{proof}
\pstep{Bounds on $c_0$.}
Since $\gamma\ge2\alpha$, $\lambda=\gamma-\alpha\ge\gamma/2$ and $\rho=\gamma/\lambda\le2$.
With $K_1=251\beta^2$ and $C=2\beta^2/\lambda$, the definition~\eqref{e:rho-c0} of $c_0$ and $\gamma/2\le\lambda\le\gamma$ give
\begin{align} \label{e:c0-range}
\frac{3012\beta^2}{\gamma^2}\le c_0=\max\Big\{\frac{3012\beta^2}{\gamma\lambda},\ \frac{10\beta^2}{\lambda\sqrt{\gamma\lambda}}\Big\}\le\max\Big\{\frac{6024\beta^2}{\gamma^2},\ \frac{10\cdot2^{3/2}\beta^2}{\gamma^2}\Big\}=\frac{6024\beta^2}{\gamma^2}.
\end{align}

\pstep{Condition on $\epsilon$.}
By these bounds and $\lambda\ge\gamma/2$, the two quantities in the minimum in~\eqref{e:eps-small} satisfy
\begin{align*}
\sqrt{\frac{48}{c_0}} &\ge \sqrt{\frac{48}{6024}}\;\frac\gamma\beta \ge \frac{\gamma}{12\beta}, \\
\sqrt{\frac{3c_0}4}\;\frac{\lambda^2}{\beta^2} &\ge \sqrt{2259}\;\frac\beta\gamma\cdot\frac{\gamma^2}{4\beta^2} \ge \frac{11\gamma}{\beta}.
\end{align*}
Hence $\epsilon\le\sigma\gamma/(12\beta)$ implies~\eqref{e:eps-small}, and Corollary~\ref{cor:restart} applies; it gives the bound on the average squared gradient norm.

\pstep{Sample count.}
Since $\rho\le2$, the coefficients in the sample count of Corollary~\ref{cor:restart} satisfy
\begin{align*}
1008\,\rho^{3/2}\sqrt{c_0}\;\gamma \le 1008\cdot2^{3/2}\sqrt{6024}\;\beta \le 2.22\cdot10^5\,\beta,
\qquad
588\,\rho\le1176 .
\end{align*}

\pstep{Bounds on $b$ and $T$.}
We substitute $1\le\rho\le2$ and the bounds~\eqref{e:c0-range} on $c_0$ into~\eqref{e:bT-restart}.
The bounds on $b$ follow from $\sqrt{48\cdot3012}\ge380$ and $14\sqrt{2\cdot6024}\le1537$.
The bounds on $T$ follow from $24\le24\rho\le48$ and
\begin{align*}
14\sqrt{\frac\rho{c_0}}\;\frac\sigma\epsilon \le 14\sqrt{\frac2{3012}}\;\frac{\gamma\sigma}{\beta\epsilon} \le \frac{\gamma\sigma}{\beta\epsilon}. & \qedhere
\end{align*}
\end{proof}

The numerical constants are not optimized.
The point is that the total number of samples, of order $\beta\Delta_\phi\sigma/\epsilon^3+\sigma^2/\epsilon^2$, does not depend on $\gamma\in[2\alpha,\beta]$, because $K_1$ does not depend on $\lambda$ and $c_0$ is therefore of order $\beta^2/\gamma^2$, while the number $T$ of steps, and with it the number of communication rounds of a distributed implementation, is proportional to $\gamma$; the minibatch grows as $\beta/\gamma$ to compensate.
At $\gamma=2\alpha$ the condition on $\epsilon$ reads $\epsilon\le\sigma\alpha/(6\beta)$.
Corollary~\ref{cor:inexact} gives the same orders for inexact solves, with larger numerical constants, and Section~\ref{sec:distributed} turns the count of steps into a count of rounds.

\paragraph{Relation to lower bounds.}
For mean-squared smooth problems with constant $\beta$, \cite[Theorem~3]{ArjevaniEtAl23} shows that stochastic first-order methods need
\begin{align*}
\Omega\Big(\frac{\beta\Delta_\phi\,\sigma}{\epsilon^3}+\frac{\sigma^2}{\epsilon^2}\Big)
\end{align*}
samples when $\epsilon\lesssim\sqrt{\beta\Delta_\phi}$, and explicit methods such as SPIDER~\cite{FangEtAl18} and SpiderBoost~\cite{WangEtAl19SpiderBoost} attain this rate.
The sample complexity of Corollary~\ref{cor:sharp} is of the same order.
The lower bound does not formally cover our method, which queries the same samples adaptively and works under the stronger assumption~\ref{as:smooth}; Appendix~\ref{app:lower} gives the details.
When we call this rate or sample complexity optimal, we therefore mean optimal in the oracle model of~\cite{ArjevaniEtAl23}.

\subsection{Variance reduction with a forgetting factor}
\label{sec:forget}
A forgetting factor $a\in(0,1]$ discards the accumulated error continuously instead of periodically, and needs no restart batches.
Its analysis uses the same one-step results (Section~\ref{sec:onestep}); the sum over an epoch is replaced by a sum weighted geometrically by $(1-a)$, and the proofs are in Appendix~\ref{sec:storm}.

\begin{theorem}[Forgetting factor] \label{thm:storm}
Let Assumption~\ref{as:main} hold, $q=\infty$, $b\ge8\beta^2/\lambda^2$, $a\in(0,1]$ and $ab\ge c_0$. Then
\begin{align*}
\frac1T\sum_{t=1}^T\bbE\norm{\nabla\phi(w_t)}^2 \le \frac{12\rho\gamma\Delta_\phi}T+\frac{24\rho\,\sigma^2}{ab_0T}+\frac{24\rho K_2\,a\sigma^2}b+\frac{96\rho\,\beta^2\sigma^2}{\lambda^2b^2}.
\end{align*}
\end{theorem}

The parameter $1/a$ plays the role of the epoch length $q$.
To see this, unroll the recursion~\eqref{e:rec}, where $g_0=d_0-\nabla\phi(w_0)$ is the error of the initial batch:
\begin{align} \label{e:unroll}
g_t = (1-a)^t g_0+\sum_{\tau=1}^t(1-a)^{t-\tau}\,V_\tau ,
\end{align}
with the convention $0^0=1$ when $a=1$.
The increment made $s$ steps ago enters the current error with weight $(1-a)^s\le e^{-as}$, which is negligible once $s$ is several times $1/a$, and the weights of all past increments sum to at most $1/a$.
The estimator thus remembers about the last $1/a$ increments, whereas with restarts it remembers, with weight one, the increments since the last restart, of which there are at most $q$.
With $1/a$ in place of $q$, the condition $q\le b/c_0$ of Theorem~\ref{thm:restart} becomes $ab\ge c_0$.

Two terms appear that restarts avoid: the fraction $a$ of fresh gradient noise that enters at each step (the term $a\sigma^2/b$), and its contribution to the bias (the term $\beta^2\sigma^2/(\lambda^2b^2)$).
Choosing the parameters to minimize the number of samples gives the counterpart of Corollary~\ref{cor:sharp}.

\begin{corollary}[Sample complexity with a forgetting factor] \label{cor:storm}
Let Assumption~\ref{as:main} hold, $q=\infty$, $2\alpha\le\gamma\le\beta$ and $\epsilon\le\sigma\gamma/\beta$, and let $c_1 := \sqrt{96\rho K_2c_0}$.
Take $b = \lceil c_1\sigma/\epsilon\rceil$, $a = c_0/b$, $T = \max\{\lceil48\rho\gamma\Delta_\phi/\epsilon^2\rceil,\ \lceil1/a\rceil\}$ and $b_0 = \lceil96\rho\sigma^2/(aT\epsilon^2)\rceil$.
Then $\frac1T\sum_{t=1}^T\bbE\norm{\nabla\phi(w_t)}^2\le\epsilon^2$,
\begin{align*}
6000\,\frac\beta\gamma\cdot\frac\sigma\epsilon\le b\le12200\,\frac\beta\gamma\cdot\frac\sigma\epsilon,
\qquad
\frac{48\gamma\Delta_\phi}{\epsilon^2}\le T\le\frac{96\gamma\Delta_\phi}{\epsilon^2}+\frac{4\gamma\sigma}{\beta\epsilon},
\end{align*}
and the total number of samples is at most
\begin{align*}
1.18\cdot10^6\,\frac{\beta\Delta_\phi\,\sigma}{\epsilon^3}+5\cdot10^4\,\frac{\sigma^2}{\epsilon^2}.
\end{align*}
\end{corollary}

These are the same orders as with restarts, with larger numerical constants.

\paragraph{Combining the two mechanisms.}
Restarts and a forgetting factor $a>0$ can be used together, but our bounds show no benefit in doing so.
With restarts, $a=0$ already gives the $\epsilon^{-3}$ rate (Corollary~\ref{cor:restart}), and $a>0$ adds to each increment the terms of Lemmas~\ref{lem:bias} and~\ref{lem:fluct} that are proportional to $a$.
In return, the forgetting factor would permit epochs longer than $b/c_0$, but only if $ab\ge c_0$, and then the restarts are not needed at all (Theorem~\ref{thm:storm}).

%% file: 3_distributed.tex
\section{Inexact solves and distributed implementation}
\label{sec:inexact}

In the convex setting, minibatch-prox is attractive for distributed optimization~\cite{WangWangSrebro17}: the minibatch is split across $m$ machines, each subproblem is solved approximately by a communication-efficient distributed solver, and larger minibatches mean fewer outer iterations, at the cost of more memory per machine.
This section shows that this structure carries over to the nonconvex, variance-reduced setting, but with a limit on how far the number of outer iterations can be reduced (Section~\ref{sec:distributed}).
Section~\ref{sec:inexact-solves} shows that the guarantees of Section~\ref{sec:analysis} survive inexact solves, with an accuracy that can be checked on the minibatch, and Section~\ref{sec:inner-cost} counts the cost of the inner solves and relates the method to explicit SARAH, which corresponds to a single inner gradient step.
Section~\ref{sec:distributed} describes the communication and memory of a distributed implementation and two distributed inner solvers, and Section~\ref{sec:tradeoff} compares the resulting trade-offs with those of explicit variance-reduced methods.

\subsection{Inexact solves}
\label{sec:inexact-solves}
In practice each subproblem is solved only approximately, by an inner solver started at the previous iterate.
Algorithm~\ref{alg:inexact} makes this precise.
It differs from Algorithm~\ref{alg:exact} in two places: the inner solver stops by a test that can be checked on the minibatch, and the estimator is computed from the gradient formula~\eqref{e:dt} instead of being read off from the step.

\begin{algorithm}[t]
\caption{Tilted minibatch-prox with inexact solves}
\label{alg:inexact}
Parameters as in Algorithm~\ref{alg:exact}, an inner solver for strongly convex finite sums that is admissible in the sense of Section~\ref{sec:inexact-solves}, and the accuracy $\theta := \min\{\lambda/4,\ \beta/(4b)\}$.
\begin{enumerate}
\item Set $\tilde w_0 := w_0$, draw a batch $\mathcal{B}_0$ of size $b_0$ and set $\tilde d_0 := \frac1{b_0}\sum_{\xi\in\mathcal{B}_0}\nabla\ell(\tilde w_0,\xi)$.
\item For $t=1,2,\dots,T$:
\begin{enumerate}
\item If $q<\infty$ and $t-1$ is a positive multiple of $q$, draw a fresh batch $\mathcal{B}_0$ of size $b_0$ and reset $\tilde d_{t-1} := \frac1{b_0}\sum_{\xi\in\mathcal{B}_0}\nabla\ell(\tilde w_{t-1},\xi)$.
\item Draw $\mathcal{B}_t$ of size $b$, and let $\HG_t$ be the objective in~\eqref{e:alg} with $\tilde w_{t-1}$ and $\tilde d_{t-1}$ in place of $w_{t-1}$ and $d_{t-1}$. Run the inner solver on $\HG_t$ from $\tilde w_{t-1}$, and stop at the first checked iterate $w$ with
\begin{align*}
\norm{\nabla\HG_t(w)}\le\theta\norm{w-\tilde w_{t-1}}.
\end{align*}
Set $\tilde w_t:=w$.
\item Set $\tilde d_t := \nabla\hphi_t(\tilde w_t)+(1-a)\big(\tilde d_{t-1}-\nabla\hphi_t(\tilde w_{t-1})\big)$.
\end{enumerate}
\end{enumerate}
\end{algorithm}

\begin{table}[t]
\centering
\caption{Symbols for exact and inexact solves. In Section~\ref{sec:inexact}, the subproblem $\HG_t$ and the population objects $h_t$, $\hf_t$, $f_t$, $G_t$, $w_t^*$ of Table~\ref{tab:losses} are those of the run of Algorithm~\ref{alg:inexact}, centered at $\tilde w_{t-1}$ and tilted with $\tilde d_{t-1}$.}
\label{tab:exact-inexact}
\small
\setlength{\tabcolsep}{12pt}
\renewcommand{\arraystretch}{1.2}
\begin{tabular}{lll}
\toprule
 & Exact solves (Algorithm~\ref{alg:exact}) & Inexact solves (Algorithm~\ref{alg:inexact}) \\
\midrule
iterate & $w_t = \argmin_w\HG_t(w)$ & $\tilde w_t$, the inner solver's output \\
step & $\Delta_t = w_{t-1}-w_t$ & $\tilde\Delta_t = \tilde w_{t-1}-\tilde w_t$ \\
estimator & $d_t = \gamma\Delta_t$ & $\tilde d_t$, step~2(c) \\
estimator error & $g_t = d_t-\nabla\phi(w_t)$ & $\tilde g_t = \tilde d_t-\nabla\phi(\tilde w_t)$ \\
error increment & $V_t = \nabla\hf_t(w_t)-\nabla f_t(w_t)$ & $\tilde V_t = \nabla\hf_t(\tilde w_t)-\nabla f_t(\tilde w_t)$ \\
exact minimizer of $\HG_t$ & $w_t$, the iterate & $\hat w_t$, not an iterate \\
residual $\nabla\HG_t$ at the iterate & $\0$ & $r_t = \nabla\HG_t(\tilde w_t)$ \\
\bottomrule
\end{tabular}
\end{table}

\paragraph{Two sets of symbols.}
The analysis compares the run of Algorithm~\ref{alg:inexact} with the exact minimizers of its own subproblems, so it uses two sets of symbols (Table~\ref{tab:exact-inexact}).
A tilde marks the quantities of the run itself, which are defined as in Section~\ref{sec:analysis} with the solver's output $\tilde w_t$ in place of the exact minimizer.
A hat marks exact minimizers: $\hat w_t := \argmin_w\HG_t(w)$, where $\HG_t$ is the subproblem that Algorithm~\ref{alg:inexact} actually solves at step $t$, centered at $\tilde w_{t-1}$ and tilted with $\tilde d_{t-1}$.
The point $\hat w_t$ is an iterate of neither algorithm, but Lemma~\ref{lem:stab} applies to it, and the analysis transfers its stability to $\tilde w_t$.
In the same way, $\hat w^{(i)}$ is the exact minimizer of the subproblem with $\xi_i$ replaced, and $\tilde w^{(i)}$ is the solver's output on that batch.
The two sets are linked by the residual of the solve,
\begin{align*}
r_t := \nabla\HG_t(\tilde w_t),
\end{align*}
which is zero if and only if $\tilde w_t=\hat w_t$.
Since $\HG_t$ is $\lambda$-strongly convex and $\nabla\HG_t(\hat w_t)=\0$, the residual bounds the distance between the two points:
\begin{align} \label{e:dist-res}
\lambda\norm{\tilde w_t-\hat w_t}\le\norm{r_t} .
\end{align}
The guarantees of this section bound $\frac1T\sum_{t=1}^T\bbE\norm{\nabla\phi(\tilde w_t)}^2$.

\paragraph{The gradient estimator.}
Step~2(c) evaluates the gradient formula~\eqref{e:dt} at the solver's output, that is, $\tilde d_t=\nabla\hf_t(\tilde w_t)$.
Since $\HG_t(w)=\hf_t(w)+\frac\gamma2\norm{w-\tilde w_{t-1}}^2$,
\begin{align} \label{e:dt-rec}
\tilde d_t = \nabla\HG_t(\tilde w_t)+\gamma(\tilde w_{t-1}-\tilde w_t) = r_t+\gamma\tilde\Delta_t .
\end{align}
Thus the estimator differs from $\gamma\tilde\Delta_t$, the value read off from the step, by the residual; for exact solves the two agree.
The estimator costs nothing beyond the stopping rule: by~\eqref{e:dt-rec}, step~2(c) can be carried out with the gradient $\nabla\HG_t(\tilde w_t)$ that the last check in step~2(b) has already evaluated, without computing $\nabla\hphi_t(\tilde w_t)$ separately.

\paragraph{Descent and error recursion.}
We analyze one step in the same order as in Section~\ref{sec:onestep}: descent, the error recursion, and the bias and fluctuation of the error increment.
With inexact solves, the first two results still hold for every realization of the samples, whatever the accuracy of the solve.
In the descent inequality, the residual appears as an additional error term.

\begin{lemma}[Descent with a residual] \label{lem:descent-inexact}
With the estimator~\eqref{e:dt-rec}, for every $t$ and every realization of the samples,
\begin{align*}
\frac\lambda2\norm{\tilde\Delta_t}^2\le\phi(\tilde w_{t-1})-\phi(\tilde w_t)+\frac1\gamma\big(\norm{r_t}^2+\norm{\tilde g_t}^2\big) .
\end{align*}
\end{lemma}
\begin{proof}
As in the proof of Lemma~\ref{lem:descent}, $\phi$ is $\alpha$-weakly convex, so
\begin{align} \label{e:wc-inexact}
\phi(\tilde w_{t-1})\ge\phi(\tilde w_t)+\big\langle\nabla\phi(\tilde w_t),\tilde\Delta_t\big\rangle-\frac\alpha2\norm{\tilde\Delta_t}^2 .
\end{align}
By the definition of $\tilde g_t$ and by~\eqref{e:dt-rec},
\begin{align*}
\nabla\phi(\tilde w_t) = \tilde d_t-\tilde g_t = \gamma\tilde\Delta_t+r_t-\tilde g_t,
\qquad\text{so}\qquad
\big\langle\nabla\phi(\tilde w_t),\tilde\Delta_t\big\rangle = \gamma\norm{\tilde\Delta_t}^2+\big\langle r_t-\tilde g_t,\tilde\Delta_t\big\rangle .
\end{align*}
Compared with Lemma~\ref{lem:descent}, the only new term is $r_t$ in the inner product.
By Young's inequality $\langle x,y\rangle\ge-\frac1{2\gamma}\norm{x}^2-\frac\gamma2\norm{y}^2$ and $\norm{r_t-\tilde g_t}^2\le2\norm{r_t}^2+2\norm{\tilde g_t}^2$,
\begin{align*}
\big\langle r_t-\tilde g_t,\tilde\Delta_t\big\rangle\ge-\frac1\gamma\big(\norm{r_t}^2+\norm{\tilde g_t}^2\big)-\frac\gamma2\norm{\tilde\Delta_t}^2 .
\end{align*}
Substituting the last two displays into~\eqref{e:wc-inexact} gives
\begin{align*}
\phi(\tilde w_{t-1})-\phi(\tilde w_t)\ge\frac{\gamma-\alpha}2\norm{\tilde\Delta_t}^2-\frac1\gamma\big(\norm{r_t}^2+\norm{\tilde g_t}^2\big),
\end{align*}
which is the claim, since $\gamma-\alpha=\lambda$.
\end{proof}

The estimator error $\tilde g_t$ follows the same recursion as in Lemma~\ref{lem:rec}, and the residual does not appear in it.

\begin{lemma}[Error recursion with inexact solves] \label{lem:rec-inexact}
For every $t$,
\begin{align} \label{e:rec-inexact}
\tilde g_t=(1-a)\,\tilde g_{t-1}+\tilde V_t,\qquad \tilde V_t := \nabla\hf_t(\tilde w_t)-\nabla f_t(\tilde w_t),
\end{align}
where $\hf_t$ and $f_t$ are the tilted minibatch and population losses of step $t$ of Algorithm~\ref{alg:inexact} (Table~\ref{tab:exact-inexact}).
\end{lemma}
\begin{proof}
We follow the proof of Lemma~\ref{lem:rec} and compute $\nabla G_t(\tilde w_t)$ in two ways.
First, by the definition of $G_t$, then by~\eqref{e:dt-rec} in the form $\gamma\tilde\Delta_t=\tilde d_t-r_t$ and the definitions of $\tilde g_{t-1}$ and $\tilde g_t$,
\begin{align} \label{e:recA}
\nabla G_t(\tilde w_t) = \nabla\phi(\tilde w_t)+(1-a)\big(\tilde d_{t-1}-\nabla\phi(\tilde w_{t-1})\big)-\gamma\tilde\Delta_t
= (1-a)\tilde g_{t-1}-\tilde g_t+r_t .
\end{align}
Second, $\HG_t-G_t=\hf_t-f_t$, because the two objectives share the proximal term, and $\nabla\HG_t(\tilde w_t)=r_t$, so
\begin{align} \label{e:recB}
\nabla G_t(\tilde w_t) = \nabla\HG_t(\tilde w_t)-\big(\nabla\hf_t(\tilde w_t)-\nabla f_t(\tilde w_t)\big) = r_t-\tilde V_t .
\end{align}
Comparing~\eqref{e:recA} and~\eqref{e:recB}, the residual $r_t$ appears on both sides and cancels, which gives~\eqref{e:rec-inexact}.
\end{proof}

Two quantities remain to be bounded: the residual $r_t$ in Lemma~\ref{lem:descent-inexact}, and the error increment $\tilde V_t$ in Lemma~\ref{lem:rec-inexact}.
Both bounds rest on a single condition on the accuracy of the inner solver. We first describe the solvers that we allow.

\paragraph{The inner solver.}
The inner solver may be randomized. We call it \emph{admissible} if its output at step $t$ is a fixed function of
\begin{itemize}
\item the previous iterate $\tilde w_{t-1}$ and the previous estimate $\tilde d_{t-1}$, which are fixed given the past;
\item the samples of $\mathcal{B}_t$, in their positions; and
\item internal randomness $\omega$, drawn afresh at each step, independently of the past and of the samples.
\end{itemize}
The stopping time of step~2(b) is part of this function.
Accelerated gradient descent, which is deterministic, and distributed SVRG (DSVRG, Section~\ref{sec:distributed}), whose random order of the samples and sampled indices are part of $\omega$, are admissible.
For inexact solves, $\bbE_t$ averages over $\omega$ as well as over $\mathcal{B}_t$, and the perturbed output $\tilde w^{(i)}$ is computed with the same $\omega$ as $\tilde w_t$.

\paragraph{The residual condition.}
Beyond admissibility, the analysis uses the solver only through the size of the residual relative to the step: conditionally on the past, $\bbE_t\norm{\tilde\Delta_t}^2$ is finite and
\begin{align} \label{e:RC}
\bbE_t\norm{r_t}^2\le\theta^2\,\bbE_t\norm{\tilde\Delta_t}^2,
\qquad\text{hence}\qquad
\bbE_t\norm{\tilde w_t-\hat w_t}^2\le\frac{\theta^2}{\lambda^2}\,\bbE_t\norm{\tilde\Delta_t}^2,
\end{align}
where the second bound follows from the first by~\eqref{e:dist-res}.
We call~\eqref{e:RC} the \emph{residual condition}.
The two parts of $\theta=\min\{\lambda/4,\ \beta/(4b)\}$ serve different purposes: $\theta\le\lambda/4$ keeps the residual small enough not to spoil descent, and $\theta\le\beta/(4b)$ is needed only for the bias and fluctuation bounds below, where its role is explained.
The stopping rule of Algorithm~\ref{alg:inexact} enforces a pointwise version of the residual condition (Lemma~\ref{lem:stop}). Appendix~\ref{app:budget} shows that a number of inner iterations fixed in advance from the solver's convergence guarantee also meets it, in expectation.

\paragraph{Bias and fluctuation.}
Under the residual condition, the error increment satisfies the bounds of Lemmas~\ref{lem:bias} and~\ref{lem:fluct} with larger constants.
As with exact solves, only the fluctuation bound needs a condition on the minibatch size.

\begin{lemma}[Bias of one increment, inexact solves] \label{lem:bias-inexact}
Let $\tilde w_t$ be computed by an admissible inner solver that satisfies the residual condition~\eqref{e:RC}, and let $\tilde d_t$ be given by~\eqref{e:dt-rec}. Then, with $C=2\beta^2/\lambda$ as in Lemma~\ref{lem:bias},
\begin{align} \label{e:bias-inexact}
\norm{\bbE_t\tilde V_t} \le \frac{2C}b\,\big(\bbE_t\norm{\tilde\Delta_t}^2\big)^{1/2}+\frac{\sqrt2\,a\beta\sigma}{\lambda b}.
\end{align}
\end{lemma}

\begin{lemma}[Fluctuation of one increment, inexact solves] \label{lem:fluct-inexact}
Let $b\ge16\beta^2/\lambda^2$, and let $\tilde w_t$ and $\tilde d_t$ be as in Lemma~\ref{lem:bias-inexact}. Then, with $K_1$ and $K_2$ as in~\eqref{e:K12},
\begin{align} \label{e:var-inexact}
\bbE_t\norm{\tilde V_t}^2 \le \frac{4K_1}b\,\bbE_t\norm{\tilde\Delta_t}^2+\frac{2K_2\,a^2\sigma^2}b.
\end{align}
\end{lemma}

Both proofs are in Appendix~\ref{app:sharp-inexact}. They follow those of Lemmas~\ref{lem:bias} and~\ref{lem:fluct}, with one new step: the replace-one distance of the solver's output is compared with that of the exact minimizer,
\begin{align*}
\norm{\tilde w_t-\tilde w^{(i)}}\le\underbrace{\norm{\tilde w_t-\hat w_t}}_{\text{solver error}}+\underbrace{\norm{\hat w_t-\hat w^{(i)}}}_{\text{stability}}+\underbrace{\norm{\hat w^{(i)}-\tilde w^{(i)}}}_{\text{solver error}} .
\end{align*}
The middle term is of order $1/b$ by Lemma~\ref{lem:stab}, and the bound $\theta\le\beta/(4b)$ in the residual condition makes the two solver errors of the same order, in mean square.
Hence the bounds keep the form of~\eqref{e:bias} and~\eqref{e:var}, with larger constants and a stronger condition on $b$.
In~\eqref{e:bias}, the mean length of the step is also replaced by its root mean square, which is at least as large. This costs nothing: the proofs of the theorems use~\eqref{e:bias} only after squaring, where $(\bbE_t\norm{\Delta_t})^2\le\bbE_t\norm{\Delta_t}^2$ is used anyway.

\paragraph{The stopping rule.}
Lemmas~\ref{lem:bias-inexact} and~\ref{lem:fluct-inexact} assume the residual condition~\eqref{e:RC}. It remains to show that Algorithm~\ref{alg:inexact} meets it.
The residual is observable, so a relative bound on it can be checked at any iterate. This is the adaptive stationarity condition that 4WD-Catalyst uses for its proximal subproblems, with tolerance $\theta$ in place of the proximal parameter~\cite{PaquetteEtAl18}.

\begin{lemma}[Checked stopping] \label{lem:stop}
In step~2(b) of Algorithm~\ref{alg:inexact}, that is, if the inner solver stops at the first checked iterate $w$ that satisfies
\begin{align} \label{e:S}
\norm{\nabla\HG_t(w)}\le\theta\,\norm{w-\tilde w_{t-1}},
\end{align}
and $\tilde w_t := w$, the following hold for every realization, not only in expectation.
\begin{enumerate}
\item[(i)] \emph{Residual.} $\norm{r_t}\le\theta\norm{\tilde\Delta_t}$; consequently, the residual condition~\eqref{e:RC} holds.
\item[(ii)] \emph{Sufficient descent.} With the estimator~\eqref{e:dt-rec},
\begin{align*}
\frac{7\lambda}{16}\norm{\tilde\Delta_t}^2\le\phi(\tilde w_{t-1})-\phi(\tilde w_t)+\frac1\gamma\norm{\tilde g_t}^2 .
\end{align*}
\end{enumerate}
\end{lemma}
\begin{proof}
\pstep{Residual.}
The bound $\norm{r_t}\le\theta\norm{\tilde\Delta_t}$ is~\eqref{e:S} at $w=\tilde w_t$.
Squaring it and taking $\bbE_t$ gives the inequality in~\eqref{e:RC}, which also requires $\bbE_t\norm{\tilde\Delta_t}^2$ to be finite.
By strong convexity and the bound on $r_t$ with $\theta\le\lambda/4$,
\begin{align} \label{e:step-res}
\lambda\norm{\tilde\Delta_t}\le\norm{\nabla\HG_t(\tilde w_{t-1})-\nabla\HG_t(\tilde w_t)}\le\norm{\nabla\HG_t(\tilde w_{t-1})}+\norm{r_t}\le\norm{\nabla\HG_t(\tilde w_{t-1})}+\frac\lambda4\norm{\tilde\Delta_t},
\end{align}
so $\frac{3\lambda}4\norm{\tilde\Delta_t}\le\norm{\nabla\HG_t(\tilde w_{t-1})}$.
The right-hand side has a finite second moment given the past, by~\ref{as:var}, because $\nabla\HG_t(\tilde w_{t-1})=a\nabla\hphi_t(\tilde w_{t-1})+(1-a)\tilde d_{t-1}$.

\pstep{Sufficient descent.}
The bound on $r_t$, $\theta\le\lambda/4$ and $\lambda\le\gamma$ give
\begin{align*}
\frac1\gamma\norm{r_t}^2\le\frac{\theta^2}\gamma\norm{\tilde\Delta_t}^2\le\frac{\lambda^2}{16\gamma}\norm{\tilde\Delta_t}^2\le\frac\lambda{16}\norm{\tilde\Delta_t}^2 ,
\end{align*}
and substituting this into Lemma~\ref{lem:descent-inexact} gives~(ii).
\end{proof}

\paragraph{Convergence.}
The one-step results above combine over many steps as in Sections~\ref{sec:restart} and~\ref{sec:forget}.

\begin{proposition}[Inexact solves] \label{prop:inexact}
Let Assumption~\ref{as:main} hold and $b\ge16\beta^2/\lambda^2$.
Run Algorithm~\ref{alg:inexact}, or, more generally, compute $\tilde w_t$ with any admissible inner solver that satisfies the residual condition~\eqref{e:RC}, for instance one stopped after a number of inner iterations fixed in advance (Appendix~\ref{app:budget}), and $\tilde d_t$ by~\eqref{e:dt-rec}.
\begin{enumerate}
\item[(a)] \emph{Restarts.} If $a=0$ and $1\le q\le b/(8c_0)$, then for $T$ a multiple of $q$,
\begin{align*}
\frac1T\sum_{t=1}^T\bbE\norm{\nabla\phi(\tilde w_t)}^2 \le \frac{22\rho\gamma\Delta_\phi}T+\frac{73\rho\,\sigma^2}{b_0}.
\end{align*}
\item[(b)] \emph{Forgetting factor.} If $q=\infty$, $a\in(0,1]$ and $ab\ge8c_0$, then
\begin{align*}
\frac1T\sum_{t=1}^T\bbE\norm{\nabla\phi(\tilde w_t)}^2 \le \frac{22\rho\gamma\Delta_\phi}T+\frac{73\rho\,\sigma^2}{ab_0T}+\frac{146\rho K_2\,a\sigma^2}b+\frac{292\rho\,\beta^2\sigma^2}{\lambda^2b^2}.
\end{align*}
\end{enumerate}
\end{proposition}

Compared with Theorems~\ref{thm:restart} and~\ref{thm:storm}, the minibatch must be twice as large relative to $\beta^2/\lambda^2$, the epoch length $q$ (respectively the memory $1/a$) must be shorter by a factor $8$, and the numerical constants are larger; the dependence on $T$, $b_0$, $b$ and $a$ is the same.
The sample complexity is therefore of the same order as with exact solves (Corollary~\ref{cor:inexact} below).
We prove~(a) below; as for Theorem~\ref{thm:storm}, the proof of~(b) follows the same lines and is in Appendix~\ref{sec:storm}.

\begin{proof}[Proof of~(a)]
All expectations are conditional on the past unless stated otherwise.
The proof of Theorem~\ref{thm:restart} uses four ingredients: the descent inequality, the error recursion, the expression of $\nabla\phi$ through the step and the error, and the bounds~\eqref{e:bias} and~\eqref{e:var} on the error increments.
We establish each under the residual condition~\eqref{e:RC}, which Algorithm~\ref{alg:inexact} meets by Lemma~\ref{lem:stop}, for every $a$, and then repeat the final computation with the new constants.

\pstep{Descent.} By~\eqref{e:RC} and $\theta^2\le\lambda^2/16\le\gamma\lambda/16$, $\frac1\gamma\bbE\norm{r_t}^2\le\frac\lambda{16}\bbE\norm{\tilde\Delta_t}^2$, so taking expectations in Lemma~\ref{lem:descent-inexact} gives (for Algorithm~\ref{alg:inexact}, the same inequality holds for every realization, by Lemma~\ref{lem:stop}(ii))
\begin{align} \label{e:descent-inexact-exp}
\frac{7\lambda}{16}\,\bbE\norm{\tilde\Delta_t}^2\le\bbE\big[\phi(\tilde w_{t-1})-\phi(\tilde w_t)\big]+\frac1\gamma\bbE\norm{\tilde g_t}^2 .
\end{align}

\pstep{Recursion.} By Lemma~\ref{lem:rec-inexact}, $\tilde g_t=(1-a)\tilde g_{t-1}+\tilde V_t$, the same recursion as in Lemma~\ref{lem:rec}.

\pstep{Gradient.} By the definition of $\tilde g_t$ and~\eqref{e:dt-rec}, $\nabla\phi(\tilde w_t)=\gamma\tilde\Delta_t+r_t-\tilde g_t$. With~\eqref{e:RC} and $\theta^2\le\gamma^2/16$,
\begin{align} \label{e:grad-inexact}
\bbE\norm{\nabla\phi(\tilde w_t)}^2\le3\gamma^2\bbE\norm{\tilde\Delta_t}^2+3\bbE\norm{r_t}^2+3\bbE\norm{\tilde g_t}^2\le\frac{51}{16}\gamma^2\,\bbE\norm{\tilde\Delta_t}^2+3\,\bbE\norm{\tilde g_t}^2 .
\end{align}

\pstep{Bias and fluctuation.} By Lemmas~\ref{lem:bias-inexact} and~\ref{lem:fluct-inexact}, the bounds~\eqref{e:bias-inexact} and~\eqref{e:var-inexact} replace~\eqref{e:bias} and~\eqref{e:var}.
In particular, with $u_t := \bbE_t\tilde V_t$ and $\zeta_t := \tilde V_t-u_t$ as in Section~\ref{sec:restart},
\begin{align} \label{e:zeta-u-inexact}
\bbE\norm{\zeta_t}^2\le\bbE\norm{\tilde V_t}^2\le\frac{4K_1}b\bbE\norm{\tilde\Delta_t}^2+\frac{2K_2a^2\sigma^2}b,
\qquad
\bbE\norm{u_t}^2\le\frac{8C^2}{b^2}\bbE\norm{\tilde\Delta_t}^2+\frac{4a^2\beta^2\sigma^2}{\lambda^2b^2},
\end{align}
where the second bound follows from~\eqref{e:bias-inexact} with $(x+y)^2\le2x^2+2y^2$; for $a=0$, \eqref{e:bias-inexact} gives directly $\bbE\norm{u_t}^2\le\frac{4C^2}{b^2}\bbE\norm{\tilde\Delta_t}^2$.

\pstep{Finite second moments.} From here on, expectations are total; by the tower property, \eqref{e:descent-inexact-exp}--\eqref{e:zeta-u-inexact} also hold for total expectations.
As in the proof of Theorem~\ref{thm:restart}, we first check by induction that the second moments are finite.
Suppose that $\nabla\phi(\tilde w_{t-1})$ and $\tilde d_{t-1}$ have finite second moments, which holds at $t=1$ and, for $\tilde d_{t-1}$, after a restart by~\ref{as:var}. As shown in that proof, $\nabla\HG_t(\tilde w_{t-1})=a\nabla\hphi_t(\tilde w_{t-1})+(1-a)\tilde d_{t-1}$ then has a finite second moment as well.
In place of~\eqref{e:finite}, we use the first part of~\eqref{e:step-res}, which holds for any solver:
\begin{align*}
\lambda\norm{\tilde\Delta_t}\le\norm{\nabla\HG_t(\tilde w_{t-1})}+\norm{r_t} .
\end{align*}
Squaring with $(x+y)^2\le2x^2+2y^2$, taking $\bbE_t$, and using~\eqref{e:RC} and $\theta\le\lambda/4$,
\begin{align*}
\lambda^2\,\bbE_t\norm{\tilde\Delta_t}^2
&\le2\,\bbE_t\norm{\nabla\HG_t(\tilde w_{t-1})}^2+2\,\bbE_t\norm{r_t}^2\\
&\le2\,\bbE_t\norm{\nabla\HG_t(\tilde w_{t-1})}^2+\frac{\lambda^2}8\,\bbE_t\norm{\tilde\Delta_t}^2 .
\end{align*}
Since $\bbE_t\norm{\tilde\Delta_t}^2$ is finite by~\eqref{e:RC}, we can subtract the last term from both sides, which gives
\begin{align*}
\bbE_t\norm{\tilde\Delta_t}^2\le\frac{16}{7\lambda^2}\,\bbE_t\norm{\nabla\HG_t(\tilde w_{t-1})}^2 .
\end{align*}
Taking total expectations, $\tilde\Delta_t$ has a finite second moment, and by~\eqref{e:RC} so does $r_t$.
Hence so do $\tilde d_t=r_t+\gamma\tilde\Delta_t$ and $\nabla\phi(\tilde w_t)$, since $\norm{\nabla\phi(\tilde w_t)}\le\norm{\nabla\phi(\tilde w_{t-1})}+\beta\norm{\tilde\Delta_t}$, and $\tilde g_t=\tilde d_t-\nabla\phi(\tilde w_t)$.

\pstep{Conclusion.} Let $a=0$, fix an epoch and let $S$ be the sum of $\bbE\norm{\tilde\Delta_t}^2$ over its $q$ steps.
The derivation of~\eqref{e:epoch-g}, with the bounds above for $a=0$, gives
\begin{align*}
\sum_{t=1}^q\bbE\norm{\tilde g_t}^2\le\frac{3q\sigma^2}{b_0}+\Big(\frac{12qK_1}b+\frac{12q^2C^2}{b^2}\Big)S\le\frac{3q\sigma^2}{b_0}+\frac{\gamma\lambda}4S,
\end{align*}
because $q\le b/(8c_0)$ and the definition of $c_0$ give $\frac{12qK_1}b\le\frac{12K_1}{8c_0}\le\frac{\gamma\lambda}8$ and $\frac{12q^2C^2}{b^2}\le\frac{12C^2}{64c_0^2}\le\frac{12\gamma\lambda}{64\cdot25}\le\frac{\gamma\lambda}8$.
Summing~\eqref{e:descent-inexact-exp} over the epoch and using this bound,
\begin{align*}
\frac{3\lambda}{16}S\le\bbE\big[\phi(\bar w)-\phi(\tilde w_q)\big]+\frac{3q\sigma^2}{\gamma b_0},
\end{align*}
where $\bar w$ is the starting point of the epoch. Summing over the $T/q$ epochs, with $S_T$ the sum of $\bbE\norm{\tilde\Delta_t}^2$ over all $T$ steps, the function values telescope and
\begin{align*}
\frac{S_T}T\le\frac{16\Delta_\phi}{3\lambda T}+\frac{16\sigma^2}{\gamma\lambda b_0}.
\end{align*}
By~\eqref{e:grad-inexact}, the epoch bound and $\gamma\lambda\le\gamma^2$,
\begin{align*}
\frac1T\sum_{t=1}^T\bbE\norm{\nabla\phi(\tilde w_t)}^2\le\Big(\frac{51}{16}+\frac34\Big)\gamma^2\frac{S_T}T+\frac{9\sigma^2}{b_0}\le4\gamma^2\frac{S_T}T+\frac{9\sigma^2}{b_0},
\end{align*}
and substituting the bound on $S_T/T$ gives the claim, since $\frac{64}3\le22$, $\rho=\gamma/\lambda$ and $64\rho+9\le73\rho$.
\end{proof}

Choosing the parameters as in Corollaries~\ref{cor:sharp} and~\ref{cor:storm} gives the sample complexity.
The inner solver reuses the samples of $\mathcal{B}_t$, so the count does not depend on the number of inner iterations.

\begin{corollary}[Sample complexity with inexact solves] \label{cor:inexact}
Let Assumption~\ref{as:main} hold, $2\alpha\le\gamma\le\beta$ and $\epsilon\le\sigma\gamma/(19\beta)$, and let $\tilde w_t$ and $\tilde d_t$ be computed as in Proposition~\ref{prop:inexact}, with either of the following choices.
\begin{enumerate}
\item[(a)] \emph{Restarts.} $a=0$, $b_0=\lceil146\rho\sigma^2/\epsilon^2\rceil$, $b=\lceil\sqrt{8c_0b_0}\,\rceil$, $q=\lfloor b/(8c_0)\rfloor$, and $T$ is the smallest positive multiple of $q$ with $T\ge44\rho\gamma\Delta_\phi/\epsilon^2$.
\item[(b)] \emph{Forgetting factor.} $q=\infty$, $b=\lceil7c_1\sigma/\epsilon\rceil$ with $c_1$ as in Corollary~\ref{cor:storm}, $a=8c_0/b$, $T=\max\{\lceil88\rho\gamma\Delta_\phi/\epsilon^2\rceil,\ \lceil1/a\rceil\}$ and $b_0=\lceil292\rho\sigma^2/(aT\epsilon^2)\rceil$.
\end{enumerate}
Then $\frac1T\sum_{t=1}^T\bbE\norm{\nabla\phi(\tilde w_t)}^2\le\epsilon^2$, and, up to numerical constant factors,
\begin{align*}
b\asymp\frac\beta\gamma\cdot\frac\sigma\epsilon,
\qquad
T\asymp\frac{\gamma\Delta_\phi}{\epsilon^2}+\frac{\gamma\sigma}{\beta\epsilon},
\end{align*}
and the total number of samples is $O\big(\beta\Delta_\phi\sigma/\epsilon^3+\sigma^2/\epsilon^2\big)$.
\end{corollary}
\begin{proof}[Proof of~(a)]
Since $\gamma\ge2\alpha$, we have $\lambda\ge\gamma/2$ and $1\le\rho\le2$, and~\eqref{e:c0-range} gives $3012\beta^2/\gamma^2\le c_0\le6024\beta^2/\gamma^2$.

\pstep{Conditions of Proposition~\ref{prop:inexact}(a).}
By the condition on $\epsilon$,
\begin{align*}
b_0\ge\frac{146\sigma^2}{\epsilon^2}\ge146\cdot361\,\frac{\beta^2}{\gamma^2}\ge8\cdot6024\,\frac{\beta^2}{\gamma^2}\ge8c_0 ,
\end{align*}
so $b\ge\sqrt{8c_0b_0}\ge8c_0\ge64\beta^2/\gamma^2\ge16\beta^2/\lambda^2$.
Hence $1\le q\le b/(8c_0)$, the proposition applies, and each of the two terms of its bound is at most $\epsilon^2/2$ by the choices of $T$ and $b_0$.

\pstep{Orders.}
Since $c_0\asymp\beta^2/\gamma^2$ and $\rho\asymp1$, $b_0\asymp\sigma^2/\epsilon^2$ and $b\asymp\sqrt{c_0b_0}\asymp(\beta/\gamma)\,\sigma/\epsilon$.
Since $b/(8c_0)\ge1$, $q\asymp b/c_0\asymp\gamma\sigma/(\beta\epsilon)$, and therefore $T\asymp\gamma\Delta_\phi/\epsilon^2+q\asymp\gamma\Delta_\phi/\epsilon^2+\gamma\sigma/(\beta\epsilon)$.
There are $T/q$ epochs, and $b_0/q\asymp c_0b_0/b\asymp b$, so the total number of samples is
\begin{align*}
T\Big(b+\frac{b_0}q\Big)=O(Tb)=O\Big(\frac{\gamma\Delta_\phi}{\epsilon^2}\cdot\frac{\beta\sigma}{\gamma\epsilon}+\frac{\gamma\sigma}{\beta\epsilon}\cdot\frac{\beta\sigma}{\gamma\epsilon}\Big)=O\Big(\frac{\beta\Delta_\phi\,\sigma}{\epsilon^3}+\frac{\sigma^2}{\epsilon^2}\Big).
\end{align*}
The proof of~(b) is similar and is in Appendix~\ref{sec:storm}.
\end{proof}

\subsection{Cost of the inner solves}
\label{sec:inner-cost}
The guarantees of Section~\ref{sec:inexact-solves} do not depend on how much work the inner solver spends. We now count this work: first the cost of a check, then the number of inner iterations until it passes.
The iteration counts assume $\gamma\le\beta$ and $b\ge16\beta^2/\lambda^2$, as in Corollary~\ref{cor:inexact}; the rest of this subsection does not need these two conditions.

\paragraph{Cost of the check.}
Each check needs the full minibatch gradient $\nabla\HG_t(w)$, which costs one pass over $\mathcal{B}_t$, and in a distributed implementation one all-reduce, a communication round that averages one vector per machine and returns the average to all machines.
Some solvers compute this gradient anyway: gradient descent at every iterate, accelerated gradient descent at the extrapolated point of every iteration, and SVRG-type solvers once per stage.
A stage of such a solver computes the full minibatch gradient at a reference point, the \emph{snapshot}, and then makes $O(\kappa')$ cheap updates, where $\kappa':=(\beta+\gamma)/\lambda$ is the condition number of the subproblem. Each update uses the gradient of a single component of $\HG_t$, corrected by the gradients at the snapshot, and the result of the updates is the next snapshot.
If the checks are made at the points where the solver computes the full gradient, only the last one, after which the solver stops, is an additional gradient evaluation, and the estimator~\eqref{e:dt-rec} needs that gradient in any case.
Other stochastic solvers can check once every $b$ component-gradient evaluations, which at most doubles their cost.
Checking only selected iterates, or extrapolated points, does not affect the guarantees, since Lemma~\ref{lem:stop} concerns only the returned point.

\paragraph{Number of inner iterations.}
Convergence guarantees of convex solvers control the suboptimality of the subproblem rather than the residual.
Let $\HG_t^* := \min_w\HG_t(w)=\HG_t(\hat w_t)$. The subproblem is $\lambda$-strongly convex and $(\beta+\gamma)$-smooth, with condition number $\kappa'$.
The next lemma, proved in Appendix~\ref{app:budget}, shows that it suffices to reduce the suboptimality of the starting point $\tilde w_{t-1}$ by the factor
\begin{align} \label{e:eps-in}
\epsilon_{\rm in} := \frac{\theta^2}{4(\beta+\gamma)^2} .
\end{align}

\begin{lemma}[Suboptimality and the check] \label{lem:terminate}
Every $w$ with $\HG_t(w)-\HG_t^*\le\epsilon_{\rm in}\big(\HG_t(\tilde w_{t-1})-\HG_t^*\big)$ satisfies~\eqref{e:S}.
\end{lemma}

The iteration counts depend on $\epsilon_{\rm in}$ only through its logarithm. When $\gamma\le\beta$ and $b\ge16\beta^2/\lambda^2$, we have $\theta=\beta/(4b)$ (Appendix~\ref{app:budget}), and therefore
\begin{align} \label{e:eps-in-b}
\frac1{\epsilon_{\rm in}} = 64\Big(1+\frac\gamma\beta\Big)^2b^2\le256\,b^2,
\qquad\text{so}\qquad
\log\frac1{\epsilon_{\rm in}} = O(\log b).
\end{align}

It remains to count the iterations. Let $v_k$ be the solver's $k$-th iterate, and suppose that, conditionally on the past and on $\mathcal{B}_t$ and for all minibatches,
\begin{align} \label{e:rate}
\bbE\big[\HG_t(v_k)-\HG_t^*\big]\le\chi_k\big(\HG_t(\tilde w_{t-1})-\HG_t^*\big),
\end{align}
where $\bbE$ averages over the solver's randomness and $\chi_k$ is the solver's guaranteed reduction factor.
By Lemma~\ref{lem:terminate}, a deterministic solver that is checked at every iterate stops by the first $k$ with $\chi_k\le\epsilon_{\rm in}$.
For a randomized solver whose $\chi_k$ decreases by a constant factor per iteration, the same count holds in expectation, up to constants, and it holds with probability at least $1-1/b$ if $\epsilon_{\rm in}$ is replaced by $\epsilon_{\rm in}/b$, which does not change the order of its logarithm.
With~\eqref{e:eps-in-b}, this gives the counts
\begin{align*}
\text{accelerated gradient descent:}\quad O\big(\sqrt{\kappa'}\log b\big)\ \text{iterations},
\qquad
\text{SVRG-type solvers:}\quad O(\log b)\ \text{stages},
\end{align*}
the latter in expectation and with probability at least $1-1/b$. Appendix~\ref{app:budget} proves these counts.
For SVRG-type solvers, $v_k$ is the snapshot after $k$ stages, and one stage, as described above, costs $O(b+\kappa')=O(b)$ component gradients, that is, a constant number of passes over $\mathcal{B}_t$, because $\kappa'\le2\beta/\lambda\le b/8$.
A number of inner iterations fixed in advance gives a deterministic count instead, at the price of the solver's constants and of guarantees in expectation only (Appendix~\ref{app:budget}).

\paragraph{From implicit to explicit.}
With a linearly convergent solver, the number of inner iterations that the check of Algorithm~\ref{alg:inexact} requires grows like $\log b$.
At the other extreme, consider a single inner gradient step of size $1/\gamma$ from the prox center $\tilde w_{t-1}$.
With $a=0$, the tilt replaces the minibatch gradient at this point by the previous estimate, so that $\nabla\HG_t(\tilde w_{t-1})=\tilde d_{t-1}$ and the step becomes
\begin{align*}
\tilde w_t = \tilde w_{t-1}-\frac1\gamma\tilde d_{t-1} .
\end{align*}
With the estimator~\eqref{e:dt-rec}, this is explicit SARAH with minibatches (Proposition~\ref{prop:explicit} in Appendix~\ref{app:explicit}).
Such a step does not pass the check in general. Since $\tilde w_t$ is then fixed before $\mathcal{B}_t$ is used, there is no bias, but descent requires $\gamma\gtrsim\beta$.
The number $K_{\rm in}$ of inner steps therefore interpolates between two regimes:
\begin{itemize}
\item \emph{explicit} ($K_{\rm in}=1$): one communication round per step and any minibatch size, but $\gamma\gtrsim\beta$;
\item \emph{implicit} ($K_{\rm in}$ large): $\gamma$ can be as small as about $2\alpha$, but this needs $b\gtrsim\sigma/\epsilon$ and more rounds per step.
\end{itemize}

\subsection{Communication, memory, and the choice of \texorpdfstring{$\gamma$}{gamma}}
\label{sec:distributed}

\paragraph{Accounting.}
With $\mathcal{B}_t$ split evenly across $m$ machines, each outer step costs one all-reduce for the tilt $\nabla\hphi_t(\tilde w_{t-1})$ and $R_{\rm in}$ inner rounds, which include the checks. The estimator needs no further all-reduce: by~\eqref{e:dt-rec}, it is determined by the step and $\nabla\HG_t(\tilde w_t)$, which the last check has computed.
There is also one all-reduce every $q$ steps for the restart batch $\mathcal{B}_0$.
That batch can be streamed, so it needs no memory.
Each machine stores $n := b/m$ samples, and the total communication is about $T(R_{\rm in}+1)$ rounds, plus one round per step for DSVRG (below).

\paragraph{A lower limit on the number of outer iterations.}
For convex Lipschitz losses, minibatch-prox reaches a suboptimality of order $1/\sqrt{bT}$ for every $b$ and $T$, with a proximal weight $\gamma$ of order $\sqrt{T/b}$~\cite[Theorem~4]{WangWangSrebro17}.
At a fixed number $bT$ of samples, $T$ can thus be decreased down to $1$ by increasing $b$, and this is the source of the communication--memory trade-off in~\cite{WangWangSrebro17}.
The proximal weight then decreases in proportion to $T$, which is possible because the subproblems of a convex problem are strongly convex for every $\gamma>0$.

In our setting, $\gamma$ must exceed $\alpha$.
The first term of the bounds in Theorems~\ref{thm:restart} and~\ref{thm:storm} and Proposition~\ref{prop:inexact}, of order $\rho\gamma\Delta_\phi/T$ with $\rho=\gamma/\lambda\ge1$, is below $\epsilon^2$ only if $T\gtrsim\gamma\Delta_\phi/\epsilon^2$, so the number of outer iterations that the guarantees require cannot drop below about $\alpha\Delta_\phi/\epsilon^2$.
A larger minibatch helps only by permitting a smaller $\gamma$: both $b\ge8\beta^2/\lambda^2$ and $b\asymp\sqrt{c_0b_0}$ grow as $\lambda=\gamma-\alpha$ shrinks.

The proximal weight can nevertheless be decreased to about $2\alpha$ at no cost in the order of the number of samples once $\epsilon\lesssim\sigma\alpha/\beta$ (Corollary~\ref{cor:inexact}); Section~\ref{sec:tradeoff} works out the consequences for a distributed implementation.

\paragraph{Inner solvers.}
At $\gamma=2\alpha$ the subproblem has condition number $\kappa'\approx\beta/\alpha$, so the choice of inner solver matters.
Throughout, $\gamma\le\beta$ and $b\ge16\beta^2/\lambda^2$, so $\log(1/\epsilon_{\rm in})=O(\log b)$ by~\eqref{e:eps-in-b}.
We consider two distributed solvers: accelerated gradient descent, and distributed SVRG, which~\cite{WangWangSrebro17} uses for convex minibatch-prox.
In both, each machine stores its $n = b/m$ samples of $\mathcal{B}_t$.
\begin{itemize}
\item \emph{Distributed accelerated gradient descent (AGD).} Each iteration computes the gradient of $\HG_t$ with one all-reduce of local gradients, at a cost of one pass over the local samples. Nesterov's method for strongly convex functions, started at $\tilde w_{t-1}$, has iterates $v_k$ with $\HG_t(v_k)-\HG_t^*\le2(1-1/\sqrt{\kappa'})^k\big(\HG_t(\tilde w_{t-1})-\HG_t^*\big)$~\cite{Nesterov18}, so the check~\eqref{e:S}, made at the extrapolated points where the gradient is evaluated, passes after $O(\sqrt{\kappa'}\log b)$ iterations (Appendix~\ref{app:budget}).
\item \emph{Distributed SVRG (DSVRG)}~\cite{LeeEtAl17,WangWangSrebro17}. Each inner iteration is one stage of SVRG (Section~\ref{sec:inner-cost}), carried out in two steps:
\begin{enumerate}
\item All machines together compute the gradient of $\HG_t$ at the snapshot, with one all-reduce.
\item A single machine makes the $O(\kappa')$ cheap updates while the others wait, and broadcasts the result, which is the next snapshot.
\end{enumerate}
A stage thus takes two rounds and $n+O(\kappa')$ gradient evaluations of parallel time, which is $O(n)$ when $n\gtrsim\kappa'$.
Each component $h_t(\cdot,\xi)+\frac\gamma2\norm{\cdot-\tilde w_{t-1}}^2$ of $\HG_t$ is $\lambda$-strongly convex and $(\beta+\gamma)$-smooth, so a stage reduces the expected suboptimality by a constant factor~\cite[Theorem~14]{LeeEtAl17}, and the check~\eqref{e:S} passes within $O(\log b)$ stages, in expectation and with probability at least $1-1/b$ (Section~\ref{sec:inner-cost}).
The checks are made at the snapshots, so only the last one adds an all-reduce.
\end{itemize}
Solvers that exploit the similarity of the machines' data, such as DANE~\cite{ShamirSrebroZhang14}, are another option.
For quadratic losses, each iteration of DANE contracts the distance to the minimizer, with high probability, by a factor of order $\kappa'^2/n$ up to logarithmic factors~\cite[Theorem~2 and Lemmas~1 and~2]{ShamirSrebroZhang14}.
This could reduce the factor $\log b$ in the number of rounds, but it needs $n\gtrsim\kappa'^2$ up to logarithmic factors, whereas DSVRG needs only $n\gtrsim\kappa'$. We therefore do not pursue it.

\paragraph{Sampling in DSVRG.}
The guarantee above requires that the updates use components drawn uniformly and with replacement from the whole minibatch, whereas one machine holds only $n$ of the $b$ samples.
Lee et al.~\cite{LeeEtAl17} obtain such draws from a random split of the data with almost no communication.
Let $\pi(1),\dots,\pi(b)$ be the indices of the samples in random order, and let machine~$1$ store the first $n$ of these samples, machine~$2$ the next $n$, and so on.
The index used by the $j$-th update of the outer step, counted over all stages, is
\begin{align*}
\iota_j :=
\begin{cases}
\pi(j) & \text{with probability } 1-\frac{j-1}b, \\[2pt]
\pi(i) & \text{with probability } \frac1b, \text{ for each } i<j .
\end{cases}
\end{align*}
Given the previous draws and $\pi(1),\dots,\pi(j-1)$, each of these $j-1$ samples is drawn with probability $1/b$. The index $\pi(j)$ is equally likely to be any of the $b-j+1$ others, so each of them is drawn with probability $\frac{b-j+1}b\cdot\frac1{b-j+1}=\frac1b$ as well. The draws are therefore independent and uniform~\cite[Lemma~18]{LeeEtAl17}.

Consecutive stages use consecutive positions $j$ and are run by the machines that store them, so only a repeated sample may have to be sent.
An outer step makes $j_{\max}=O(\kappa'\log b)$ updates, and the expected number of repeats among them is
\begin{align*}
\sum_{j=1}^{j_{\max}}\frac{j-1}b\le\frac{j_{\max}^2}{2b} = O\Big(\frac{\kappa'^2\log^2b}b\Big) = O(\log^2b),
\end{align*}
because $\kappa'\le2\beta/\lambda\le\sqrt b/2$.
With a shared random seed, all machines know the repeats in advance, and we count sending them, before the first stage, as one round; in the rare case that an outer step needs more stages, the repeats for these are sent in one further round.
The same bound on $\kappa'$ gives $\kappa'\log b\lesssim b$, so for $b$ larger than a numerical constant the minibatch has enough positions for all $j_{\max}$ updates. Should an outer step ever need more than $b$ updates, the further indices are drawn directly from all $b$ samples. Hence $n\gtrsim\kappa'$ is the only condition on $n$.

The random order is part of the solver's internal randomness $\omega$, so the guarantee~\eqref{e:rate} holds conditionally on $\mathcal{B}_t$. Since the samples are i.i.d., no shuffling is needed: the order in which they arrive can serve as the random order. The guarantee then holds conditionally on the set of samples without their order, which suffices because $\HG_t$ does not depend on the order.

\subsection{Trade-offs at optimal sample complexity}
\label{sec:tradeoff}

We now ask which trade-offs remain if we insist on the optimal total sample complexity (Corollary~\ref{cor:inexact}), which is $N_{\rm tot}\asymp\beta\Delta_\phi\sigma/\epsilon^3$ when $\epsilon\lesssim\beta\Delta_\phi/\sigma$, since the term $\sigma^2/\epsilon^2$ is then at most of the same order. We assume this throughout, and compare the two inner solvers with explicit variance-reduced methods.
We also ignore constants and logarithmic factors other than $\log b$; in this section $\lesssim$ and $\asymp$ (Section~\ref{sec:setting}) also hide such logarithmic factors.

\paragraph{How explicit methods spend samples.}
In the analyses of explicit variance-reduced methods~\cite{FangEtAl18,WangEtAl19SpiderBoost,CutkoskyOrabona19}, the step size is at most of order $1/\beta$, so the guarantees require at least about $\beta\Delta_\phi/\epsilon^2$ steps, and as many rounds.
At the optimal sample complexity, this leaves on average at most about $N_{\rm tot}\,\epsilon^2/(\beta\Delta_\phi)\asymp\sigma/\epsilon$ samples per step.
Both limits are attained: SpiderBoost uses restart batches of size about $\sigma^2/\epsilon^2$, minibatches of size about $\sigma/\epsilon$ and about $\beta\Delta_\phi/\epsilon^2$ steps~\cite{WangEtAl19SpiderBoost}.
SPIDER can also use minibatches smaller by a factor $n_0$, for any $n_0$ between $1$ and about $\sigma/\epsilon$, in $n_0$ times as many steps~\cite[Theorem~1]{FangEtAl18}.

\paragraph{Only $\gamma$ is free.}
For fixed $\gamma$, Theorem~\ref{thm:restart} and Proposition~\ref{prop:inexact}(a) with $q\asymp b/c_0$ use $N_{\rm tot}\asymp T(b+c_0b_0/b)$ samples, where $T\asymp\gamma\Delta_\phi/\epsilon^2$, $b_0\asymp\sigma^2/\epsilon^2$ and $c_0\asymp\beta^2/\gamma^2$.
This is minimized at $b=\sqrt{c_0b_0}$, and making $b$ larger or smaller than this by some factor increases $N_{\rm tot}$ by about the same factor.
Sample-optimality therefore fixes
\begin{align*}
b\asymp\frac\beta\gamma\cdot\frac\sigma\epsilon,\qquad q\asymp\frac\gamma\beta\cdot\frac\sigma\epsilon,\qquad T\asymp\frac{\gamma\Delta_\phi}{\epsilon^2},\qquad n \asymp \frac\beta\gamma\cdot\frac{\sigma}{m\epsilon}.
\end{align*}
These are the orders of Corollary~\ref{cor:inexact}(a). Compared with explicit methods at their largest minibatch, the minibatches are larger and the steps fewer by the same factor $\beta/\gamma$.

\paragraph{How small $\gamma$ can be.}
Two conditions limit $\gamma$ from below, and neither comes from the inner solver.
The first is the curvature of the losses: the subproblems are strongly convex only for $\gamma>\alpha$, and we take $\gamma\ge2\alpha$, so that $\lambda\ge\gamma/2$.
The second is a lower limit on $b$: Theorems~\ref{thm:restart} and~\ref{thm:storm} and Proposition~\ref{prop:inexact} need $b\gtrsim\beta^2/\lambda^2$, and also $b\gtrsim c_0$, because $q\ge1$ and $a\le1$. With $\lambda\asymp\gamma$, both are of order $\beta^2/\gamma^2$, so at the sample-optimal minibatch size $b\asymp(\beta/\gamma)\,\sigma/\epsilon$ the condition becomes
\begin{align*}
\frac\beta\gamma\cdot\frac\sigma\epsilon\gtrsim\frac{\beta^2}{\gamma^2},
\qquad\text{that is,}\qquad
\gamma\gtrsim\beta\frac\epsilon\sigma .
\end{align*}
Together, the smallest possible $\gamma$ is of order
\begin{align*}
\gamma_{\min} \asymp \max\Big\{\alpha,\ \beta\frac\epsilon\sigma\Big\}.
\end{align*}
For high accuracy, $\epsilon\lesssim\sigma\alpha/\beta$, the first term is the larger one and $\gamma_{\min}\asymp\alpha$; the second term matters only for larger $\epsilon$.

\paragraph{The two solvers.}
Per outer step, AGD costs $\sqrt{\beta/\gamma}\log b$ rounds and $n\sqrt{\beta/\gamma}\log b$ gradient evaluations per machine, with no condition on $n$.
DSVRG costs $O(\log b)$ rounds and $O(n\log b)$ gradient evaluations per machine, provided $n\gtrsim\beta/\gamma$.
At the sample-optimal $b$, $n/\kappa'\asymp\sigma/(m\epsilon)$, so the DSVRG condition reads
\begin{align} \label{e:dsvrg-m}
m\lesssim\frac\sigma\epsilon,
\end{align}
independently of $\gamma$.
This is also the largest number of machines explicit methods can use, since their minibatch is at most about $\sigma/\epsilon$.
Both solvers use memory $n\asymp(\beta/\gamma)\sigma/(m\epsilon)$ per machine, and summing over the $T$ outer steps,
\begin{align*}
\text{AGD:}&\quad \text{rounds}\asymp\frac{\sqrt{\beta\gamma}\,\Delta_\phi}{\epsilon^2}\log b, && \text{computation per machine}\asymp\sqrt{\frac\beta\gamma}\cdot\frac{N_{\rm tot}}m\log b,\\
\text{DSVRG:}&\quad \text{rounds}\asymp\frac{\gamma\Delta_\phi}{\epsilon^2}\log b, && \text{computation per machine}\asymp\frac{N_{\rm tot}}m\log b .
\end{align*}
Under~\eqref{e:dsvrg-m}, DSVRG uses fewer rounds and less computation than AGD for every $\gamma$.

\paragraph{Trade-offs.}
The two solvers trade communication against different resources.
\begin{itemize}
\item \emph{DSVRG trades memory for communication.} Since rounds $\times\, n\asymp(N_{\rm tot}/m)\log b$, the parameter $\gamma$ cancels, and the computation stays near-linear, as in convex minibatch-prox~\cite{WangWangSrebro17}. Memory per machine ranges from $\sigma/(m\epsilon)$ at $\gamma\asymp\beta$ to $(\beta/\gamma_{\min})\,\sigma/(m\epsilon)$, and the fewest rounds are $\gamma_{\min}\Delta_\phi/\epsilon^2\cdot\log b$ for every $m$ allowed by~\eqref{e:dsvrg-m}.
\item \emph{AGD trades computation for communication.} For every $\gamma$, the number of rounds times the computation overhead relative to $N_{\rm tot}/m$ is about $(\beta\Delta_\phi/\epsilon^2)\log^2b$. At $\gamma\asymp\beta$ its computation is near-linear, but it needs about $\log b$ times as many rounds as explicit methods. At $\gamma=\gamma_{\min}$ it needs only $\sqrt{\beta\gamma_{\min}}\,\Delta_\phi/\epsilon^2\cdot\log b$ rounds, but $\sqrt{\beta/\gamma_{\min}}$ times more computation than at $\gamma\asymp\beta$. It is the only option when~\eqref{e:dsvrg-m} fails. When $\gamma_{\min}\asymp\alpha$, this round count $\sqrt{\alpha\beta}\,\Delta_\phi/\epsilon^2$ matches, up to $\log b$, the number of gradient evaluations of proximal point with accelerated inner solves for deterministic gradients~\cite[Lemma~3.1]{CarmonEtAl18Accel}.
\end{itemize}

\paragraph{Run time.}
Let $\nu := t_{\rm comm}/t_{\rm grad}$ be the time of one communication round divided by the time of one per-sample gradient.
Each inner iteration of either solver costs $O(1)$ rounds and about $n$ gradient evaluations of parallel time, so
\begin{align*}
\frac{\text{communication time}}{\text{computation time}} \asymp \frac{\nu}{n},
\end{align*}
and communication is hidden behind computation once each machine stores $n\gtrsim\nu$ samples.
Explicit methods process at most about $\sigma/(m\epsilon)$ samples per machine between rounds, so they hide communication only for $m\lesssim(\sigma/\epsilon)/\nu$.
With DSVRG the implicit method can use $n$ up to $(\beta/\gamma_{\min})\sigma/(m\epsilon)$, which hides communication for
\begin{align*}
m \lesssim \frac\sigma\epsilon\cdot\min\Big\{1,\ \frac{\beta/\gamma_{\min}}{\nu}\Big\}.
\end{align*}
For $\nu\ge1$, this is a factor of $\min\{\nu,\ \beta/\gamma_{\min}\}$ more machines than explicit methods.

The same gain can be read off the total run time.
For $m\lesssim\sigma/\epsilon$, the computation time decreases as $1/m$, while the communication time does not depend on $m$, so the speedup is linear in $m$ until the two are equal. With fewer rounds, by the factor $\beta/\gamma$ up to $\log b$, this happens at a larger $m$.
Fewer rounds and a longer linear speedup are thus one gain and not two factors that multiply.
The gain matters only when communication is expensive relative to one gradient ($\nu\gg1$) and $\gamma_{\min}\ll\beta$.
With cheap communication, explicit methods are as good, and they need no memory beyond a few vectors and no $\log b$ factor in computation.
Table~\ref{tab:regimes} summarizes the comparison.

\begin{table}[t]
\centering
\caption{Distributed variance reduction at the optimal total sample complexity $N_{\rm tot}\asymp\beta\Delta_\phi\sigma/\epsilon^3$, as a function of $\gamma\in[\gamma_{\min},\beta]$ (orders of magnitude; constants and logarithmic factors other than $\log b$ are ignored). ``Explicit'' stands for explicit variance-reduced methods with their largest minibatch, of size about $\sigma/\epsilon$. The DSVRG row requires $m\lesssim\sigma/\epsilon$.}
\label{tab:regimes}
\vspace{3pt}
\renewcommand{\arraystretch}{2.4}
\small
\begin{tabular}{lccc}
\toprule
Method & rounds & memory/machine & computation/machine \\
\midrule
Explicit & $\dfrac{\beta\Delta_\phi}{\epsilon^2}$ & streaming & $\dfrac{N_{\rm tot}}m$ \\
Implicit + AGD & $\dfrac{\sqrt{\beta\gamma}\,\Delta_\phi}{\epsilon^2}\log b$ & $\dfrac\beta\gamma\cdot\dfrac{\sigma}{m\epsilon}$ & $\sqrt{\dfrac\beta\gamma}\cdot\dfrac{N_{\rm tot}}m\log b$ \\
Implicit + DSVRG & $\dfrac{\gamma\Delta_\phi}{\epsilon^2}\log b$ & $\dfrac\beta\gamma\cdot\dfrac{\sigma}{m\epsilon}$ & $\dfrac{N_{\rm tot}}m\log b$ \\
\bottomrule
\end{tabular}
\end{table}

\paragraph{Other explicit baselines.}
The comparison above is with explicit methods that communicate at every step.
Local steps or compression could also reduce their communication. For an $L$-smooth, $\mu$-strongly convex objective, local gradient steps corrected by control variates provably reduce the expected number of communication rounds from $O\big((L/\mu)\log(1/\epsilon)\big)$ to $O\big(\sqrt{L/\mu}\,\log(1/\epsilon)\big)$~\cite{MishchenkoEtAl22}; we do not consider such methods here.

%% file: 4_discussions.tex
\section{Related work}
\label{sec:related}

With the analysis in place, we first place the method among reductions of nonconvex to convex optimization, and then compare it with other methods that use proximal steps, control variates, or both.
To keep the comparison readable, we describe each method in the notation of its paper; within this section, $f$ denotes the objective of the cited method, $\tilde d_k$ its gradient estimator, $\delta$ a Hessian-similarity constant, and $s$ and $\mu$ step sizes and proximal weights, which override any other meaning in the rest of the paper.

\paragraph{Reductions to convex optimization.}
Minibatch-prox belongs to a broader line of work that reduces nonconvex optimization to convex or online convex optimization~\cite{CutkoskyMehtaOrabona23} in order to inherit the properties of convex methods.
These properties include faster rates: proximal point outer loops with accelerated or variance-reduced convex solvers improve the complexity of deterministic and finite-sum problems whose negative curvature is small~\cite{CarmonEtAl18Accel,AllenZhu17Natasha,PaquetteEtAl18} (Appendix~\ref{app:curvature}).
They include robustness: for convex problems, stochastic proximal point and related model-based methods are much more robust to the choice of step size than stochastic gradient methods~\cite{AsiDuchi19}.
They include communication efficiency: a proximal subproblem can be solved by local computation on each machine, as in DANE~\cite{ShamirSrebroZhang14}, convex minibatch-prox~\cite{WangWangSrebro17} and FedProx~\cite{LiEtAl20FedProx}.
A further motivation is adaptivity: Chen and Hazan~\cite{ChenHazan24} ask for black-box reductions under which adaptive methods such as AdaGrad~\cite{DuchiHazanSinger11} retain their guarantees on nonconvex problems, and Hu and Simchi-Levi~\cite{HuSimchiLevi26} recently proposed a conversion based on static-regret online learners that choose a preconditioner.

\paragraph{Distributed and federated methods.}
To correct client heterogeneity, FedProx~\cite{LiEtAl20FedProx} solves proximal subproblems locally, SCAFFOLD~\cite{KarimireddyEtAl20} uses control variates to correct local updates, and FedDyn~\cite{AcarEtAl21} combines the two.
Device $k$ of FedDyn solves $\min_w\ L_k(w)-\langle\nabla L_k(w_k^{t-1}),w\rangle+\frac\mu2\norm{w-w^{t-1}}^2$ on its local loss $L_k$, where $w_k^{t-1}$ is its previous local solution, $w^{t-1}$ the server model and $\mu>0$ a regularization weight, and, as we do for $d_t$, reads the new gradient $\nabla L_k(w_k^t)$ off the first-order optimality condition instead of computing it.
The local subproblem of DANE~\cite{ShamirSrebroZhang14} with step $\eta=1$ and regularization weight $\mu>0$, $\min_w\ \phi_i(w)+\big(\nabla\phi(w_{t-1})-\nabla\phi_i(w_{t-1})\big)^\top w+\frac\mu2\norm{w-w_{t-1}}^2$ on the local loss $\phi_i$, has the form of our tilted subproblem~\eqref{e:alg} with $a=0$, with the exact gradient $\nabla\phi(w_{t-1})$ in place of the estimator $d_{t-1}$ and the local data in place of a fresh minibatch.

\paragraph{Variance-reduced stochastic proximal point.}
Point-SAGA~\cite{Defazio16} applies the proximal operator of one component after a SAGA shift and, like~\eqref{e:dt}, stores the gradient read off from the proximal step; SVRP~\cite{KhaledJin23} and the methods of~\cite{TraoreEtAl24} use SVRG- and SAGA-type shifts. These are analyzed for convex finite sums, with linear rates under strong convexity or, in~\cite{TraoreEtAl24}, under the Polyak--{\L}ojasiewicz condition, and SNSPP~\cite{MilzarekSchaippUlbrich24} uses an SVRG-type shift for weakly convex finite sums.

\paragraph{Explicit estimators: SPAM and SABER.}
Closest to our setting, SPAM~\cite{KaragulyanEtAl24} considers nonconvex expectation objectives $f=\bbE_\xi f_\xi$; from the iterate $x_k$, it draws a fresh sample $\xi_k$ and solves
\begin{align*}
x_{k+1}&=\argmin_y\ f_{\xi_k}(y)+\langle \tilde d_k-\nabla f_{\xi_k}(x_k),y\rangle+\frac1{2s}\norm{y-x_k}^2,\\
\tilde d_k&=\nabla f_{\xi_k}(x_k)+(1-p)\big(\tilde d_{k-1}-\nabla f_{\xi_k}(x_{k-1})\big),
\end{align*}
with a momentum parameter $p\in(0,1]$, the analogue of our $a$.
Like ours, this is a proximal step on the full sampled loss: for quadratic losses it reads $x_{k+1}=x_k-(I/s+\nabla^2f_{\xi_k})^{-1}\tilde d_k$, while~\eqref{e:alg} gives $w_t=w_{t-1}-(\gamma I+\nabla^2\hphi_t)^{-1}\big(a\nabla\hphi_t(w_{t-1})+(1-a)d_{t-1}\big)$.
The two methods differ in the estimator.
SPAM's estimator $\tilde d_k$ is an explicit STORM estimator: the fresh sample $\xi_k$ is evaluated at $x_k$ and $x_{k-1}$, which are fixed before it is drawn, so the noise it adds to the error of $\tilde d_k$ has zero conditional mean.
The implicit direction $(x_k-x_{k+1})/s$ is used once and not fed back, and its in-sample error is at most $\delta\norm{x_{k+1}-x_k}$, because SPAM assumes $\norm{\nabla f_\xi(x)-\nabla f(x)-\nabla f_\xi(y)+\nabla f(y)}\le\delta\norm{x-y}$ for every $\xi$, $x$ and $y$.
Our $d_t$ is the implicit direction itself and is fed back into the recursion; with exact solves, or with the check of Algorithm~\ref{alg:inexact} counted as part of the solve, this needs one gradient per sample outside the subproblem instead of two (a number of inner iterations fixed in advance needs an extra pass, Appendix~\ref{app:budget}), and it is the source of the $O(1/b)$ bias of Lemma~\ref{lem:bias}.

The SARAH-type counterpart is SABER~\cite{MishchenkoEtAl23SABER}, for a finite sum $f=\frac1{N_{\rm c}}\sum_{j=1}^{N_{\rm c}}f_j$ over $N_{\rm c}$ clients.
In the version that is analyzed, with probability $p_{\rm r}$ it sets $\tilde d_k=\nabla f(x_k)$, and otherwise $\tilde d_k=\tilde d_{k-1}+\nabla f_{j_k}(x_k)-\nabla f_{j_k}(x_{k-1})$ for a sampled client $j_k$, a SARAH estimator with full-gradient resets at random times; it then solves the subproblem above with $f_{j_k}$ in place of $f_{\xi_k}$.
Its estimator is explicit in the same sense, and its implicit direction $\tilde d_k+\nabla f_{j_k}(x_{k+1})-\nabla f_{j_k}(x_k)$ has the form of our recursion with $a=0$ but is again discarded.
Under the same similarity condition for every client, without smoothness or a variance bound, it needs $O(\sqrt{N_{\rm c}}\,\delta\Delta_\phi/\epsilon^2)$ rounds with full-gradient resets, where $\Delta_\phi$ stands for the initial suboptimality of $f$; with resets computed from a sample of clients and a bound on the variance over clients, its bound keeps an error floor proportional to the inverse of the sample size.

\paragraph{What the implicit estimator adds.}
Assumption~\ref{as:smooth} implies SPAM's similarity condition with $\delta\le\alpha+\beta$, and~\ref{as:var} is its variance condition.
In our setting SPAM therefore already finds a point with $\bbE\norm{\nabla\phi}^2\le\epsilon^2$ with $O(\epsilon^{-3})$ samples, one per step after an initial batch, without restarts or a large minibatch at every step.
The sample complexity of a tilted stochastic proximal method is thus not new.
The implicit estimator and its analysis differ in three other respects.
\begin{itemize}
\item \emph{Fewer rounds.} The step size is at most $1/(4\delta)$ for SPAM (Theorems~3.2 and~3.5 in~\cite{KaragulyanEtAl24}) and $\sqrt{p_{\rm r}}/(4\delta)$ for SABER, so both need at least about $\delta\Delta_\phi/\epsilon^2$ rounds, and under~\ref{as:smooth} $\delta$ can be of order $\beta$. Our method needs about $\gamma\Delta_\phi/\epsilon^2$ rounds, up to logarithmic factors, with $\gamma$ as small as $\gamma_{\min}$ (Section~\ref{sec:tradeoff}).
\item \emph{Use of minibatches.} SPAM has a variant that samples a cohort of clients per step. The cohort is averaged only in the estimator, while each proximal step still uses the loss of a single client; the stated bound~\cite[Corollary~5.2]{KaragulyanEtAl24} keeps $O(\epsilon^{-3})$ samples only for cohorts of constant size, although other parameter choices may improve this. Our proximal step acts on the whole minibatch, and the analysis exploits the averaging (Lemma~\ref{lem:fluct}), which is what allows $\gamma$ to be much smaller than $\beta$.
\item \emph{Convex subproblems.} The analyses of SPAM and SABER tie the step size to $\delta$ alone, so when $\delta$ is small compared with $\alpha$, the subproblems can be nonconvex. Ours are strongly convex for every $\gamma>\alpha$ and can be handed to any convex solver.
\end{itemize}

\section{Discussion and open questions}
\label{sec:discussion}

\paragraph{Where the gain comes from.}
The implicit method does not use fewer samples than explicit variance-reduced methods: both need $O(\epsilon^{-3})$ (up to logarithmic factors for STORM), the optimal rate of stochastic first-order methods for mean-squared smooth problems~\cite{ArjevaniEtAl23}.
Nor does it use less computation: with DSVRG it performs about $(N_{\rm tot}/m)\log b$ gradient evaluations per machine, a factor $\log b$ more than explicit methods.
What it changes is the number of sequential rounds over which the same samples are spent.
An explicit gradient method moves by about $1/\beta$ times its gradient estimate per round, a step limited by the largest curvature of the losses.
A proximal step moves by $1/\gamma$ times the estimate, and $\gamma$ is limited only by the most negative curvature, through $\gamma>\alpha$, and by the statistical floor $\gamma\gtrsim\beta\epsilon/\sigma$ of Section~\ref{sec:tradeoff}.
The remaining ill-conditioning, a factor $\kappa'\asymp\beta/\gamma$, is moved into the strongly convex subproblem, where DSVRG pays for it with local memory, $n\gtrsim\beta/\gamma$, instead of communication.
With the smallest $\gamma$, the number of rounds therefore decreases, up to logarithmic factors, by the factor
\begin{align*}
\frac\beta{\gamma_{\min}} \asymp \min\Big\{\frac\beta\alpha,\ \frac\sigma\epsilon\Big\} .
\end{align*}
The source of the gain is the gap $\beta/\alpha$ between the two curvature bounds; Appendix~\ref{app:curvature} gives problems where this gap is large.
Once the gap exceeds $\sigma/\epsilon$, the statistical floor on $\gamma$ is the binding limit, and a larger gap brings no further gain.
The gain pays off only when a communication round is expensive compared with a gradient, in which case the implicit method can use $\min\{\nu,\beta/\gamma_{\min}\}$ times more machines than explicit methods (Section~\ref{sec:tradeoff}).
When $\alpha\asymp\beta$ there is no gap to exploit, and the implicit method offers only its black-box structure.

\paragraph{Relation to prox-oracle lower bounds.}
This is consistent with what is known about the power of proximal oracles.
Woodworth, Wang, Smith, McMahan and Srebro~\cite{WoodworthEtAl18} compare a stochastic gradient oracle with a stochastic prox oracle, which returns the proximal point of a single component $\ell(\cdot,\xi)$ and so reveals global rather than local information about it.
For sufficiently smooth convex objectives, they show that prox access does not improve the optimal complexity in their parallel oracle models: accelerated minibatch SGD is already optimal.
Prox access helps for nonsmooth objectives, through smoothing, and they identify a variance bound, under which one prox step solves a subproblem on $b$ samples, as the kind of extra structure needed to exploit a prox oracle; this is the regime of minibatch-prox~\cite{WangWangSrebro17}.
In the nonconvex stochastic setting, the analogous statement holds for samples: tilted minibatch-prox attains but does not beat the $\epsilon^{-3}$ rate of explicit variance reduction, so solving the subproblems exactly buys nothing in sample complexity.
The first-order lower bounds of~\cite{ArjevaniEtAl23} count samples, each queried at a fixed number of points chosen before it is drawn, and are stated in terms of smoothness, mean-squared smoothness, variance and initial gap (Appendix~\ref{app:lower}); they do not separate $\alpha$ from $\beta$, and they do not count communication rounds at a fixed sample budget.
The gain above lies in that parameter and that resource; whether it is optimal is open.

\paragraph{Finite sums.}
The analysis with restarts also covers an average of $N$ components, without a variance bound: with minibatches drawn with replacement and the full gradient at each restart, the method needs $O(N+\sqrt N\,\beta\Delta_\phi/\epsilon^2)$ component gradients outside the subproblems (Corollary~\ref{cor:finite-sum} in Appendix~\ref{app:finite-sum}).
This is the order of SPIDER~\cite{FangEtAl18}, in about $\gamma\Delta_\phi/\epsilon^2$ steps, where $\gamma$ can be as small as order $\max\{\alpha,\beta/\sqrt N\}$.

\paragraph{Open questions.}
Three questions remain.
First, is $b\gtrsim\sigma/\epsilon$ necessary for the implicit estimator, given that explicit estimators work with a single sample per step (Section~\ref{sec:related})?
Second, is the method optimal, that is, are $\Omega(\epsilon^{-3})$ samples and about $\alpha\Delta_\phi/\epsilon^2$ rounds necessary for methods that may reuse their samples adaptively (Appendix~\ref{app:lower})?
Third, can $\gamma$ be chosen without knowing $\alpha$? For deterministic problems, slow convergence of the inner solver reveals that the subproblem is not strongly convex enough~\cite{CarmonEtAl17Guilty}, and the proximal weight can then be increased~\cite{PaquetteEtAl18}. Here, such a rule would make $\gamma$ depend on the minibatch, which the analysis does not allow.

%% file: 5_appendix.tex
\section{Notation}
\label{app:notation}

Table~\ref{tab:notation} lists the symbols used throughout the paper and where each is defined.

\begin{table}[p]
\centering
\caption{Notation.}
\label{tab:notation}
\small
\renewcommand{\arraystretch}{1.05}
\begin{tabular}{lp{0.6\linewidth}l}
\toprule
Symbol & Meaning & Defined in \\
\midrule
\multicolumn{3}{l}{\emph{Problem and assumptions}} \\
$\ell(w,\xi)$, $\mathcal{D}$ & loss on sample $\xi$, data distribution & \S\ref{sec:intro} \\
$\phi$, $\phi^*$ & population objective $\bbE_{\xi\sim\mathcal{D}}\ell(\cdot,\xi)$ and its infimum & \S\ref{sec:intro}, \ref{as:inf} \\
$\epsilon$ & target accuracy for $\bbE\norm{\nabla\phi}$ & \S\ref{sec:intro} \\
$\beta$, $\alpha$ & smoothness and weak-convexity constants of each $\ell(\cdot,\xi)$ & \ref{as:smooth} \\
$\sigma^2$ & variance bound on stochastic gradients & \ref{as:var} \\
\midrule
\multicolumn{3}{l}{\emph{Algorithm}} \\
$w_0$, $\gamma$ & initial point; proximal weight, $\gamma>\alpha$ & Alg.~\ref{alg:exact} \\
$\mathcal{B}_t$, $b$ & minibatch at step $t\ge1$ and its size & Alg.~\ref{alg:exact} \\
$\mathcal{B}_0$, $b_0$ & initial (or restart) batch and its size & Alg.~\ref{alg:exact} \\
$a$ & forgetting factor; $a=1$ is plain minibatch-prox & Alg.~\ref{alg:exact} \\
$q$ & restart period ($q=\infty$: no restarts) & Alg.~\ref{alg:exact} \\
$T$ & number of steps (outer iterations) & Alg.~\ref{alg:exact} \\
$m$, $K_{\rm in}$, $R_{\rm in}$ & machines, inner solver steps, inner communication rounds & \S\ref{sec:inexact}, \S\ref{sec:inner-cost}, \S\ref{sec:distributed} \\
$n$, $\nu$ & samples stored per machine, $t_{\rm comm}/t_{\rm grad}$ & \S\ref{sec:distributed}, \S\ref{sec:tradeoff} \\
$\hphi_t$, $\hf_t$, $\HG_t$ & minibatch loss, tilted loss, subproblem objective & Table~\ref{tab:losses} \\
$f_t$, $G_t$ & population versions of $\hf_t$, $\HG_t$ & Table~\ref{tab:losses} \\
$h_t(w,\xi)$ & per-sample tilted loss, $\hf_t = \frac1b\sum_{\xi\in\mathcal{B}_t}h_t(\cdot,\xi)$ & Table~\ref{tab:losses} \\
\midrule
\multicolumn{3}{l}{\emph{Iterates}} \\
$w_t$, $w_t^*$ & minimizers of $\HG_t$ (iterate of Algorithm~\ref{alg:exact}) and of $G_t$ & \eqref{e:alg}, Table~\ref{tab:losses} \\
$\tilde w_t$, $\tilde w^{(i)}$, $\tilde w^{(ij)}$ & inexact iterate ($\tilde\Delta_t$, $\tilde d_t$, $\tilde g_t$, $\tilde V_t$ use it); with $\xi_i$ (and $\xi_j$) replaced & \S\ref{sec:inexact-solves}, App.~\ref{app:sharp-inexact} \\
$d_t$ & gradient estimator, $d_t = \gamma(w_{t-1}-w_t)$ (reset at restarts) & Alg.~\ref{alg:exact} \\
$g_t$ & estimator error $d_t-\nabla\phi(w_t)$ & \S\ref{sec:alg} \\
$\Delta_t$ & step $w_{t-1}-w_t$ & \S\ref{sec:alg} \\
$\Delta_\phi$ & initial suboptimality $\phi(w_0)-\phi^*$ & \S\ref{sec:intro} \\
$\bbE_t$ & expectation over $\mathcal{B}_t$ (and $\omega$, for inexact solves) given the past & \S\ref{sec:setting} \\
$\hat w_t$, $\hat w^{(i)}$, $\hat w^{(ij)}$ & exact minimizer of $\HG_t$ in Alg.~\ref{alg:inexact}; with $\xi_i$ (and $\xi_j$) replaced & \S\ref{sec:inexact-solves}, Lemmas~\ref{lem:stab}, \ref{lem:fluct} \\
$r_t$, $\omega$ & residual $\nabla\HG_t(\tilde w_t)$; solver's internal randomness & \S\ref{sec:inexact-solves} \\
$\HG_t^*$ & minimum of $\HG_t$ in Algorithm~\ref{alg:inexact}, attained at $\hat w_t$ & \S\ref{sec:inner-cost} \\
\midrule
\multicolumn{3}{l}{\emph{Analysis}} \\
$\lambda$, $\rho$ & $\gamma-\alpha$, $\ \gamma/\lambda$ & \S\ref{sec:alg}, \eqref{e:rho-c0} \\
$V_t$ & error increment $\nabla\hf_t(w_t)-\nabla f_t(w_t)$ & Lemma~\ref{lem:rec} \\
$u_t$, $\zeta_t$ & bias $\bbE_tV_t$ and martingale part $V_t-u_t$ (or with $\tilde V_t$) & \S\ref{sec:restart}, \S\ref{sec:inexact-solves} \\
$C$, $K_1$, $K_2$ & $2\beta^2/\lambda$, $\ 251\beta^2$, $\ 126$ & Lemma~\ref{lem:bias}, \eqref{e:K12} \\
$c_0$, $c_1$ & $\max\{12K_1/(\gamma\lambda),5C/\sqrt{\gamma\lambda}\}$, $\ \sqrt{96\rho K_2c_0}$ & \eqref{e:rho-c0}, Corollary~\ref{cor:storm} \\
$S$, $S_T$ & $\sum\bbE\norm{\Delta_t}^2$ (or $\norm{\tilde\Delta_t}^2$) over an epoch, over $T$ steps & \S\ref{sec:restart}, App.~\ref{sec:storm}, \S\ref{sec:inexact-solves} \\
$N_t$, $R_t$ & $V_t$ at $w_t^*$ in place of $w_t$, and the remainder $V_t-N_t$ & Lemma~\ref{lem:fluct}, App.~\ref{app:sharp-inexact} \\
$D$, $M$ & $\norm{w_t^*-w_{t-1}}$, and $\beta^2D^2+a^2\sigma^2$ & Lemma~\ref{lem:fluct}, App.~\ref{app:sharp-inexact} \\
$\kappa'$, $\chi_k$ & condition number $(\beta+\gamma)/\lambda$ of $\HG_t$; solver's reduction factor & \S\ref{sec:inner-cost} \\
$\theta$, $\epsilon_{\rm in}$ & $\min\{\lambda/4,\beta/(4b)\}$ (Algorithm~\ref{alg:inexact}), $\ \theta^2/(4(\beta+\gamma)^2)$ & \S\ref{sec:inexact-solves}, \eqref{e:eps-in} \\
$\kappa_b$, $\kappa_{b,\rm in}$ & $1+13\beta/(\lambda\sqrt b)$, $\ 1+20\beta/(\lambda\sqrt b)$ & Lemma~\ref{lem:fluct}, App.~\ref{app:sharp-inexact} \\
$\gamma_{\min}$, $N_{\rm tot}$ & smallest possible $\gamma$; total number of samples & \S\ref{sec:tradeoff}; \S\ref{sec:restart}, \S\ref{sec:tradeoff} \\
\bottomrule
\end{tabular}
\end{table}

\section{Upper and lower curvature}
\label{app:curvature}

This appendix relates the two curvature constants of Assumption~\ref{as:main} to the literature, and discusses when $\alpha$ is much smaller than $\beta$.

\paragraph{Role in the literature.}
Assumption~\ref{as:smooth} bounds the curvature of the losses from above by $\beta$ and from below by $-\alpha$.
The lower bound appears under several names, including almost convexity, bounded nonconvexity and weak convexity~\cite{CarmonEtAl18Accel,AllenZhu17Natasha,PaquetteEtAl18}.
When $\alpha\ll\beta$, it governs the complexity of several problems.
\begin{itemize}
\item \emph{Deterministic gradients.} Proximal point with accelerated inner solves finds an $\epsilon$-stationary point with $\tilde O\big(\sqrt{\beta/\alpha}+\sqrt{\alpha\beta}\,\Delta_\phi/\epsilon^2\big)$ gradient evaluations, compared with $O(\beta\Delta_\phi/\epsilon^2)$ for gradient descent~\cite[Lemma~3.1]{CarmonEtAl18Accel}.
\item \emph{Finite sums.} For $N$ components, proximal point with accelerated SVRG needs $\tilde O\big(N+(N\alpha+N^{3/4}\sqrt{\alpha\beta})\Delta_\phi/\epsilon^2\big)$ component gradients, as observed by~\cite{CarmonEtAl18Accel} and others and stated in~\cite{AllenZhu17Natasha}. Among linear-span randomized first-order methods, this is optimal up to logarithmic factors for $\alpha\lesssim\beta/\sqrt N$ when only the average is $\alpha$-weakly convex and the components are $\beta$-smooth on average: \cite[Theorem~4.5]{ZhouGu19} gives the lower bound $\Omega\big(\Delta_\phi\epsilon^{-2}\min\{N^{3/4}\sqrt{\alpha\beta},\sqrt N\,\beta\}\big)$ for this class~\cite[Remark~4.6]{ZhouGu19}. When every component is $\alpha$-weakly convex and $\beta$-smooth, as in~\ref{as:smooth}, the optimal count among such methods for $\alpha\lesssim\beta/N$ is of order $\sqrt{N\alpha\beta}\,\Delta_\phi/\epsilon^2$ up to logarithmic factors: \cite[Theorem~4.7]{ZhouGu19} gives the lower bound, and \cite[Remark~4.8]{ZhouGu19} points to methods that attain it.
\item \emph{Stochastic gradients.} Here the lower curvature is harder to exploit: \cite{AllenZhu18Natasha2} notes that classical stochastic methods cannot use it, and its online method Natasha1.5 does so at the rate $O(\epsilon^{-3}+\alpha^{1/3}\epsilon^{-10/3})$, with the other parameters hidden, which improves on the $O(\epsilon^{-10/3})$ rate of SCSG~\cite{LeiEtAl17SCSG} when $\alpha$ is small and predates SPIDER. The $O(\epsilon^{-3})$ sample complexity of SPIDER-type methods does not involve $\alpha$, and neither does the matching lower bound~\cite{ArjevaniEtAl23}.
\item \emph{Distributed and federated learning.} FedProx~\cite{LiEtAl20FedProx} assumes that each local objective is smooth with Hessian bounded below by $-L_-I$, and its nonconvex analysis takes the proximal weight $\mu>L_-$, the same condition as $\gamma>\alpha$ here.
FedDyn~\cite{AcarEtAl21} instead takes its proximal weight at least $20L$ divided by the fraction of devices sampled per round in its nonconvex analysis, where $L$ is the smoothness constant of the local losses, and assumes that the local subproblems are solved exactly.
\end{itemize}
Catalyst-type schemes~\cite{PaquetteEtAl18} likewise wrap convex solvers around proximal subproblems, adapting to an unknown weak convexity constant.
For nonsmooth losses, weak convexity is a common structural assumption: stochastic subgradient methods find a point whose Moreau envelope has gradient at most $\epsilon$ with $O(\epsilon^{-4})$ queries for a weakly convex, Lipschitz function~\cite{DavisDrusvyatskiy19}, and a recent lower bound shows that this is optimal even for exact first-order oracles, including the linear dependence on the weak convexity constant~\cite{LiPan26}.

\paragraph{Is $\alpha$ small in practice?}
The evidence for neural networks concerns the Hessian of the training objective along the optimization path, not the global per-sample bound in~\ref{as:smooth}, and it is mixed.
For small networks, negative eigenvalues at the end of training are orders of magnitude smaller than the large positive ones~\cite{SagunEtAl18}, and a method that runs accelerated gradient descent on proximally regularized subproblems never detected negative curvature on a small MNIST network~\cite{CarmonEtAl17Guilty}.
For ResNets, large negative eigenvalues dominate at initialization but disappear within less than $1\%$ of the training steps; at the end of training the negative part is small on CIFAR-10 but comparable to the positive part in $L_1$ energy on ImageNet~\cite{GhorbaniEtAl19}.
The ratio $\beta/\alpha$ is provably large, globally and per sample, when the nonconvexity comes from a term whose curvature the user chooses, such as a smooth nonconvex sparsity penalty added to a convex loss.
For logistic regression on $w\in\mathbb{R}^d$ with features $\norm{x}\le B_x$ and the penalty $\mu_R\sum_{j=1}^d\log(1+w_j^2/\tau_R^2)$ with weight $\mu_R>0$ and scale $\tau_R>0$, \ref{as:smooth} holds with $\alpha=\mu_R/(4\tau_R^2)$ and $\beta=B_x^2/4+2\mu_R/\tau_R^2$, so $\beta/\alpha=\tau_R^2B_x^2/\mu_R+8$, which is large when the penalty is weak compared with the data term; the penalty is deterministic and does not contribute to $\sigma$.

\section{Why a direct analysis fails}
\label{app:why}

This appendix explains why the natural first attempt, Algorithm~\ref{alg:exact} with $a=0$ and no restarts, does not give variance reduction, as stated at the beginning of Section~\ref{sec:restart}.
We first recall the explicit case, and then show where the argument breaks down for the implicit update.

\subsection{The explicit case}

For explicit SARAH/SPIDER, the new point is fixed \emph{before} the minibatch is drawn.
In our indexing, SARAH~\cite[Algorithm~1]{NguyenEtAl17} sets $w_t = w_{t-1}-\eta\,d_{t-1}$ with a step size $\eta$, a function of the past, and only then uses the minibatch $\mathcal{B}_t$ to update $d_t = d_{t-1}+\nabla\hphi_t(w_t)-\nabla\hphi_t(w_{t-1})$; SPIDER~\cite[Algorithm~1]{FangEtAl18} does the same with a normalized step $w_t = w_{t-1}-\eta\,d_{t-1}/\norm{d_{t-1}}$, or a step size $\eta_{t-1}$ that depends on $\norm{d_{t-1}}$.
Both analyses track the error of the estimator at the current point, $d_t-\nabla\phi(w_t)$, which is our $g_t$ (it is $v_k-\nabla f(x_k)$ in~\cite[Lemma~2]{FangEtAl18}).
The estimator $d_t$ is biased~\cite[eq.~(5)]{NguyenEtAl17}, but because $w_t$ and $w_{t-1}$ are fixed given the past, its error increment $g_t-g_{t-1} = \nabla\hphi_t(w_t)-\nabla\hphi_t(w_{t-1})-\big(\nabla\phi(w_t)-\nabla\phi(w_{t-1})\big)$ has conditional mean zero: $\bbE_t[g_t-g_{t-1}] = \0$.
The increments are then orthogonal and squared errors add up:
\begin{align} \label{e:spider}
\bbE\norm{g_t}^2 = \bbE\norm{g_0}^2+\sum_{\tau=1}^t\bbE\norm{g_\tau-g_{\tau-1}}^2 \le \bbE\norm{g_0}^2+\frac{\beta^2}b\sum_{\tau=1}^t\bbE\norm{\Delta_\tau}^2.
\end{align}
Each increment is of size $\norm{\Delta_\tau}/\sqrt b$, and $t$ orthogonal increments sum to $O(\sqrt{t/b})$, not $O(t/\sqrt b)$.
This is what permits epochs of length $q\approx b$~\cite{FangEtAl18,WangEtAl19SpiderBoost}.

\subsection{Accumulating the error in norm}

For the implicit update, \eqref{e:var} with $a=0$ gives $\bbE_t\norm{g_t-g_{t-1}}^2\le\frac{K_1}b\bbE_t\norm{\Delta_t}^2$, the same order as~\eqref{e:spider}.
Combining this with the triangle inequality gives
\begin{align*}
\norm{g_t}\le\norm{g_0}+\sum_{\tau=1}^t\norm{g_\tau-g_{\tau-1}},
\qquad\text{hence}\qquad
\bbE\norm{g_t}^2\le2\bbE\norm{g_0}^2+\frac{2tK_1}b\sum_{\tau=1}^t\bbE\norm{\Delta_\tau}^2.
\end{align*}
This treats the increments as if they were all aligned.
Summing Lemma~\ref{lem:descent} over $t\le T$ produces a term at most $\frac{T^2K_1}{\gamma b}\sum_t\bbE\norm{\Delta_t}^2$, and absorbing it into the left-hand side requires
\begin{align*}
b \ge \frac{4K_1T^2}{\gamma\lambda} = \Omega(T^2).
\end{align*}
To reach $\bbE\norm{\nabla\phi}^2\le\epsilon^2$ one needs $T\asymp\gamma\Delta_\phi/\epsilon^2$, so $b\asymp\epsilon^{-4}$ and the total sample count is $Tb\asymp\epsilon^{-6}$.
This is worse than plain minibatch-prox: the triangle inequality discards all of the variance reduction.

\subsection{Orthogonality genuinely fails}

One cannot simply use~\eqref{e:spider} instead.
By Lemma~\ref{lem:rec}, $g_t-g_{t-1} = V_t$ is the gradient generalization gap at $w_t$, and $w_t$ depends on $\mathcal{B}_t$, so $\bbE_tV_t\ne\0$ in general, whatever the value of $\alpha\ge0$.
A quadratic example shows this.
Let $\ell(w,\xi) = \frac12w^\top A_\xi w+c_\xi^\top w$ with a random symmetric matrix $A_\xi$, $\bbE A_\xi = \bar A$, and a random vector $c_\xi$, let $Z_t := \frac1b\sum_{\xi\in \mathcal{B}_t}A_\xi-\bar A$, and let $H := \bar A+\gamma I$.
Then $V_t = Z_t(w_t-w_{t-1}) = -Z_t\Delta_t$, and the optimality condition gives $\Delta_t = (H+Z_t)^{-1}d_{t-1}$.
Expanding $(H+Z)^{-1} = H^{-1}-H^{-1}ZH^{-1}+O(\norm Z^2)$ and using $\bbE Z_t = \0$,
\begin{align*}
\bbE_t V_t = -\bbE_t\big[Z_t(H+Z_t)^{-1}\big]d_{t-1} = \bbE_t\big[Z_tH^{-1}Z_t\big]H^{-1}d_{t-1}+O(b^{-3/2}),
\end{align*}
which is of order $1/b$ and nonzero in general.
So there are two options, both unusable: assume orthogonality, which is false, or use the triangle inequality, which is too lossy.
The missing ingredient is~\eqref{e:bias}: the bias is smaller than the fluctuation by a factor $\sqrt b$.

\subsection{Without forgetting, the error freezes}

Even with a correct accounting of the bias, $a=0$ without restarts should not be expected to converge to a stationary point of $\phi$ when the minibatch size is fixed and the number of steps grows.
The argument is heuristic.
By per-sample smoothness,
\begin{align*}
\norm{g_t-g_{t-1}} = \norm{\big[\nabla\hphi_t(w_t)-\nabla\hphi_t(w_{t-1})\big]-\big[\nabla\phi(w_t)-\nabla\phi(w_{t-1})\big]}\le2\beta\norm{\Delta_t}.
\end{align*}
As the steps shrink, the corrections vanish and $g_t\to g_\infty$, and nothing drives $g_\infty$ to zero.
The iterates converge to a point where $d_t=\0$, that is, $\nabla\phi(w) = -g_\infty$: a stationary point of the tilted objective $\phi(w)+g_\infty^\top w$.
The error accumulated during the early iterations, when the steps are large, is never forgotten.
The estimator must therefore be refreshed, either by restarts (Section~\ref{sec:restart}) or by a forgetting factor $a>0$ (Section~\ref{sec:forget}).

In a simple example, the failure to converge to a stationary point can be proved.
Take losses that differ only by a linear term, with $\beta>0$,
\begin{align*}
\ell(w,\xi) = \frac\beta2\norm{w}^2+\langle c_\xi,w\rangle,
\qquad \bbE\,c_\xi=\0,
\qquad \bbE\norm{c_\xi}^2=\sigma^2 ,
\end{align*}
which satisfy Assumption~\ref{as:main}.
With $a=0$, the tilt cancels the terms $c_\xi$, so $V_t=\0$ and, by Lemma~\ref{lem:rec}, $g_t=g_0$ for every $t$.
The optimality condition of~\eqref{e:alg} reads $(\beta+\gamma)\Delta_t=d_{t-1}$, so $d_t=\gamma\Delta_t=\frac\gamma{\beta+\gamma}\,d_{t-1}\to\0$.
Hence $\nabla\phi(w_t)=d_t-g_t\to-g_0$, where $\bbE\norm{g_0}^2=\sigma^2/b_0$: without restarts, $\bbE\norm{\nabla\phi(w_t)}^2$ converges to $\sigma^2/b_0$, for every minibatch size $b$.

\section{Proofs for the forgetting factor}
\label{sec:storm}
This appendix proves Theorem~\ref{thm:storm} and Corollary~\ref{cor:storm} (Section~\ref{sec:forget}), the rate and the sample complexity of Algorithm~\ref{alg:exact} with a forgetting factor $a\in(0,1]$ and no restarts ($q=\infty$), and parts~(b) of Proposition~\ref{prop:inexact} and Corollary~\ref{cor:inexact}, their counterparts for inexact solves.
It uses Lemmas~\ref{lem:descent}--\ref{lem:fluct} and, from Section~\ref{sec:restart}, the split $V_t=u_t+\zeta_t$ into bias and martingale part and the constants $\rho=\gamma/\lambda$ and $c_0$ of~\eqref{e:rho-c0}.

By~\eqref{e:unroll},
\begin{align*}
g_t = (1-a)^tg_0+\sum_{\tau\le t}(1-a)^{t-\tau}u_\tau+\sum_{\tau\le t}(1-a)^{t-\tau}\zeta_\tau .
\end{align*}
Split $\norm{g_t}^2$ with $\norm{x+y+z}^2\le3(\norm x^2+\norm y^2+\norm z^2)$, and use orthogonality of the $\zeta_\tau$, the weighted Cauchy--Schwarz inequality
\begin{align*}
\Big\|\sum_\tau(1-a)^{t-\tau}u_\tau\Big\|^2\le\frac1a\sum_\tau(1-a)^{t-\tau}\norm{u_\tau}^2,
\end{align*}
and $\sum_{k\ge0}(1-a)^{2k}\le\sum_{k\ge0}(1-a)^k\le1/a$.
Together with Lemma~\ref{lem:fluct} and, from Lemma~\ref{lem:bias}, $\bbE\norm{u_\tau}^2\le\frac{2C^2}{b^2}\bbE\norm{\Delta_\tau}^2+\frac{4a^2\beta^2\sigma^2}{\lambda^2b^2}$, summing over $t\le T$ gives, with $S_T := \sum_{t=1}^T\bbE\norm{\Delta_t}^2$,
\begin{align} \label{e:storm-gsum}
\sum_{t=1}^T\bbE\norm{g_t}^2 \le \frac{3\sigma^2}{ab_0}+\Big(\frac{3K_1}{ab}+\frac{6C^2}{a^2b^2}\Big)S_T+T\Big(\frac{3K_2\,a\sigma^2}b+\frac{12\beta^2\sigma^2}{\lambda^2b^2}\Big).
\end{align}

\begin{proof}[Proof of Theorem~\ref{thm:storm}]
The condition $ab\ge c_0$ gives $\frac{3K_1}{ab}+\frac{6C^2}{a^2b^2}\le\frac{\gamma\lambda}2$, and $S_T$ is finite, as shown at the start of the proof of Theorem~\ref{thm:restart}.
Summing Lemma~\ref{lem:descent} over $t\le T$ and using~\eqref{e:storm-gsum},
\begin{align*}
\frac\lambda4S_T \le \Delta_\phi+\frac{3\sigma^2}{2\gamma ab_0}+T\Big(\frac{3K_2\,a\sigma^2}{2\gamma b}+\frac{6\beta^2\sigma^2}{\gamma\lambda^2b^2}\Big).
\end{align*}
As in the proof of Theorem~\ref{thm:restart}, $\norm{\nabla\phi(w_t)}^2\le2\gamma^2\norm{\Delta_t}^2+2\norm{g_t}^2$, so, by~\eqref{e:storm-gsum} and $\lambda\le\gamma$,
\begin{align*}
\frac1T\sum_{t=1}^T\bbE\norm{\nabla\phi(w_t)}^2
&\le 3\gamma^2\,\frac{S_T}T+\frac{6\sigma^2}{ab_0T}+\frac{6K_2\,a\sigma^2}b+\frac{24\beta^2\sigma^2}{\lambda^2b^2} \\
&\le \frac{12\rho\gamma\Delta_\phi}T+(18\rho+6)\Big(\frac{\sigma^2}{ab_0T}+\frac{K_2\,a\sigma^2}b+\frac{4\beta^2\sigma^2}{\lambda^2b^2}\Big),
\end{align*}
where the second step uses the bound on $S_T$; the claim follows, since $18\rho+6\le24\rho$.
\end{proof}

\begin{proof}[Proof of Corollary~\ref{cor:storm}]
\pstep{Conditions of Theorem~\ref{thm:storm}.}
Since $\gamma\ge2\alpha$, we have $\lambda\ge\gamma/2$ and $1\le\rho\le2$, and~\eqref{e:c0-range} gives $3012\beta^2/\gamma^2\le c_0\le6024\beta^2/\gamma^2$.
Since $K_2=126$, $c_1^2=12096\,\rho c_0$, so
\begin{align*}
\frac{c_1}{c_0}=\sqrt{\frac{12096\,\rho}{c_0}}\ge\sqrt{\frac{12096}{6024}}\;\frac\gamma\beta\ge\frac\gamma\beta\ge\frac\epsilon\sigma,
\qquad\text{hence}\qquad
b\ge\frac{c_1\sigma}\epsilon\ge c_0\ge\frac{32\beta^2}{\gamma^2}\ge\frac{8\beta^2}{\lambda^2}.
\end{align*}
Therefore $a=c_0/b\in(0,1]$ and $ab=c_0$, and Theorem~\ref{thm:storm} applies.

\pstep{Accuracy.}
Each of the four terms of its bound is at most $\epsilon^2/4$: the first two by the choice of $T$ and $b_0$, and the last two because $b\ge c_1\sigma/\epsilon$ and $c_0\ge12K_1/(\gamma\lambda)=3012\beta^2/(\gamma\lambda)$ give
\begin{align*}
\frac{24\rho K_2\,a\sigma^2}b=\frac{24\rho K_2c_0\sigma^2}{b^2}\le\frac{24\rho K_2c_0}{c_1^2}\,\epsilon^2=\frac{\epsilon^2}4,
\qquad
\frac{96\rho\,\beta^2\sigma^2}{\lambda^2b^2}\le\frac{\beta^2}{\lambda^2K_2c_0}\,\epsilon^2\le\frac{\rho}{3012\,K_2}\,\epsilon^2\le\frac{\epsilon^2}4 .
\end{align*}

\pstep{Bounds on $b$ and $T$.}
Since $c_1\sigma/\epsilon\ge c_0\ge3012$, rounding up costs at most a factor $1.01$, so
\begin{align*}
\sqrt{12096\,\rho c_0}\;\frac\sigma\epsilon\le b\le1.01\sqrt{12096\,\rho c_0}\;\frac\sigma\epsilon,
\end{align*}
and the bounds on $c_0$ and $\rho$ give the claimed bounds on $b$.
Since $1/a=b/c_0$, $T\le48\rho\gamma\Delta_\phi/\epsilon^2+b/c_0+1$, where
\begin{align*}
\frac b{c_0}+1\le1.01\sqrt{\frac{12096\,\rho}{c_0}}\;\frac\sigma\epsilon+1\le\frac{3\gamma\sigma}{\beta\epsilon}+1\le\frac{4\gamma\sigma}{\beta\epsilon},
\end{align*}
which gives the claimed bounds on $T$.

\pstep{Sample count.}
Since $aT\ge1$ and $\epsilon\le\sigma$, the initial batch satisfies $b_0\le1+96\rho\sigma^2/\epsilon^2\le193\,\sigma^2/\epsilon^2$.
Moreover, $b\le b^2/c_0$ because $b\ge c_0$, and $b^2/c_0\le1.01^2\cdot12096\,\rho\,\sigma^2/\epsilon^2\le24700\,\sigma^2/\epsilon^2$.
The total number of samples is therefore
\begin{align*}
Tb+b_0\le\frac{48\rho\gamma\Delta_\phi}{\epsilon^2}\,b+\frac{2b^2}{c_0}+b_0
\le96\cdot12200\,\frac{\beta\Delta_\phi\,\sigma}{\epsilon^3}+\big(2\cdot24700+193\big)\frac{\sigma^2}{\epsilon^2},
\end{align*}
which gives the claim.
\end{proof}

The condition $T\ge1/a$ costs at most of order $b^2/c_0$ samples, that is, of order $\sigma^2/\epsilon^2$; without it, $b_0$ would grow like $\sigma^2b/(c_0\gamma\Delta_\phi)$ when $aT<1$, which is large when $\Delta_\phi$ is small.

\begin{remark}[Comparison with explicit STORM]
Explicit STORM~\cite{CutkoskyOrabona19} can use $b=1$.
For $\gamma\asymp\beta$, the analysis above needs $b\asymp\sigma/\epsilon$ and $a\asymp1/b$, for two reasons.
First, the implicit step has an $O(1/b)$ bias per step, which accumulates over the $1/a$ steps the estimator remembers.
Second, the fraction $a$ of raw gradient noise left in $h_t$ adds a bias of order $a\beta\sigma/(\lambda b)$ per step, which accumulates to $\beta\sigma/(\lambda b)$.
When $\epsilon\lesssim\beta\Delta_\phi/\sigma$, the number of sequential steps is $T\asymp\gamma\Delta_\phi/\epsilon^2$; the work within each step parallelizes, in line with the large-minibatch motivation of minibatch-prox~\cite{WangSrebro19}.
Whether $b\gtrsim\sigma/\epsilon$ is necessary for implicit methods is open.
\end{remark}

\paragraph{Inexact solves.}
Parts~(b) of Proposition~\ref{prop:inexact} and Corollary~\ref{cor:inexact} extend Theorem~\ref{thm:storm} and Corollary~\ref{cor:storm} to the inexact solves of Section~\ref{sec:inexact-solves}.
\begin{proof}[Proof of Proposition~\ref{prop:inexact}(b)]
The proof of part~(a) of Proposition~\ref{prop:inexact} establishes the descent inequality~\eqref{e:descent-inexact-exp}, the error recursion, the gradient bound~\eqref{e:grad-inexact} and the bounds~\eqref{e:zeta-u-inexact} on $\zeta_t$ and $u_t$ for every $a$, under the residual condition~\eqref{e:RC}. It also shows, for every $a$, that the second moments are finite, so $S_T$ below is finite.
The derivation of~\eqref{e:storm-gsum}, with these bounds in place of those of Lemmas~\ref{lem:bias} and~\ref{lem:fluct} and with $S_T := \sum_{t=1}^T\bbE\norm{\tilde\Delta_t}^2$, gives
\begin{align*}
\sum_{t=1}^T\bbE\norm{\tilde g_t}^2\le\frac{3\sigma^2}{ab_0}+\Big(\frac{12K_1}{ab}+\frac{24C^2}{a^2b^2}\Big)S_T+T\Big(\frac{6K_2\,a\sigma^2}b+\frac{12\beta^2\sigma^2}{\lambda^2b^2}\Big),
\end{align*}
and $ab\ge8c_0$ bounds the coefficient of $S_T$ by $\frac{\gamma\lambda}8+\frac{24\gamma\lambda}{64\cdot25}\le\frac{\gamma\lambda}4$.
Write $E := \frac{6K_2\,a\sigma^2}b+\frac{12\beta^2\sigma^2}{\lambda^2b^2}$.
Summing~\eqref{e:descent-inexact-exp} over $t\le T$ as in the proof of part~(a) gives
\begin{align*}
\frac{S_T}T\le\frac{16}{3\lambda}\Big(\frac{\Delta_\phi}T+\frac{3\sigma^2}{\gamma ab_0T}+\frac E\gamma\Big),
\end{align*}
and~\eqref{e:grad-inexact} gives
\begin{align*}
\frac1T\sum_{t=1}^T\bbE\norm{\nabla\phi(\tilde w_t)}^2\le4\gamma^2\frac{S_T}T+\frac{9\sigma^2}{ab_0T}+3E
\le\frac{64\rho\gamma\Delta_\phi}{3T}+\frac{(64\rho+9)\sigma^2}{ab_0T}+\Big(\frac{64}3\rho+3\Big)E,
\end{align*}
which gives the claim, since $(\frac{64}3\rho+3)\cdot6\le146\rho$ and $(\frac{64}3\rho+3)\cdot12\le292\rho$.
\end{proof}

\begin{proof}[Proof of Corollary~\ref{cor:inexact}(b)]
As before, $\lambda\ge\gamma/2$, $1\le\rho\le2$ and $3012\beta^2/\gamma^2\le c_0\le6024\beta^2/\gamma^2$, by~\eqref{e:c0-range}. Moreover, $c_1\sigma/\epsilon\ge\sqrt2\,c_0$, by the first step of the proof of Corollary~\ref{cor:storm} and $12096/6024\ge2$.

\pstep{Conditions of Proposition~\ref{prop:inexact}(b).}
Hence $b\ge7c_1\sigma/\epsilon\ge8c_0\ge64\beta^2/\gamma^2\ge16\beta^2/\lambda^2$, so $a=8c_0/b\in(0,1]$ and $ab=8c_0$.

\pstep{Accuracy.}
The first two terms of the bound are at most $\epsilon^2/4$ by the choice of $T$ and $b_0$, and so are the last two, because $b\ge7c_1\sigma/\epsilon$, $c_1^2=96\rho K_2c_0$ and $c_0\ge3012\beta^2/(\gamma\lambda)$ give
\begin{align*}
\frac{146\rho K_2\,a\sigma^2}b=\frac{1168\,\rho K_2c_0\sigma^2}{b^2}\le\frac{1168}{49\cdot96}\,\epsilon^2\le\frac{\epsilon^2}4,
\qquad
\frac{292\rho\,\beta^2\sigma^2}{\lambda^2b^2}\le\frac{292}{49\cdot96}\cdot\frac{\rho}{3012\,K_2}\,\epsilon^2\le\frac{\epsilon^2}4 .
\end{align*}

\pstep{Orders.}
Since $c_0\asymp\beta^2/\gamma^2$ and $\rho\asymp1$, $b\asymp c_1\sigma/\epsilon\asymp(\beta/\gamma)\,\sigma/\epsilon$ and $1/a=b/(8c_0)\asymp\gamma\sigma/(\beta\epsilon)$; the latter is at least $1$, so rounding does not change the order of $T$, and $T\asymp\gamma\Delta_\phi/\epsilon^2+\gamma\sigma/(\beta\epsilon)$.
Since $aT\ge1$, $b_0=O(\sigma^2/\epsilon^2)$, and
\begin{align*}
Tb+b_0=O\Big(\frac{\gamma\Delta_\phi}{\epsilon^2}\cdot\frac{\beta\sigma}{\gamma\epsilon}+\frac{\gamma\sigma}{\beta\epsilon}\cdot\frac{\beta\sigma}{\gamma\epsilon}+\frac{\sigma^2}{\epsilon^2}\Big)=O\Big(\frac{\beta\Delta_\phi\,\sigma}{\epsilon^3}+\frac{\sigma^2}{\epsilon^2}\Big),
\end{align*}
which is the claim.
\end{proof}

\section{The number of inner iterations}
\label{app:budget}
This appendix proves Lemma~\ref{lem:terminate} and the iteration counts of Section~\ref{sec:inner-cost} for solvers that are stopped by the check~\eqref{e:S} of Algorithm~\ref{alg:inexact}.
It then analyzes the alternative of stopping after a number $K_{\rm in}$ of inner iterations fixed in advance, and compares the two.
Throughout, the solver satisfies~\eqref{e:rate}, and we condition on the past and on $\mathcal{B}_t$ unless stated otherwise.
As in Section~\ref{sec:inner-cost}, the iteration counts assume $\gamma\le\beta$ and $b\ge16\beta^2/\lambda^2$; Lemmas~\ref{lem:terminate} and~\ref{lem:residual} do not need these two conditions.

\paragraph{The reduction factor.}
Since $\theta=\min\{\lambda/4,\beta/(4b)\}$, the factor~\eqref{e:eps-in} satisfies
\begin{align} \label{e:eps-in-max}
\frac1{\epsilon_{\rm in}} = 64\,(\beta+\gamma)^2\max\Big\{\frac1{\lambda^2},\ \frac{b^2}{\beta^2}\Big\} = 64\max\Big\{\kappa'^2,\ \Big(1+\frac\gamma\beta\Big)^2b^2\Big\} .
\end{align}
The second term is the larger one exactly when $b\ge\beta/\lambda$, that is, when $\theta=\beta/(4b)$.
This is the case here, because $\lambda\le\gamma\le\beta$ and $b\ge16\beta^2/\lambda^2\ge16\beta/\lambda$, and~\eqref{e:eps-in-b} follows.

\begin{proof}[Proof of Lemma~\ref{lem:terminate}]
Let $L':=\beta+\gamma$, $D_0:=\norm{\tilde w_{t-1}-\hat w_t}$ and $e:=\HG_t(w)-\HG_t^*$.
The subproblem is $L'$-smooth and $\lambda$-strongly convex, so $\HG_t(\tilde w_{t-1})-\HG_t^*\le\frac{L'}2D_0^2$, and therefore
\begin{align*}
e\le\epsilon_{\rm in}\frac{L'}2D_0^2 = \frac{\theta^2}{8L'}D_0^2 .
\end{align*}
If $D_0=0$, then $e=0$, so $w=\hat w_t=\tilde w_{t-1}$ and~\eqref{e:S} holds with both sides zero.
Otherwise, smoothness and strong convexity give
\begin{align*}
\norm{\nabla\HG_t(w)}^2\le2L'e\le\frac{\theta^2}4D_0^2,
\qquad
\norm{w-\hat w_t}^2\le\frac{2e}\lambda\le\frac{\theta^2}{4\lambda L'}D_0^2\le\frac{D_0^2}{64},
\end{align*}
where the last step uses $L'\ge\lambda$ and $\theta\le\lambda/4$.
Hence $\norm{w-\tilde w_{t-1}}\ge D_0-\norm{w-\hat w_t}\ge\frac78D_0$, and
\begin{align*}
\norm{\nabla\HG_t(w)}\le\frac\theta2D_0\le\frac47\,\theta\,\norm{w-\tilde w_{t-1}}. & \qedhere
\end{align*}
\end{proof}

\paragraph{Stopping by the check: accelerated gradient descent.}
Here $\chi_k = c\,(1-1/\sqrt{\kappa'})^k$, where $c$ is a numerical constant~\cite{Nesterov18}.
By Lemma~\ref{lem:terminate}, checked at every iterate $v_k$, the method stops by the first $k$ with $\chi_k\le\epsilon_{\rm in}$, that is, within $O\big(\sqrt{\kappa'}\log(1/\epsilon_{\rm in})\big)=O\big(\sqrt{\kappa'}\log b\big)$ iterations, by~\eqref{e:eps-in-b}.

The method evaluates its gradients not at $v_k$ but at the extrapolated points
\begin{align*}
y_k := v_k+\frac{\sqrt{\kappa'}-1}{\sqrt{\kappa'}+1}\,(v_k-v_{k-1}) ,\qquad k\ge1,
\end{align*}
and at $y_0:=v_0=\tilde w_{t-1}$. At these points the check is free. The count has the same order if the check is made there. Indeed, the extrapolation weight lies in $[0,1)$, so
\begin{align*}
\norm{y_k-\hat w_t}\le2\norm{v_k-\hat w_t}+\norm{v_{k-1}-\hat w_t}\le3\max\big\{\norm{v_k-\hat w_t},\norm{v_{k-1}-\hat w_t}\big\} .
\end{align*}
By strong convexity and~\eqref{e:rate}, both squared distances on the right are at most $\frac2\lambda\chi_{k-1}\big(\HG_t(\tilde w_{t-1})-\HG_t^*\big)$, since $\chi_k$ decreases in $k$. By $(\beta+\gamma)$-smoothness,
\begin{align*}
\HG_t(y_k)-\HG_t^*\le\frac{\beta+\gamma}2\norm{y_k-\hat w_t}^2\le9\kappa'\chi_{k-1}\big(\HG_t(\tilde w_{t-1})-\HG_t^*\big) .
\end{align*}
So, by Lemma~\ref{lem:terminate}, the check passes at $y_k$ once $\chi_{k-1}\le\epsilon_{\rm in}/(9\kappa')$, which takes $O\big(\sqrt{\kappa'}\log(9\kappa'/\epsilon_{\rm in})\big)$ iterations.
By~\eqref{e:eps-in-max}, $1/\epsilon_{\rm in}\ge64\kappa'^2$, that is, $\kappa'\le\frac18\epsilon_{\rm in}^{-1/2}$. Hence
\begin{align*}
\log\frac{9\kappa'}{\epsilon_{\rm in}}\le\log\frac98+\frac32\log\frac1{\epsilon_{\rm in}} ,
\end{align*}
and the count is again $O\big(\sqrt{\kappa'}\log b\big)$.

\paragraph{Stopping by the check: randomized solvers.}
Let $\bbE$ and $\mathbb{P}$ refer to the solver's randomness, and let $k_{\rm stop}$ be the iteration at which the solver stops.
If it has not stopped by a checked iteration $k$, then the check~\eqref{e:S} fails at $v_k$, so Lemma~\ref{lem:terminate}, \eqref{e:rate} and Markov's inequality give
\begin{align} \label{e:tail}
\mathbb{P}(k_{\rm stop}>k)\le\min\Big\{1,\frac{\chi_k}{\epsilon_{\rm in}}\Big\} .
\end{align}
For SVRG-type solvers, $k$ counts stages, the checks are made at the snapshots, and $\chi_k$ decreases by a constant factor per stage.
Then~\eqref{e:tail} bounds the number of stages in two ways.
\begin{itemize}
\item \emph{With high probability.} At the first $k$ with $\chi_k\le\epsilon_{\rm in}/b$, the right-hand side of~\eqref{e:tail} is at most $1/b$. So, with probability at least $1-1/b$, the solver stops by this $k$, that is, within $O\big(\log(b/\epsilon_{\rm in})\big)$ stages.
\item \emph{In expectation.} Let $k_0=O\big(\log(1/\epsilon_{\rm in})\big)$ be the first $k$ with $\chi_k\le\epsilon_{\rm in}$. The expectation of a nonnegative integer random variable is the sum of its tail probabilities, so
\begin{align*}
\bbE\,k_{\rm stop}=\sum_{k\ge0}\mathbb{P}(k_{\rm stop}>k)\le k_0+\sum_{k\ge k_0}\frac{\chi_k}{\epsilon_{\rm in}}=O\Big(\log\frac1{\epsilon_{\rm in}}\Big) ,
\end{align*}
because the first $k_0$ probabilities are at most $1$ and the remaining sum is geometric with first term at most $1$.
\end{itemize}
By~\eqref{e:eps-in-b}, both bounds are $O(\log b)$.

\paragraph{A number of iterations fixed in advance.}
We choose $K_{\rm in}$ so that the solver reduces the suboptimality from the warm start $\tilde w_{t-1}$ by the factor $\epsilon_{\rm in}$ of~\eqref{e:eps-in} in expectation:
\begin{align} \label{e:R}
\bbE\big[\HG_t(\tilde w_t)-\HG_t^*\big]\le\epsilon_{\rm in}\big(\HG_t(\tilde w_{t-1})-\HG_t^*\big).
\end{align}
Unlike~\eqref{e:S}, this condition involves $\HG_t^*$, which is unknown, so it cannot be checked; it is ensured by the choice of $K_{\rm in}$.
For any solver that satisfies~\eqref{e:rate}, deterministic or randomized, it suffices to take $K_{\rm in}$ to be the first $k$ with $\chi_k\le\epsilon_{\rm in}$, which is of the same order as the counts above: $O\big(\sqrt{\kappa'}\log b\big)$ iterations for accelerated gradient descent and $O(\log b)$ stages for SVRG-type solvers.

The next lemma shows that~\eqref{e:R} implies the residual condition~\eqref{e:RC}. This is all that Lemmas~\ref{lem:bias-inexact} and~\ref{lem:fluct-inexact}, Proposition~\ref{prop:inexact} and Corollary~\ref{cor:inexact} require of the stopping rule, so they hold with a number of iterations fixed in advance as well.

\begin{lemma}[Accuracy condition] \label{lem:residual}
Under~\eqref{e:R}, the residual condition~\eqref{e:RC} holds; more precisely, $\bbE_t\norm{r_t}^2\le\frac{16}{31}\theta^2\,\bbE_t\norm{\tilde\Delta_t}^2$.
\end{lemma}
\begin{proof}
Condition on the past and on $\mathcal{B}_t$, and write $\bbE$ for the expectation over the solver's randomness; the exact minimizer $\hat w_t$ and $D_0 := \norm{\tilde w_{t-1}-\hat w_t}$ are then fixed.

\pstep{Step 1: residual versus $D_0$.}
The subproblem is $\lambda$-strongly convex and $(\beta+\gamma)$-smooth, so
\begin{align*}
\norm{r_t}^2\le2(\beta+\gamma)\big(\HG_t(\tilde w_t)-\HG_t^*\big),
\qquad
\HG_t(\tilde w_{t-1})-\HG_t^*\le\frac{\beta+\gamma}2D_0^2 .
\end{align*}
Taking $\bbE$ in the first inequality and using~\eqref{e:R}, the second inequality and the value of $\epsilon_{\rm in}$,
\begin{align*}
\bbE\norm{r_t}^2\le2(\beta+\gamma)\,\epsilon_{\rm in}\,\frac{\beta+\gamma}2D_0^2 = \frac{\theta^2}4D_0^2 .
\end{align*}

\pstep{Step 2: $D_0$ versus the step.}
By the triangle inequality and~\eqref{e:dist-res},
\begin{align*}
D_0\le\norm{\tilde\Delta_t}+\norm{\tilde w_t-\hat w_t}\le\norm{\tilde\Delta_t}+\frac{\norm{r_t}}\lambda .
\end{align*}
Squaring and taking $\bbE$, with $D_0$ fixed,
\begin{align*}
D_0^2\le2\,\bbE\norm{\tilde\Delta_t}^2+\frac2{\lambda^2}\bbE\norm{r_t}^2 .
\end{align*}

\pstep{Step 3: conclusion.}
Combining the two steps,
\begin{align*}
\bbE\norm{r_t}^2\le\frac{\theta^2}2\bbE\norm{\tilde\Delta_t}^2+\frac{\theta^2}{2\lambda^2}\bbE\norm{r_t}^2\le\frac{\theta^2}2\bbE\norm{\tilde\Delta_t}^2+\frac1{32}\bbE\norm{r_t}^2,
\end{align*}
where the last step uses $\theta\le\lambda/4$. Hence
\begin{align*}
\bbE\norm{r_t}^2\le\frac{16}{31}\theta^2\,\bbE\norm{\tilde\Delta_t}^2\le\theta^2\,\bbE\norm{\tilde\Delta_t}^2 .
\end{align*}
Taking the expectation over $\mathcal{B}_t$ gives the claimed inequality.
Finally, $\bbE_t\norm{\tilde\Delta_t}^2$ is finite, as~\eqref{e:RC} requires: $\norm{\tilde\Delta_t}\le D_0+\norm{r_t}/\lambda$, Step~1 bounds $\bbE\norm{r_t}^2$ by $\theta^2D_0^2/4$, and $\lambda D_0\le\norm{\nabla\HG_t(\tilde w_{t-1})}$ has a finite second moment given the past, by~\ref{as:var}.
\end{proof}

\paragraph{Comparison.}
The check of Algorithm~\ref{alg:inexact} is preferable for three reasons.
It adapts to the minibatch and often stops well before the worst-case budget.
It needs only $\theta$, while a fixed budget also needs the constants of the solver's convergence guarantee.
And it gives the residual bound and the sufficient descent of Lemma~\ref{lem:stop} for every realization, while under~\eqref{e:R} they hold only in expectation.

A fixed budget, in turn, gives a deterministic iteration count and saves the checks before the last one.
This is useful for solvers whose full-gradient checks are expensive and that come with a clean rate guarantee; for full-gradient and SVRG-type solvers, these checks cost nothing extra (Section~\ref{sec:inner-cost}).
It does not save the last gradient evaluation: the estimator~\eqref{e:dt-rec} needs $\nabla\HG_t(\tilde w_t)$, which costs one pass over $\mathcal{B}_t$ under either rule.

\section{One inner step gives explicit SARAH}
\label{app:explicit}
This appendix states and proves the relation to explicit SARAH described at the end of Section~\ref{sec:inner-cost}.

\begin{proposition} \label{prop:explicit}
Let $a=0$, take one inner gradient step of size $1/\gamma$ from $\tilde w_{t-1}$, and use the estimator~\eqref{e:dt-rec}. Then
\begin{align*}
\tilde w_t = \tilde w_{t-1}-\frac1\gamma \tilde d_{t-1},\qquad \tilde d_t = \tilde d_{t-1}+\nabla\hphi_t(\tilde w_t)-\nabla\hphi_t(\tilde w_{t-1}),
\end{align*}
which is SARAH~\cite{NguyenEtAl17} with minibatches of size $b$ and step size $1/\gamma$, and SpiderBoost~\cite{WangEtAl19SpiderBoost} for $\gamma=2\beta$. SPIDER~\cite{FangEtAl18} uses the same estimator with a normalized step, which this construction does not produce.
\end{proposition}
\begin{proof}
The step is $\tilde w_t = \tilde w_{t-1}-\frac1\gamma\nabla\HG_t(\tilde w_{t-1})$.
At the prox center $\tilde w_{t-1}$ the proximal term has zero gradient and, for $a=0$, the tilt replaces the minibatch gradient by $\tilde d_{t-1}$, so $\nabla\HG_t(\tilde w_{t-1})=\tilde d_{t-1}$, which gives the first identity.
The estimator~\eqref{e:dt-rec} equals $\nabla\hf_t(\tilde w_t)$, as in step~2(c) of Algorithm~\ref{alg:inexact}; for $a=0$ this is the second identity.
\end{proof}

\section{Bias and fluctuation with inexact solves}
\label{app:sharp-inexact}
This appendix proves Lemmas~\ref{lem:bias-inexact} and~\ref{lem:fluct-inexact}. The arguments are those of Lemmas~\ref{lem:bias} and~\ref{lem:fluct}, with the distance between the solver's output and the exact minimizer controlled by the residual condition~\eqref{e:RC}.

\paragraph{Setup for both proofs.}
Fix $t$ and write $\bbE$ for $\bbE_t$; recall that it also averages over the solver's randomness $\omega$, which is independent of the past and of the samples.
Write $\tilde w := \tilde w_t$ and $\hat w := \hat w_t$ for the solver's output and the exact minimizer on $\mathcal{B}_t$.
For each $i$, let $\tilde w^{(i)}$ be the solver's output, with the same $\omega$, on the batch with $\xi_i$ replaced by an independent copy $\xi_i'$, let $\hat w^{(i)}$ be the exact minimizer on that batch, and let $r_t^{(i)}$ be the residual of $\tilde w^{(i)}$.
Since this batch also consists of $b$ i.i.d.\ samples from $\mathcal{D}$ and $\omega$ is independent of the samples, $(\tilde w^{(i)},\hat w^{(i)},r_t^{(i)})$ has the same distribution as $(\tilde w,\hat w,r_t)$, and it does not depend on $\xi_i$.

By the triangle inequality, \eqref{e:dist-res} for both runs and Lemma~\ref{lem:stab},
\begin{align} \label{e:stab-inexact}
\begin{split}
\norm{\tilde w-\tilde w^{(i)}}&\le\frac{\norm{r_t}+\norm{r_t^{(i)}}}\lambda+\frac{s_i}{\lambda b},\\
s_i &:= 2\beta\norm{\hat w^{(i)}-\tilde w_{t-1}}+a\norm{\nabla\ell(\tilde w_{t-1},\xi_i)-\nabla\ell(\tilde w_{t-1},\xi_i')}.
\end{split}
\end{align}
As in the proof of Lemma~\ref{lem:bias}, \ref{as:var} gives
\begin{align} \label{e:pair-inexact}
\bbE\norm{\nabla\ell(\tilde w_{t-1},\xi_i)-\nabla\ell(\tilde w_{t-1},\xi_i')}^2\le2\sigma^2 .
\end{align}

\begin{proof}[Proof of Lemma~\ref{lem:bias-inexact}]
\pstep{Step 1: replacing one sample.}
Since $\tilde w^{(i)}$ is independent of $\xi_i$ and has the same distribution as $\tilde w$, $\bbE\big[\nabla f_t(\tilde w)\big]=\bbE\big[\nabla h_t(\tilde w^{(i)},\xi_i)\big]$ for every $i$. The argument that gives~\eqref{e:bias-identity}, with $\tilde w$ and $\tilde w^{(i)}$ in place of $\hat w$ and $\hat w^{(i)}$, then gives
\begin{align*}
\bbE\tilde V_t = \frac1b\sum_{i=1}^b\bbE\big[\nabla h_t(\tilde w,\xi_i)-\nabla h_t(\tilde w^{(i)},\xi_i)\big].
\end{align*}
Each $\nabla h_t(\cdot,\xi)$ is $\beta$-Lipschitz, so
\begin{align*}
\norm{\bbE\tilde V_t}\le\frac\beta b\sum_{i=1}^b\bbE\norm{\tilde w-\tilde w^{(i)}}.
\end{align*}
Unlike in Lemma~\ref{lem:bias}, the terms of this sum need not be equal: the exact minimizer is a symmetric function of the samples, but the solver may treat the samples according to their positions (for instance, visit them in a fixed order), so $\bbE\norm{\tilde w-\tilde w^{(i)}}$ may depend on $i$.
We therefore bound each term by a quantity that does not depend on $i$.

\pstep{Step 2: distance between the two outputs.}
We take expectations in~\eqref{e:stab-inexact}.
By equality in distribution, Jensen's inequality and~\eqref{e:RC},
\begin{align*}
\bbE\norm{r_t^{(i)}}=\bbE\norm{r_t}\le\big(\bbE\norm{r_t}^2\big)^{1/2}\le\theta\big(\bbE\norm{\tilde\Delta_t}^2\big)^{1/2}.
\end{align*}
For $s_i$, equality in distribution, the triangle inequality, \eqref{e:dist-res}, the last display and $\theta\le\lambda/4$ give
\begin{align*}
\bbE\norm{\hat w^{(i)}-\tilde w_{t-1}}=\bbE\norm{\hat w-\tilde w_{t-1}}&\le\bbE\norm{\tilde\Delta_t}+\frac1\lambda\bbE\norm{r_t} \\
&\le\Big(1+\frac\theta\lambda\Big)\big(\bbE\norm{\tilde\Delta_t}^2\big)^{1/2}\le\frac54\big(\bbE\norm{\tilde\Delta_t}^2\big)^{1/2}.
\end{align*}
With~\eqref{e:pair-inexact} and Jensen's inequality,
\begin{align*}
\bbE s_i\le\frac{5\beta}2\big(\bbE\norm{\tilde\Delta_t}^2\big)^{1/2}+\sqrt2\,a\sigma .
\end{align*}
Substituting these bounds into~\eqref{e:stab-inexact},
\begin{align*}
\bbE\norm{\tilde w-\tilde w^{(i)}}\le\Big(\frac{2\theta}\lambda+\frac{5\beta}{2\lambda b}\Big)\big(\bbE\norm{\tilde\Delta_t}^2\big)^{1/2}+\frac{\sqrt2\,a\sigma}{\lambda b}.
\end{align*}

\pstep{Step 3: conclusion.}
This bound does not depend on $i$, so $\norm{\bbE\tilde V_t}$ is at most $\beta$ times its right-hand side.
Since $\theta\le\beta/(4b)$, we have $2\beta\theta/\lambda\le\beta^2/(2\lambda b)$, and
\begin{align*}
\norm{\bbE\tilde V_t}\le\Big(\frac{\beta^2}{2\lambda b}+\frac{5\beta^2}{2\lambda b}\Big)\big(\bbE\norm{\tilde\Delta_t}^2\big)^{1/2}+\frac{\sqrt2\,a\beta\sigma}{\lambda b}
=\frac{3\beta^2}{\lambda b}\big(\bbE\norm{\tilde\Delta_t}^2\big)^{1/2}+\frac{\sqrt2\,a\beta\sigma}{\lambda b}.
\end{align*}
This gives~\eqref{e:bias-inexact}, since $3\beta^2/\lambda\le4\beta^2/\lambda=2C$.
\end{proof}

As~\eqref{e:var-kappa} in the exact case, the proof of the fluctuation bound gives a sharper bound,
\begin{align} \label{e:var-kappa-inexact}
\bbE_t\norm{\tilde V_t}^2 \le \frac{9\kappa_{b,\rm in}^2\beta^2}b\,\bbE_t\norm{\tilde\Delta_t}^2+\frac{4\kappa_{b,\rm in}^2a^2\sigma^2}b,
\qquad \kappa_{b,\rm in} := 1+\frac{20\beta}{\lambda\sqrt b} ,
\end{align}
from which~\eqref{e:var-inexact} follows.

\begin{proof}[Proof of Lemma~\ref{lem:fluct-inexact}]
Let $w^* := w_t^*$, and let $N_t := \nabla\hf_t(w^*)-\nabla f_t(w^*)$, $D := \norm{w^*-\tilde w_{t-1}}$ and $M := \beta^2D^2+a^2\sigma^2$ be defined as in the proof of Lemma~\ref{lem:fluct}, for the subproblem of Algorithm~\ref{alg:inexact}; as in~\eqref{e:N-var} and~\eqref{e:dist-N}, $\bbE\norm{N_t}^2\le2M/b$ and $\nabla\HG_t(w^*)=N_t$.
In addition to the runs of the setup, for $i\ne j$ let $\tilde w^{(ij)}$, $\hat w^{(ij)}$ and $r_t^{(ij)}$ be the solver's output with the same $\omega$, the exact minimizer and the residual on the batch in which both $\xi_i$ and $\xi_j$ are replaced, by the same copies $\xi_i'$ and $\xi_j'$.
As in the setup, $\tilde w^{(ij)}$ and $r_t^{(ij)}$ have the same distributions as $\tilde w$ and $r_t$, and $\tilde w^{(ij)}$ depends on neither $\xi_i$ nor $\xi_j$.

\pstep{Step 1: distances.}
We first bound $\norm{\tilde w-w^*}$ by the residual and $\norm{N_t}$, then $\bbE\norm{\tilde\Delta_t}^2$ by $M$, and then the residual itself by $M$.
Strong convexity gives $\lambda\norm{\tilde w-w^*}\le\norm{\nabla\HG_t(\tilde w)-\nabla\HG_t(w^*)}\le\norm{r_t}+\norm{N_t}$. With $(x+y)^2\le2x^2+2y^2$, the residual condition $\bbE\norm{r_t}^2\le\theta^2\,\bbE\norm{\tilde\Delta_t}^2$ of~\eqref{e:RC} and $\bbE\norm{N_t}^2\le2M/b$,
\begin{align} \label{e:dist-inexact}
\bbE\norm{\tilde w-w^*}^2\le\frac2{\lambda^2}\big(\bbE\norm{r_t}^2+\bbE\norm{N_t}^2\big)\le\frac2{\lambda^2}\Big(\theta^2\,\bbE\norm{\tilde\Delta_t}^2+\frac{2M}b\Big).
\end{align}
Since $\norm{\tilde\Delta_t}\le D+\norm{\tilde w-w^*}$, it follows that
\begin{align*}
\bbE\norm{\tilde\Delta_t}^2\le2D^2+2\,\bbE\norm{\tilde w-w^*}^2
&\le2D^2+\frac{4\theta^2}{\lambda^2}\,\bbE\norm{\tilde\Delta_t}^2+\frac{8M}{\lambda^2b} \\
&\le2D^2+\frac14\,\bbE\norm{\tilde\Delta_t}^2+\frac{M}{2\beta^2},
\end{align*}
where the last step uses $\theta\le\lambda/4$ for the second term and $b\ge16\beta^2/\lambda^2$ for the third.
Since $\bbE\norm{\tilde\Delta_t}^2$ is finite by~\eqref{e:RC}, we can subtract $\frac14\bbE\norm{\tilde\Delta_t}^2$ from both sides. With $D^2\le M/\beta^2$, which holds by the definition of $M$,
\begin{align*}
\frac34\,\bbE\norm{\tilde\Delta_t}^2\le\frac{2M}{\beta^2}+\frac{M}{2\beta^2}=\frac{5M}{2\beta^2},
\qquad\text{so}\qquad
\bbE\norm{\tilde\Delta_t}^2\le\frac{10M}{3\beta^2}\le\frac{4M}{\beta^2}.
\end{align*}
By~\eqref{e:RC} and $\theta\le\beta/(4b)$, the residual then satisfies
\begin{align*}
\bbE\norm{r_t}^2\le\theta^2\,\bbE\norm{\tilde\Delta_t}^2\le\frac{\beta^2}{16b^2}\cdot\frac{4M}{\beta^2}=\frac{M}{4b^2},
\end{align*}
and substituting this and $\bbE\norm{N_t}^2\le2M/b$ into the first inequality of~\eqref{e:dist-inexact},
\begin{align*}
\bbE\norm{\tilde w-w^*}^2\le\frac2{\lambda^2}\Big(\frac{M}{4b^2}+\frac{2M}b\Big)\le\frac2{\lambda^2}\cdot\frac{9M}{4b}\le\frac{5M}{\lambda^2b}.
\end{align*}
The same two bounds hold for the perturbed runs $\tilde w^{(i)}$ and $\tilde w^{(ij)}$ and their residuals, which have the same distributions as $\tilde w$ and $r_t$.

\pstep{Step 2: stability.}
By~\eqref{e:stab-inexact}, $\norm{\tilde w-\tilde w^{(i)}}\le\varsigma_i/(\lambda b)$ with $\varsigma_i := s_i+b\big(\norm{r_t}+\norm{r_t^{(i)}}\big)$.
As in the proof of Lemma~\ref{lem:fluct}, the exact minimizer satisfies $\lambda\norm{\hat w^{(i)}-w^*}\le\norm{N_t^{(i)}}$, where $N_t^{(i)}$ is $N_t$ computed on the batch with $\xi_i$ replaced, which has the same distribution as $N_t$. So $\bbE\norm{N_t^{(i)}}^2\le2M/b$, and by the triangle inequality and $(x+y)^2\le2x^2+2y^2$,
\begin{align*}
\bbE\norm{\hat w^{(i)}-\tilde w_{t-1}}^2\le2D^2+2\,\bbE\norm{\hat w^{(i)}-w^*}^2&\le2D^2+\frac2{\lambda^2}\,\bbE\norm{N_t^{(i)}}^2 \\
&\le2D^2+\frac{4M}{\lambda^2b}\le\frac{2M}{\beta^2}+\frac{M}{4\beta^2}=\frac{9M}{4\beta^2},
\end{align*}
where the last inequality uses $D^2\le M/\beta^2$ and $b\ge16\beta^2/\lambda^2$.
With~\eqref{e:pair-inexact} and $a^2\sigma^2\le M$, this gives
\begin{align*}
\bbE s_i^2\le8\beta^2\,\bbE\norm{\hat w^{(i)}-\tilde w_{t-1}}^2+2a^2\cdot2\sigma^2\le18M+4a^2\sigma^2\le22M,
\end{align*}
and with the bound $\bbE\norm{r_t}^2=\bbE\norm{r_t^{(i)}}^2\le M/(4b^2)$ of Step~1,
\begin{align*}
\bbE\varsigma_i^2\le2\,\bbE s_i^2+4b^2\big(\bbE\norm{r_t}^2+\bbE\norm{r_t^{(i)}}^2\big)\le44M+2M=46M .
\end{align*}
In the same way, applied to the batch in which $\xi_j$, respectively $\xi_i$, is already replaced, with $\varsigma_{ij} := s_{ij}+b\big(\norm{r_t^{(j)}}+\norm{r_t^{(ij)}}\big)$ where $s_{ij} := 2\beta\norm{\hat w^{(ij)}-\tilde w_{t-1}}+a\norm{\nabla\ell(\tilde w_{t-1},\xi_i)-\nabla\ell(\tilde w_{t-1},\xi_i')}$ as in the proof of Lemma~\ref{lem:fluct} (and $\varsigma_{ji}$, $s_{ji}$ symmetrically),
\begin{align*}
\norm{\tilde w^{(j)}-\tilde w^{(ij)}}\le\frac{\varsigma_{ij}}{\lambda b},\qquad \norm{\tilde w^{(i)}-\tilde w^{(ij)}}\le\frac{\varsigma_{ji}}{\lambda b},\qquad \bbE\varsigma_{ij}^2\le46M,\quad \bbE\varsigma_{ji}^2\le46M.
\end{align*}
For the second moments, $\bbE s_{ij}^2$ and $\bbE s_{ji}^2$ are at most $22M$ by the argument for $s_i$, because $\hat w^{(ij)}$ has the same distribution as $\hat w^{(i)}$, as in the proof of Lemma~\ref{lem:fluct}; and each residual satisfies the bound of Step~1.

\pstep{Step 3: decomposition.}
As in the proof of Lemma~\ref{lem:fluct}, let
\begin{align*}
\psi_i(w) := \big[\nabla\ell(w,\xi_i)-\nabla\ell(w^*,\xi_i)\big]-\big[\nabla\phi(w)-\nabla\phi(w^*)\big].
\end{align*}
We use the properties of $\psi_i$ shown there. If a point $w$ does not depend on $\xi_i$, then over $\xi_i$ alone, $\psi_i(w)$ has mean zero and second moment at most $\beta^2\norm{w-w^*}^2$. Moreover, $\psi_i$ is $2\beta$-Lipschitz.
Since the tilt is linear, it cancels in the remainder $R_t := \tilde V_t-N_t$, whether or not $\tilde w$ is a minimizer:
\begin{align*}
R_t = \big[\nabla\hphi_t(\tilde w)-\nabla\hphi_t(w^*)\big]-\big[\nabla\phi(\tilde w)-\nabla\phi(w^*)\big] = \frac1b\sum_{i=1}^b\psi_i(\tilde w).
\end{align*}
We write $R_t = J+Q$ with
\begin{align*}
J := \frac1b\sum_{i=1}^bA_i,\quad A_i := \psi_i(\tilde w^{(i)}),\qquad Q := \frac1b\sum_{i=1}^b\big[\psi_i(\tilde w)-\psi_i(\tilde w^{(i)})\big].
\end{align*}
Each summand of $Q$ has norm at most $2\beta\varsigma_i/(\lambda b)$, so, by Jensen's inequality as in that proof, $\bbE\norm{Q}^2\le\frac{4\beta^2}{\lambda^2b^2}\cdot46M=\frac{184\,\beta^2M}{\lambda^2b^2}$.
Since $\tilde w^{(i)}$ does not depend on $\xi_i$, $\bbE\norm{A_i}^2\le\beta^2\,\bbE\norm{\tilde w^{(i)}-w^*}^2\le\frac{5\beta^2M}{\lambda^2b}$.
For $i\ne j$, split $A_i=\psi_i(\tilde w^{(ij)})+P_i$ and $A_j=\psi_j(\tilde w^{(ij)})+P_j$ as in the proof of Lemma~\ref{lem:fluct}, with $\tilde w^{(ij)}$ in place of $\hat w^{(ij)}$.
The three cross terms that vanish there still vanish, by the same conditioning arguments, now also conditioning on $\omega$: the points $\tilde w^{(i)}$, $\tilde w^{(j)}$ and $\tilde w^{(ij)}$ do not depend on $\xi_i$, $\xi_j$ and both, respectively.
Since $\norm{P_i}\le2\beta\varsigma_{ji}/(\lambda b)$ and $\norm{P_j}\le2\beta\varsigma_{ij}/(\lambda b)$,
\begin{align*}
\bbE\langle A_i,A_j\rangle=\bbE\langle P_i,P_j\rangle\le\frac{4\beta^2}{\lambda^2b^2}\cdot46M=\frac{184\,\beta^2M}{\lambda^2b^2} .
\end{align*}
Summing over the $b$ diagonal and $b(b-1)$ off-diagonal terms and dividing by $b^2$,
\begin{align*}
\bbE\norm{J}^2\le\frac{5\beta^2M}{\lambda^2b^2}+\frac{184\,\beta^2M}{\lambda^2b^2}=\frac{189\,\beta^2M}{\lambda^2b^2},\qquad
\bbE\norm{Q}^2\le\frac{184\,\beta^2M}{\lambda^2b^2}.
\end{align*}

\pstep{Step 4: conclusion.}
Hence $\sqrt{\bbE\norm{R_t}^2}\le\big(\sqrt{189}+\sqrt{184}\big)\frac{\beta\sqrt M}{\lambda b}\le\frac{27.4\,\beta\sqrt M}{\lambda b}$, and
\begin{align*}
\sqrt{\bbE\norm{\tilde V_t}^2}\le\sqrt{\bbE\norm{N_t}^2}+\sqrt{\bbE\norm{R_t}^2}\le\sqrt{\frac{2M}b}\Big(1+\frac{19.4\,\beta}{\lambda\sqrt b}\Big)\le\kappa_{b,\rm in}\sqrt{\frac{2M}b}.
\end{align*}
It remains to bound $M$ by $\bbE\norm{\tilde\Delta_t}^2$.
Since $D\le\norm{\tilde\Delta_t}+\norm{\tilde w-w^*}$, \eqref{e:dist-inexact} gives
\begin{align*}
D^2\le2\bbE\norm{\tilde\Delta_t}^2+\frac4{\lambda^2}\Big(\theta^2\bbE\norm{\tilde\Delta_t}^2+\frac{2M}b\Big)\le\frac94\bbE\norm{\tilde\Delta_t}^2+\frac{M}{2\beta^2},
\end{align*}
where the last step uses $\theta\le\lambda/4$ and $b\ge16\beta^2/\lambda^2$. Since $\frac{M}{2\beta^2}=\frac12D^2+\frac{a^2\sigma^2}{2\beta^2}$, this gives $D^2\le\frac92\bbE\norm{\tilde\Delta_t}^2+\frac{a^2\sigma^2}{\beta^2}$, and therefore $M\le\frac92\beta^2\bbE\norm{\tilde\Delta_t}^2+2a^2\sigma^2$.
Substituting into $\bbE\norm{\tilde V_t}^2\le2\kappa_{b,\rm in}^2M/b$ gives~\eqref{e:var-kappa-inexact}.
Finally, $b\ge16\beta^2/\lambda^2$ gives $\kappa_{b,\rm in}\le6$, so $9\kappa_{b,\rm in}^2\beta^2\le324\beta^2\le4K_1$ and $4\kappa_{b,\rm in}^2\le144\le2K_2$, which gives~\eqref{e:var-inexact}.
\end{proof}

\section{Finite sums}
\label{app:finite-sum}

This appendix applies the analysis with restarts to an average of $N$ components,
\begin{align*}
\phi(w) = \frac1N\sum_{j=1}^N\ell(w,\xi_j) ,
\end{align*}
that is, $\mathcal{D}$ is the uniform distribution on $\{\xi_1,\dots,\xi_N\}$.
A minibatch $\mathcal{B}_t$ then consists of $b$ components drawn uniformly with replacement.
Since the full gradient is now available, each restart computes $\bar d=\nabla\phi(\bar w)$ exactly, at a cost of $N$ component gradients.
No variance bound~\ref{as:var} is needed.

\begin{corollary}[Finite sums] \label{cor:finite-sum}
Let~\ref{as:smooth} and~\ref{as:inf} hold, $a=0$ and $2\alpha\le\gamma\le\beta$, let every restart, including the initialization, use the full gradient, and let $N\ge c_0$.
Take $b=\lceil\sqrt{c_0N}\,\rceil$ and $q=\lfloor b/c_0\rfloor$, and let $T$ be the smallest positive multiple of $q$ with $T\ge12\rho\gamma\Delta_\phi/\epsilon^2$.
Then $\frac1T\sum_{t=1}^T\bbE\norm{\nabla\phi(w_t)}^2\le\epsilon^2$, and the number of component gradients computed outside the subproblems is at most
\begin{align*}
48\,\rho\gamma\sqrt{c_0N}\;\frac{\Delta_\phi}{\epsilon^2}+5N = O\Big(\frac{\sqrt N\,\beta\Delta_\phi}{\epsilon^2}+N\Big) .
\end{align*}
The condition $N\ge c_0$ holds whenever $\gamma\ge78\,\beta/\sqrt N$.
\end{corollary}
\begin{proof}
\pstep{Theorem~\ref{thm:restart} without the variance bound.}
In Lemmas~\ref{lem:stab}--\ref{lem:fluct}, the variance bound~\ref{as:var} enters only through terms with a factor $a$, which vanish for $a=0$.
In the proof of Theorem~\ref{thm:restart}, it is used in two more places.
The first is the bound on the restart error $\bar g$, which is now zero.
The second is the finiteness of the second moments, which is immediate here: there are finitely many possible minibatches, so $w_t$ and $d_t$ take finitely many values for each $t$.
The proof therefore goes through with $\sigma^2/b_0$ replaced by zero, and for $b\ge8\beta^2/\lambda^2$ and $1\le q\le b/c_0$ it gives
\begin{align*}
\frac1T\sum_{t=1}^T\bbE\norm{\nabla\phi(w_t)}^2 \le \frac{12\rho\gamma\Delta_\phi}T\le\epsilon^2 .
\end{align*}

\pstep{The conditions on $b$ and $q$.}
Since $\gamma\ge2\alpha$, we have $\lambda\ge\gamma/2$ and $\rho\le2$.
Of the two terms in the definition~\eqref{e:rho-c0} of $c_0$, the second is $5C/\sqrt{\gamma\lambda}=10\sqrt\rho\,\beta^2/(\gamma\lambda)$, so the first is the larger one, and
\begin{align*}
c_0 = \frac{12K_1}{\gamma\lambda} = \frac{3012\,\beta^2}{\gamma\lambda}\le\frac{6024\,\beta^2}{\gamma^2} .
\end{align*}
Hence $N\ge c_0$ holds for $\gamma\ge\sqrt{6024}\,\beta/\sqrt N$, and $\sqrt{6024}\le78$.
From $N\ge c_0$ we get $b\ge\sqrt{c_0N}\ge c_0$, so $q\ge1$, and $c_0\ge8\beta^2/\lambda^2$ because $3012\,\lambda\ge1506\,\gamma\ge8\gamma$.

\pstep{Number of component gradients.}
Each epoch computes one full gradient, and each step computes $b$ component gradients for the tilt, so the total is $T(N/q+b)$.
Since $c_0N\ge1$, we have $b\le2\sqrt{c_0N}$, and since $b/c_0\ge1$, we have $q\ge b/(2c_0)$. Therefore
\begin{align*}
\frac Nq+b\le\frac{2c_0N}b+b\le4\sqrt{c_0N} .
\end{align*}
By its definition, $T\le12\rho\gamma\Delta_\phi/\epsilon^2+q$.
The first part of $T$ contributes at most $48\rho\gamma\sqrt{c_0N}\,\Delta_\phi/\epsilon^2$, and the additional epoch contributes $N+qb\le N+b^2/c_0\le5N$.
Finally, $\rho\le2$ and $\gamma\sqrt{c_0}\le78\beta$ give the stated order.
\end{proof}

As in Corollary~\ref{cor:sharp}, the count does not depend on $\gamma$ in order, while the number of steps, about $\gamma\Delta_\phi/\epsilon^2$, decreases with $\gamma$, down to $\gamma$ of order $\max\{\alpha,\beta/\sqrt N\}$.
The count has the order of the bound for SPIDER~\cite[Theorem~2]{FangEtAl18}.
For $\alpha\gtrsim\beta/\sqrt N$, this order equals the lower bound of~\cite[Theorem~4.5]{ZhouGu19} for components that are smooth only on average.
When every component is $\beta$-smooth and $\alpha$-weakly convex, as in~\ref{as:smooth}, a gap of order $\sqrt N$ to the known lower bound remains for $\alpha\gtrsim\beta/N$~\cite[Remark~4.8]{ZhouGu19}.
For $\alpha$ well below $\beta/\sqrt N$, proximal point with accelerated SVRG needs fewer component gradients (Appendix~\ref{app:curvature}).

With the inexact solves of Algorithm~\ref{alg:inexact}, part~(a) of Proposition~\ref{prop:inexact} gives the same orders in the same way, with larger constants, and an SVRG-type inner solver adds $O(b\log b)$ component gradients per step in expectation (Section~\ref{sec:inner-cost}).

\section{Lower bounds and oracle models}
\label{app:lower}

This appendix states the lower bound of~\cite{ArjevaniEtAl23} and explains why it does not formally apply to tilted minibatch-prox. It uses the notation of~\cite{ArjevaniEtAl23}: $F$ is the objective, with initial suboptimality $F(0)-\inf F\le\Delta$, $L$ and $\bar L$ are smoothness and mean-squared smoothness constants, $g$ is the stochastic gradient, $i$ indexes rounds and $K$ is the number of queries per round.

\paragraph{Oracle model.}
An algorithm interacts with a stochastic first-order oracle in rounds.
In round $i$ it chooses a batch of $K$ points $x^{(i,1)},\dots,x^{(i,K)}$, as a function of its own random seed and the previous responses; the oracle then draws a fresh sample $z^{(i)}$ and returns $F(x^{(i,k)})$ and $g(x^{(i,k)},z^{(i)})$ for $k=1,\dots,K$.
The estimator $g$ is unbiased with variance at most $\sigma^2$, and in the mean-squared smooth class it also satisfies $\bbE_z\norm{g(x,z)-g(y,z)}^2\le\bar L^2\norm{x-y}^2$.
The complexity is the number of rounds, that is, the number of samples, needed to output $x$ with $\bbE\norm{\nabla F(x)}\le\epsilon$.
SPIDER and SNVRG (stochastic nested variance reduction) fit this model with $K=2$~\cite{ArjevaniEtAl23}.

\paragraph{The result.}
\cite[Theorem~3]{ArjevaniEtAl23}: there are numerical constants $c,c'>0$ such that, for every $K$ and every $\epsilon\le c'\sqrt{\bar L\Delta}$, every randomized algorithm in this model needs at least
\begin{align*}
c\,\Big(\frac{\Delta\bar L\sigma}{\epsilon^3}+\frac{\sigma^2}{\epsilon^2}\Big)
\end{align*}
rounds on some mean-squared smooth instance (Section~\ref{sec:setting}) with $F(0)-\inf F\le\Delta$; without mean-squared smoothness, for $L$-smooth $F$ and $\epsilon\le c'\sqrt{L\Delta}$, the bound is $c\,\Delta L\sigma^2/\epsilon^4$.
The hard instances have dimension polynomial in $K$ and $1/\epsilon$.
By~\cite[Proposition~1]{ArjevaniEtAl23}, the bounds also hold for estimators of the form $g(x,z)=\nabla_xf(x,z)$ for a per-sample loss $f(\cdot,z)$, as in our setting.

\paragraph{Why it does not cover our method.}
\begin{itemize}
\item \emph{Adaptive reuse of samples.} Solving~\eqref{e:alg}, exactly or with an iterative solver, evaluates $\nabla\ell(\cdot,\xi)$ for $\xi\in\mathcal{B}_t$ at points that depend on earlier evaluations on the same samples. In the model above, all $K$ points of a round are fixed before the sample is drawn, so the method is not in the class for any $K$. \cite[Section~5.2]{ArjevaniEtAl23} extends some results to active oracles, where the algorithm chooses the seed, but proves there only the $\epsilon^{-4}$ bound, under bounded variance, for zero-respecting algorithms, whose query points are supported on coordinates where some earlier oracle response was nonzero; it states that further extensions, including to mean-squared smooth estimators, are believed to be straightforward but omitted.
\item \emph{Per-sample smoothness.} \ref{as:smooth} requires every $\ell(\cdot,\xi)$ to be $\beta$-smooth, a smaller class than mean-squared smoothness. \cite[Section~6]{ArjevaniEtAl23} lists lower bounds under almost-sure smoothness of $g(\cdot,z)$ as an open direction and notes that extending their construction to it seems non-trivial.
\end{itemize}
Our upper bound $O(\beta\Delta_\phi\sigma/\epsilon^3+\sigma^2/\epsilon^2)$ (Corollaries~\ref{cor:sharp}, \ref{cor:storm} and~\ref{cor:inexact}) therefore matches the rate that is optimal in the model above, but whether it is optimal for methods that reuse their samples adaptively, under~\ref{as:smooth}, is open (Section~\ref{sec:discussion}).